\documentclass[10pt]{article}
\usepackage[preprint]{tmlr}
\usepackage{amsthm}
\usepackage{centernot}
\usepackage{amssymb}
\newtheorem{proposition}{Proposition}

\usepackage{amsmath,amsfonts,bm}

\def\eqref#1{equation~\ref{#1}}

\def\1{\bm{1}}

\DeclareMathAlphabet{\mathsfit}{\encodingdefault}{\sfdefault}{m}{sl}
\SetMathAlphabet{\mathsfit}{bold}{\encodingdefault}{\sfdefault}{bx}{n}

\usepackage{hyperref}
\usepackage{url}
\usepackage{bbm}
\usepackage{algorithm2e}
\usepackage{tikz}
\usepackage{float}
\usepackage{booktabs}
\usetikzlibrary{positioning}
\usepackage{graphicx} 
\usepackage{placeins}
\usepackage[most]{tcolorbox}
\usepackage{amsthm}
\usepackage{svg}
\usepackage{dblfloatfix}
\usepackage{cuted}
\usepackage{caption}
\usepackage{subcaption}
\usepackage{tabularx}

\title{GCFSim: Learning Goal-Conditioned Functional Similarity for Mobile GUI Navigation}

\author{Seyed Mehdi Ayyoubzadeh \& Yang Wang \& Yuanhao Yu}

\begin{document}

\maketitle

\begin{abstract}
GUI agents trained on large corpora of mobile-application trajectories can solve
a wide range of user-requested tasks. A key challenge, however, is adapting
such agents to a particular application without increasing inference latency.
A promising approach is to explore the application offline, store
application-specific knowledge, and retrieve relevant experience during
navigation. This raises a fundamental question: \emph{which previously observed
screen should the agent retrieve when deciding what to do next?} We show that
neither visual similarity nor goal progress alone is sufficient for this
purpose. Two screens may look very different yet support equivalent useful
actions for a particular task, while two states at the same distance from the
goal may require different next actions.

We formulate application-memory retrieval as \emph{goal-conditioned graph
localization}. Given the current screenshot and user goal, the objective is to
retrieve a state from the explored application graph that provides useful
guidance for the agent's next decision. For each goal, graph states are grouped
according to the optimal actions they support and the goal-directed
continuations reached through those actions. We use these functional
relationships as supervision to learn \textbf{GCFSim}, a lightweight
goal-conditioned visual--language representation $z_\theta(S,g)$. GCFSim is
trained for a previously explored target application; although graph structure
is used to construct application-specific training supervision, once trained,
retrieval scores are computed from only the current screenshot and user goal,
without graph traversal or an additional VLM call.

We evaluate GCFSim on a new cross-platform navigation corpus spanning 49
Android and HarmonyOS applications, with 7,903 observed UI states, 39,154
transitions, and 36,351 automatically generated navigation intents.
The code and dataset will be made publicly available.
Using the same application
memories, functional supervision retrieves states that provide more useful
navigation guidance than visual similarity, shortest-path distance supervision,
and goal-conditioned value or Q representations. These results show that a
useful retrieved state need not visually resemble the current screen and that
equal goal progress alone does not imply compatible navigation guidance. What
matters is whether the two states play the same functional role for the
user's current goal.


\end{abstract}

\begingroup
\renewcommand{\thefootnote}{}
\footnotetext{Large language models were used to assist with
manuscript preparation, language editing, literature discovery,
and the drafting and refinement of theoretical proofs.
All references, mathematical arguments, and scientific claims
were independently reviewed and verified by the authors,
who take full responsibility for the content of this work.}
\endgroup

\section{Introduction}
\label{sec:introduction}

Vision--language models have enabled increasingly capable GUI agents that
solve user tasks in mobile applications through screenshots and low-level
actions
\citep{hong2024cogagent,wang2024mobileagentv2,lin2025showui,gou2025uground}.
Their progress has been supported by large-scale interaction datasets and
benchmarks such as AndroidInTheWild and GUIOdyssey
\citep{rawles2023android,lu2024guiodyssey}, with more recent systems scaling
end-to-end GUI policies through larger interaction corpora and deliberate
action reasoning \citep{qin2025uitars,zhou2025maiui}.
Despite this progress, a general-purpose GUI agent may still lack detailed
knowledge of a particular application, including its navigation structure and
application-specific functionality.

One way to provide such knowledge without fine-tuning the agent is to separate
\emph{exploration} from \emph{inference}. An application can first be explored
offline, and the acquired navigation knowledge can then be stored and reused
for future tasks
\citep{zhang2023appagent,wen2023autodroid,sun2025guixplore,xie2025guiexplorer}.
Recent approaches increasingly organize this knowledge as an application graph,
where nodes represent observed UI states and edges represent interactions
between them
\citep{chen2025pgagent,guan2025kgrag,chai2026uikobe}.

The challenge is how to use this graph efficiently during inference. An
explored application may contain hundreds of states and many more transitions,
making it impractical to provide the entire graph to the GUI agent at every
step. Doing so increases the amount of information the agent must process and
can substantially increase inference latency. Instead, the current screen
should first be \emph{localized} within the stored application knowledge so
that only useful navigation guidance is retrieved. This leads to the central
question of this work:
\emph{given the current screenshot and user goal, which previously seen screen
should the agent retrieve to decide what to do next?}

Existing approaches commonly rely on visual or semantic similarity.
Screenshot-based retrieval is lightweight and fast; UI-KOBE, for example,
first retrieves candidate graph states using screenshot similarity before
semantic verification \citep{chai2026uikobe}. However, visual similarity does
not necessarily reflect navigation usefulness. Two screens can look completely
different yet support equivalent useful actions for a particular user task,
while visually similar screens may require different actions. Semantic
localization can provide richer information by describing the current page and
matching it against stored descriptions, but doing so requires an additional
vision--language model inference, which is less attractive for latency-sensitive
GUI navigation.

\begin{figure*}[t]
    \centering
    \begin{subfigure}[t]{0.60\textwidth}
        \centering
        \includegraphics[width=\linewidth]{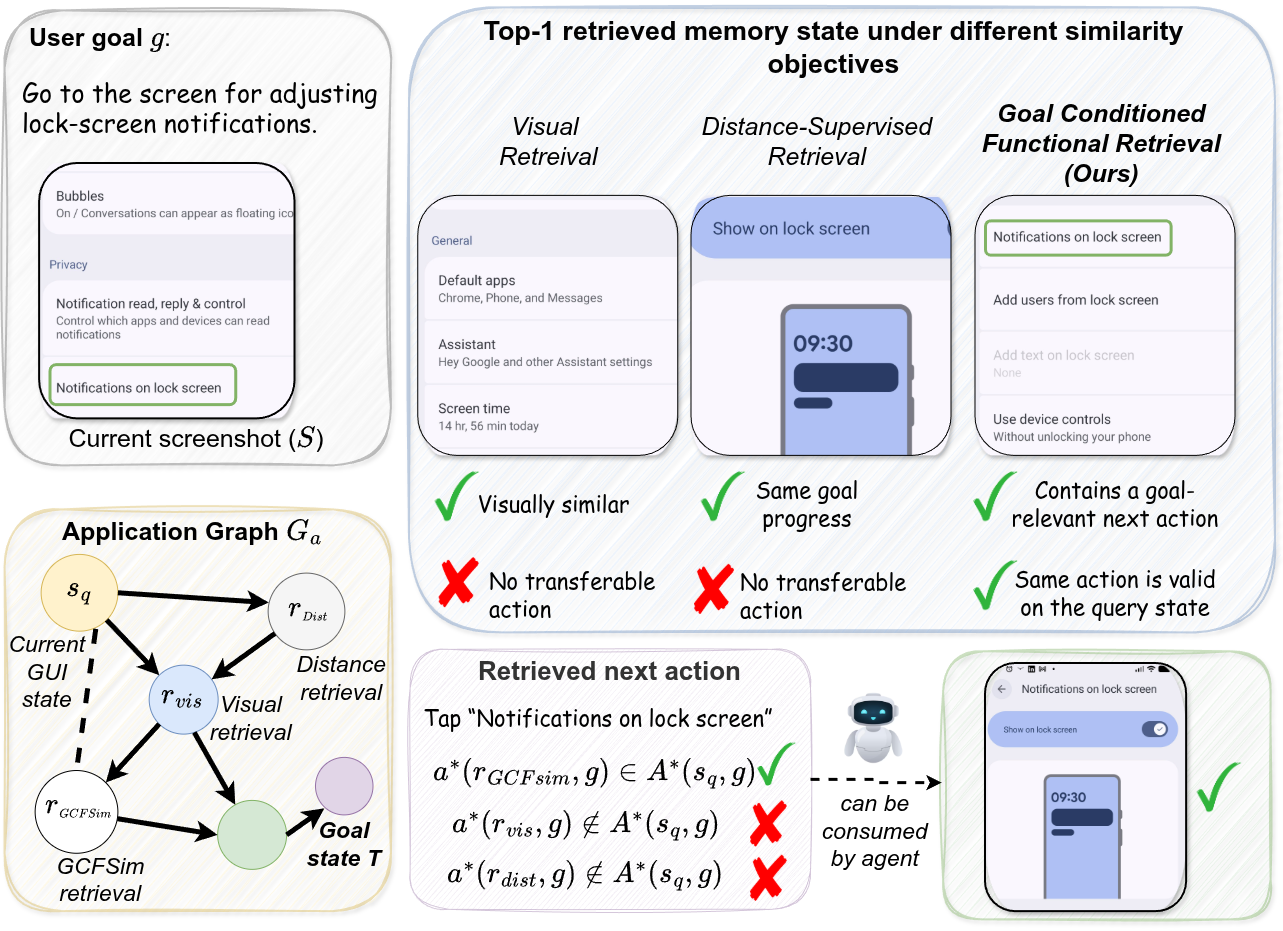}
        \caption{\textbf{Retrieval by similarity objective}}
        \label{fig:teaser_inference}
    \end{subfigure}
    \hfill
    \begin{subfigure}[t]{0.39\textwidth}
        \centering
        \includegraphics[width=\linewidth]{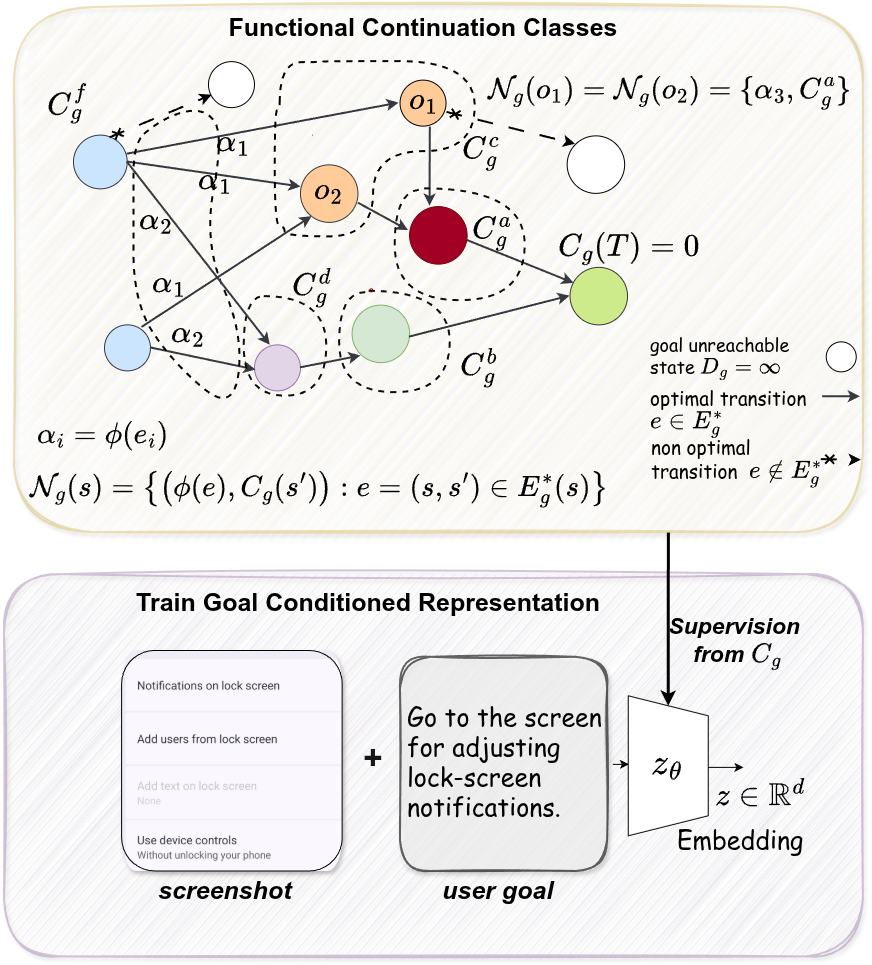}
        \caption{\textbf{Graph supervision}}
        \label{fig:teaser_supervision}
    \end{subfigure}

\caption{
\textbf{Goal-conditioned functional retrieval for GUI navigation.}
\textbf{(a)} Visual and distance-supervised retrieval can return states whose
stored actions do not transfer to the current state $s_q$; GCFSim instead
retrieves a functionally compatible state with a valid next action.
\textbf{(b)} The explored graph $G_a$ induces goal-conditioned continuation
classes $C_g$, which supervise the learned screenshot--goal representation.
}
\label{fig:teaser}
\vspace{-1.5em}
\end{figure*}

Our key observation is that localization should not depend on the current
screen alone: the agent also knows the \emph{user goal}. The goal changes which
states are useful. Two states that are interchangeable for one goal may require
different decisions for another. Goal progress alone is also insufficient:
two states can be equally many steps from the desired target while requiring
different next actions. Rather than asking which stored state looks most
similar to the current screen, we therefore ask which state is most
\emph{functionally similar for the current goal}. Figure~\ref{fig:teaser} illustrates this distinction. For the goal of adjusting
lock-screen notifications, visual and graph-distance retrieval return states
that do not provide a transferable next action. GCFSim instead retrieves a
visually different state that supports the appropriate goal-directed decision.

We formalize this problem as \emph{goal-conditioned graph localization}.
Given the current screenshot and user goal, the objective is to retrieve a
state in the application graph that provides useful guidance for what the agent
should do next. We use the explored graph as \emph{privileged supervision}:
for each goal, states are grouped according to the optimal actions they support
and, recursively, the goal-directed continuations reached by those actions.
The resulting \emph{functional continuation classes} capture when two states
can serve as interchangeable sources of navigation guidance for the current
goal.

We distill these graph-derived relationships into \textbf{GCFSim}, a
lightweight goal-conditioned visual--language representation
$z_\theta(S,g)$, where $S$ denotes the current screenshot, $g$ the user goal,
and $\theta$ the trainable representation parameters. Graph topology, goal distances, transition annotations, and
continuation classes are used only during training. At inference time, GCFSim
requires only the current screenshot and natural-language goal, allowing stored
application states to be ranked through lightweight embedding similarity
without graph traversal or an additional VLM call for page understanding.

Our formulation is related to goal-conditioned state abstraction and
bisimulation \citep{schaul2015universal,zhang2021invariant,
hansenestruch2022bisimulation}. Unlike general state abstractions that preserve
broader action--transition behavior, our relation is specialized for
application memory retrieval and considers the optimal transitions
relevant to the current goal. Detailed connections to these formulations are
discussed in Sec.~\ref{sec:related_work}.

We construct a cross-platform mobile navigation corpus covering 49 Android and
HarmonyOS applications, with 7,903 observed UI states, 39,154 observed
transitions, and 36,351 automatically generated navigation intents.
Across applications, GCFSim improves navigation-compatible retrieval over
visual similarity, shortest-path distance supervision, goal-conditioned
value/Q representations, graph-based alternatives, and visual--semantic
reranking. Controlled experiments further show that the advantage of functional
supervision persists when training pairs, batch schedules, architecture, loss
formulation, optimization, and training budget are held fixed. Finally,
GCFSim-retrieved memories improve first-action selection across multiple frozen
GUI agents, showing that improved retrieval translates into downstream
navigation utility.

Our contributions are:
\begin{itemize}
    \item We formulate \emph{goal-conditioned graph localization}, where
    retrieval seeks a previously observed state that can provide interchangeable
    navigation guidance for the current screenshot and user goal.

    \item We introduce \textbf{GCFSim}, a graph-supervised metric-learning
    framework that recursively captures the optimal actions available at a
    state and the goal-directed continuations reached by those actions, and
    distills this structure into a lightweight screenshot--goal representation
    requiring no graph traversal or additional VLM call at inference time.

    \item We construct a 49-application Android/HarmonyOS navigation corpus and
    demonstrate improvements over visual, goal-distance, value/Q, graph-based,
    and semantic-reranking alternatives, together with improved first-action
    selection across multiple frozen GUI agents.
\end{itemize}
\vspace{-1.1em}

\section{Related Work}
\label{sec:related_work}

\subsection{GUI Agents and Application-Specific Memory}

General-purpose GUI agents have advanced through large interaction datasets,
stronger visual grounding, and screenshot-based policies.
AndroidInTheWild and GUIOdyssey provide large-scale mobile interaction data
\citep{rawles2023android,lu2024guiodyssey}, while systems such as CogAgent,
Mobile-Agent-v2, ShowUI, UGround, UI-TARS, and MAI-UI improve GUI perception,
grounding, action prediction, and end-to-end navigation
\citep{hong2024cogagent,wang2024mobileagentv2,lin2025showui,
gou2025uground,qin2025uitars,zhou2025maiui}.
Our work is complementary to improving the underlying policy: we study how
knowledge acquired from prior interaction with a target application should be
retrieved and reused.

Several systems explicitly separate application exploration from task-time
execution. AppAgent and AutoDroid acquire reusable application knowledge
through exploration or application analysis
\citep{zhang2023appagent,wen2023autodroid}, while later work extends this
paradigm through autonomous exploration
\citep{sun2025guixplore,xie2025guiexplorer}
and structured application memory.
PG-Agent, KG-RAG, UI-KOBE, GraphPilot, and Executable Agentic Memory use
application graphs or related structures to support retrieval, planning, or
action selection
\citep{chen2025pgagent,guan2025kgrag,chai2026uikobe,
yu2026graphpilot,qin2026eam}.
Other work studies more general structured or task-oriented GUI memory
\citep{zhu2026hymem,liu2026atmem}.
These methods motivate persistent application memory; our focus is the
orthogonal retrieval question:
\emph{which stored state should provide guidance for the current screen and
goal?}

\subsection{Goal-Conditioned Retrieval and State Similarity}

GUI screen representations have long been studied for interface search and
interaction modeling. Rico supports data-driven interface retrieval
\citep{deka2017rico}, Screen2Vec learns semantic screen representations from
visual, textual, and interaction context
\citep{li2021screen2vec}, and more recent work develops visual--language or
structure-aware GUI representations
\citep{cheng2024seeclick,gou2025uground,wei2024guiclip,ayli2025uisearch}.

Application-memory systems likewise retrieve states using visual, semantic, or
structural similarity. UI-KOBE combines screenshot retrieval with semantic
verification \citep{chai2026uikobe}, while PG-Agent and KG-RAG combine
retrieved knowledge with graph search or language-model reasoning
\citep{chen2025pgagent,guan2025kgrag}.
In contrast, we learn the retrieval relation itself: two states should be close
when one can substitute for the other as a source of goal-directed navigation
guidance, a relation that is inherently goal dependent and need not coincide
with visual or semantic resemblance.

Our formulation is related to goal-conditioned representation learning
and state abstraction. Universal Value Function Approximators condition state
utility on a goal \citep{schaul2015universal}, while bisimulation-based methods
preserve behaviorally relevant reward and transition structure
\citep{zhang2021invariant,hansenestruch2022bisimulation}. Contrastive
goal-conditioned reinforcement learning further connects representation
similarity with goal-conditioned value functions
\citep{eysenbach2022contrastive}. More broadly, state-abstraction methods
preserve decision-relevant information, including optimal values, actions,
policies, or transition structure
\citep{li2006towardsAU,castro2020scalable}.

Particularly related is the Policy Similarity Metric (PSM)
\citep{agarwal2021contrastive}, which learns state embeddings based on the
optimal policies induced at current and future states. Like PSM, our approach
measures state similarity through future decision-making behavior rather than
observation similarity alone. However, GCFSim considers an explored application
graph and a specific user goal, retaining graph-optimal transitions toward
that goal, abstracting them through $\phi$, and recursively grouping states
by their goal-directed continuations. These functional relations provide
privileged supervision for nearest-neighbor application-memory retrieval,
rather than for learning a general-purpose policy representation.

Unlike methods that learn value, Q-function, or policy representations from
rewards, GCFSim directly optimizes a retrieval geometry for goal-conditioned
functional compatibility. It distills graph-derived functional relations into
a screenshot--goal representation that requires no graph traversal at
inference. We compare against goal-conditioned value and Q representations
under the same retrieval protocol and separately control the supervision
relation while holding the metric-learning recipe fixed.
\section{Method}
\label{sec:method}

We learn a goal conditioned representation in which UI states are similar when
they provide functionally interchangeable navigation guidance for a user goal,
rather than merely when they look alike. During training, an explored
application graph provides \emph{privileged supervision}; at inference time,
the learned representation requires only a screenshot and a natural language
goal. We represent each application as a directed graph
$G_a=(V_a,E_a)$, where nodes are observed UI states and edges are executed
interactions (Appendix~\ref{app:graph_construction}).

\subsection{Goal Conditioned Functional Equivalence}
\label{sec:functional_equivalence}

\paragraph{Goal directed graph structure.}
For a goal $g$, let $T_g^{\mathrm{sem}}\subseteq V_a$ denote the observed
states recognized as satisfying that goal
(Appendix~\ref{app:semantic_targets}).
The remaining shortest path distance is
$D_g(s)=\min_{t\in T_g^{\mathrm{sem}}} d_{G_a}(s,t)$; states with
$D_g(s)=\infty$ are excluded.

Among the outgoing transitions of a reachable state, we retain
\[
E_g^*(s)=
\{(s,s')\in E_a : D_g(s')=D_g(s)-1\},
\]
which are the graph optimal transitions toward $g$. Distance therefore captures
how much progress remains, but not necessarily which decision should be taken
next: two states at the same distance can expose different useful actions.

\paragraph{Recursive continuation classes.}
Let $\mathcal A$ denote a finite vocabulary of coarse functional action types,
and let $\phi:E_a\rightarrow\mathcal A$ map each observed transition to its
abstract type, such as \emph{open}, \emph{select}, \emph{input}, or
\emph{scroll}. Details are given in
Appendix~\ref{app:transition_abstraction}.

We recursively characterize what useful navigation remains from each state.
All target states receive the terminal class $C_g(s)=0$ for
$s\in T_g^{\mathrm{sem}}$. For every other reachable state, define
\begin{equation}
\mathcal N_g(s)=
\left\{
(\phi(e),C_g(s')) :
e=(s,s')\in E_g^*(s)
\right\},
\qquad
C_g(s)=\Phi_g(\mathcal N_g(s)),
\label{eq:functional_signature}
\end{equation}
where $\Phi_g$ assigns the same class identifier exactly to states with
identical continuation signatures. We use set semantics, so repeated
transitions with the same abstract type and successor class do not alter the
signature. Since every edge in $E_g^*$ decreases $D_g$ by one, the classes can
be computed recursively outward from the targets.

Intuitively, two states receive the same class when they support the same
abstract optimal decisions and those decisions lead to equivalent goal
directed continuations. We define functional equivalence by
\begin{equation}
s_i\sim_g s_j
\iff
C_g(s_i)=C_g(s_j).
\label{eq:functional_equivalence}
\end{equation}
This relation is stricter than equal goal distance:
$C_g(s_i)=C_g(s_j)$ implies $D_g(s_i)=D_g(s_j)$, but the converse does not
generally hold. Thus, goal distance tells us \emph{how far} a state is from the
target, whereas $C_g$ additionally captures \emph{which useful decisions
remain and where they lead}.

\begin{proposition}[Necessity of goal conditioning]
\label{prop:goal_conditioning}
There exist states $s_i,s_j$ and goals $g_1,g_2$ such that
$s_i\sim_{g_1}s_j$ but $s_i\not\sim_{g_2}s_j$.
Hence, a representation that does not condition on the goal cannot in general
preserve functional equivalence for all goals.
\end{proposition}

Concrete examples of this goal-dependent change in functional equivalence are
shown in Appendix~\ref{app:goal_flip_examples},
Fig.~\ref{fig:goal_flip_examples}.

The continuation classes can also be viewed as a goal-conditioned state
abstraction of the optimal subgraph. Two states can be merged when they support
the same abstract optimal actions and those actions lead to equivalent abstract
futures. This construction follows the general principle of policy-preserving
and bisimulation-style state abstraction discussed in
Sec.~\ref{sec:related_work}. For our deterministic goal-directed construction
and a fixed transition abstraction $\phi$, the resulting classes satisfy the
following coarsest-partition property.

\begin{proposition}[Coarsest plan-preserving partition]
\label{prop:coarsest_abstraction}
Fix $\phi:E_a\rightarrow\mathcal A$ and consider the optimal goal-directed
subgraph $G_g^*=(V_g,E_g^*)$. Among state abstractions that preserve the
abstract optimal transition types defined by $\phi$ and recursively preserve
the equivalence of their successor states, the continuation classes $C_g$ give
the coarsest partition of $V_g$. States from different $C_g$ classes therefore
cannot be merged without losing optimal plan structure under $\phi$.
\end{proposition}

Proposition~\ref{prop:coarsest_abstraction} is a specialization of established
policy-preserving state-abstraction principles to our goal-conditioned
continuation construction; its role here is to characterize precisely the
functional relation used as supervision by GCFSim. Proofs are provided in
Appendix~\ref{app:theory_proofs}.

\subsection{Distilling Functional Equivalence}
\label{sec:metric_learning}

We distill the graph-derived functional relation into a representation computed
directly from a screenshot and goal, as illustrated in
Figure~\ref{fig:teaser_supervision}. Let $E_I$ and $E_T$ denote the frozen
image and text encoders, respectively. Given screenshot $S$ and user goal $g$,
we compute $x_S=E_I(S)$ and $x_g=E_T(g)$ and learn
\[
z_\theta(S,g)=F_\theta([x_S,x_g,x_S\odot x_g]),
\]
where $F_\theta$ is a lightweight trainable projection parameterized by
$\theta$. Conditioning on $g$ allows the same screenshot to occupy different
regions of the embedding space for different goals.

\paragraph{Training.}
States in the same $C_g$ class form positive pairs, while states in different
classes form negatives. Sampling emphasizes same-distance states, visually
similar but functionally incompatible states, and \emph{goal flip} cases whose
relation changes across goals. We optimize
$\mathcal L=\mathcal L_{\mathrm{BCE}}
+\lambda_f\mathcal L_{\mathrm{flip}}
+\lambda_s\mathcal L_{\mathrm{sup}}
+\lambda_n\mathcal L_{\mathrm{NCE}}
+\lambda_h\mathcal L_{\mathrm{hard}}$,
including online hard negative mining. Pair construction, loss definitions,
coefficients, and optimization details are provided in
Appendix~\ref{app:metric_training}.

\paragraph{Retrieval.}
At inference time, the query $(S_q,g)$ and memory states from the same
application are ranked by cosine similarity in the learned embedding space.
Graph topology, goal distances, continuation classes, node identifiers, and
transition annotations are not required to compute retrieval scores at
inference.

\section{Experiments}
\label{sec:experiments}

We evaluate GCFSim along four dimensions: retrieval quality against visual,
textual, distance-based, value/Q, and graph-based alternatives; downstream
utility for frozen GUI agents; the specific contribution of functional
continuation supervision; and robustness to transition abstraction and graph
noise. We further analyze goal dependence and residual retrieval failures.

\subsection{Experimental Setup}
\label{sec:experimental_setup}

\paragraph{Application corpus.}
We evaluate on \textbf{49 mobile applications} spanning diverse interfaces and
interaction patterns. Each application is explored to construct a graph of
observed UI states and transitions
(Fig.~\ref{fig:corpus_overview}\subref{fig:graph_example});
construction and annotation details are provided in
Appendix~\ref{app:graph_construction}.
A manual audit of 300 semantic annotations finds validity rates of $99.0\%$
for page descriptions, $91.9\%$ for goal target associations, and $96.0\%$
for transition descriptions; exact destination targets are valid in $95.0\%$
of cases (Appendix~\ref{app:semantic_audit}).
Corpus statistics are reported in Table~\ref{tab:full_corpus_stats}.

\begin{figure*}[!t]
    \centering
    \begin{subfigure}[t]{0.66\textwidth}
        \centering
        \includegraphics[width=\linewidth]{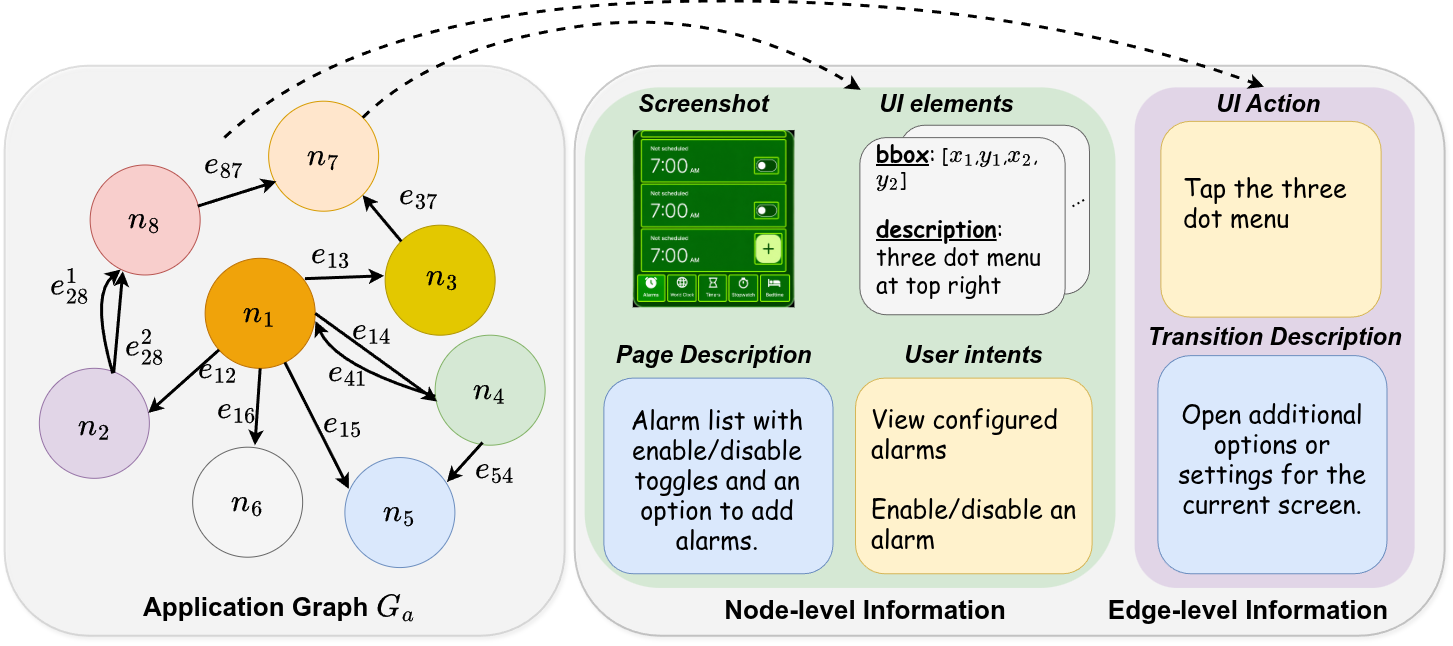}
        \caption{\textbf{Application graph and stored information}}
        \label{fig:graph_example}
    \end{subfigure}
    \hfill
    \begin{subfigure}[t]{0.32\textwidth}
        \centering
        \includegraphics[width=\linewidth]{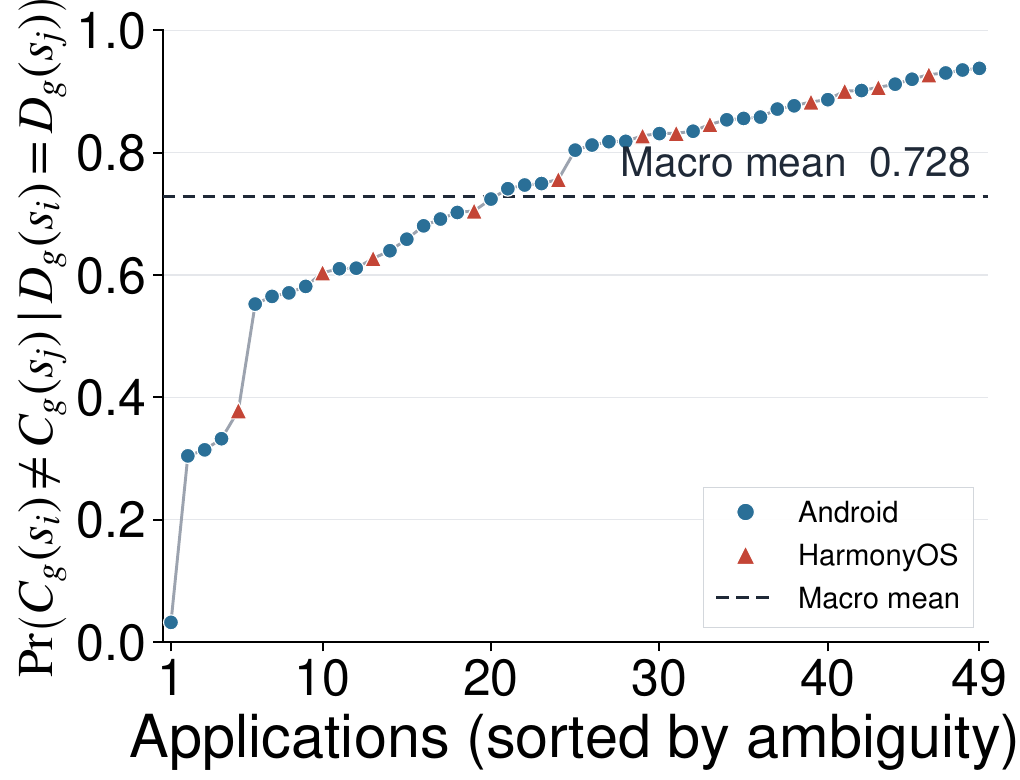}
        \caption{\textbf{Same-distance functional ambiguity}}
        \label{fig:distance_ambiguity}
    \end{subfigure}

    \caption{
    \textbf{Application graphs and distance ambiguity.}
    \textbf{(a)} Nodes store UI states and semantic annotations;
    edges store executed interactions and transition descriptions.
    \textbf{(b)} Fraction of equal-distance state pairs with
    $C_g(s_i)\neq C_g(s_j)$, sorted by application; markers denote platform.
    The macro average is $0.728$ over 1,030,979 pairs.
    }
    \label{fig:corpus_overview}
\end{figure*}

\paragraph{Supervision and splits.}
Semantic target expansion uses $\tau_g=0.95$, and functional classes follow
Sec.~\ref{sec:functional_equivalence} with set semantics.
GCFSim is trained separately for each application: each application has its
own checkpoint trained only on that application's training goals, with no
parameter sharing across applications. 
This application-specific design is intentional: GCFSim targets functional
memory retrieval within an explored application rather than zero-shot
transfer across unrelated applications. To characterize this design
choice, we additionally evaluate a shared model trained across Android
applications and transferred to unseen HarmonyOS applications without
fine-tuning. This cross-application transfer diagnostic is reported in
Appendix~\ref{app:cross_app_transfer}.

Despite this application-specific
training, the additional GCFSim-specific offline cost is small: across 10
applications spanning the graph-size distribution, the median overhead after
graph construction and frozen-feature caching is $5.38$\,s per application,
including teacher construction, pair generation, training, and validation.
Moreover, using only 10 of the 14 training goals achieves $0.509$
NextAction@1 compared with $0.517$ using the full supervision budget,
indicating that performance is already close to saturation with three quarters
of the available application-specific training goals. Detailed efficiency and
data-efficiency results are reported in
Appendix~\ref{app:retrieval_efficiency}.

For each application, we select up to 24 valid generated intents,
prioritizing multi-target intents and deterministically filling
remaining slots. Goals are split approximately 60/20/20 into
training, validation, and test sets (14/5/5 when 24 are available),
yielding 686/245/245 goals and 2,403 test queries across 49
applications. All learned methods use the same fixed splits and
three training seeds. Selection and split construction details are provided in
Appendix~\ref{app:goal_splits}.

The primary split holds out goals but does not enforce state or
target disjointness. We therefore additionally report unseen-state
and target-disjoint evaluations in Appendix \ref{app:generalization_controls}.

\paragraph{Retrieval protocol.}
We use \emph{leave one visual} evaluation to avoid trivial screenshot matching.
For each query $s_q$, we remove the query state and screenshots with frozen
visual similarity above $\tau_{\mathrm{dup}}=0.92$, then retrieve from the
remaining states of the same application. All methods use the same candidate
memory. Our setting is application-specific and assumes prior exploration and
training on the target application. Once trained, GCFSim computes the query
representation and retrieval scores from only the screenshot and user goal;
graph traversal, graph-derived features, and an additional VLM call are not
required at query time.

\paragraph{Evaluation metrics.}
Since retrieved memory guides the agent's next decision, our primary metric is
\textsc{NextAction@1}. Action-level evaluation uses shortest-path distance to
the original exact goal targets $T_g$, denoted $D_g^{\mathrm{exact}}$
(Appendix~G). Let
\[
\mathcal A_{\mathrm{exact}}^*(s_q,g)
=
\left\{
a(s_q,s'):
D_g^{\mathrm{exact}}(s')
=
D_g^{\mathrm{exact}}(s_q)-1
\right\}.
\]
For the top retrieved state $r^\star$,
\[
\textsc{NextAction@1}
=
\mathbbm{1}
\left[
\hat a(s_q\mid r^\star,g)
\in
\mathcal A_{\mathrm{exact}}^*(s_q,g)
\right].
\]
Any exact-target optimal continuation is accepted. We additionally report
\textsc{Conflict NA}, \textsc{OptimalActionSemSim@1}, \textsc{Equiv@1},
and \textsc{GoalFlip}; full definitions are provided in Appendix~G.
Results are macro averaged across the 49 applications. Learned methods report
mean$\pm$standard deviation over three seeds, and paired differences use 95\%
application-level bootstrap confidence intervals with 10,000 samples.

\subsection{Main Retrieval Results}
\label{sec:main_retrieval}

\paragraph{Distance ambiguity.}
Equal goal distance does not imply compatible navigation guidance:
$72.8\%$ of equal-distance state pairs belong to different functional
continuation classes
(Fig.~\ref{fig:corpus_overview}\subref{fig:distance_ambiguity}).
Thus, equal goal progress can still require different next decisions.
Details are provided in Appendix~\ref{app:distance_ambiguity_stats}.

We compare GCFSim with frozen SigLIP visual retrieval~\citep{zhai2023sigmoid},
text retrieval, Goal Distance, GC Value, GC Abstract Q, our GraphSAGE-based
VisualGNN baseline~\citep{hamilton2017Inductive}, visual-distance fusion,
and a 7B semantic reranking baseline. Goal Distance captures remaining progress, GC Value learns a
goal-progress representation, and GC Abstract Q captures immediately optimal
abstract actions; GCFSim additionally models the continuations reached by
those actions. All methods use the same queries and candidate memories.
Implementation details are provided in
Appendix~\ref{app:retrieval_baselines}.

Table~\ref{tab:main_retrieval} shows that GCFSim achieves the highest
\textsc{NextAction@1} at $.517{\pm}.005$, compared with $.486{\pm}.004$ for
VisualGNN and $.463{\pm}.010$ for Goal Distance. Visual--distance fusion
reaches only $.469{\pm}.007$, leaving a $.048$ gap to GCFSim
(95\% CI $[+.034,+.062]$). GCFSim also performs best on visual conflict
queries and \textsc{OptimalActionSemSim@1}, showing that functional
continuation captures decision-relevant structure beyond appearance, goal
progress, and immediate optimal actions.

As a training-free semantic control, retrieval conditioned on both the
user goal and current page description achieves only $.231$
\textsc{NextAction@1}, substantially below GCFSim. This suggests
that straightforward goal-aware matching of page semantics alone
does not reproduce the retrieval benefit (Appendix~\ref{app:text_semantic_control}).
Representative qualitative examples are provided in
Appendix~\ref{app:visualization}, Fig.~\ref{fig:qualitative_examples}.


\vspace{-1em}

\begin{table*}[t]
\centering
\caption{
\textbf{Retrieval, supervision ablation, and closed-loop task success.}
\textbf{(a)}~Comparison with retrieval baselines, implemented by us under a shared
application-memory and evaluation protocol unless cited otherwise.
\textbf{(b)}~Changing only the supervision relation, with training pairs, batching,
architecture, loss, optimization, budget, and retrieval protocol held fixed.
\textbf{(c)}~Multi-step task success: retrieval and agent inference are repeated at
each visited state, and valid suboptimal actions lead to their observed successor
states. $\Delta$ and 95\% CIs (in brackets) compare GCFSim against Goal Distance
using paired application-level bootstrap resampling.
All results are application-macro-averaged; learned methods in (a) and (b) report
mean$\pm$std over three seeds.
}
\label{tab:retrieval_and_supervision}

\scriptsize
\setlength{\tabcolsep}{2.5pt}
\renewcommand{\arraystretch}{1.05}

\begin{subtable}[t]{0.50\textwidth}
\centering
\caption{\textbf{Main retrieval results.}}
\label{tab:main_retrieval}
\resizebox{\linewidth}{!}{%
\begin{tabular}{lcccc}
\toprule
\textbf{Method} &
\textbf{NA@1} $\uparrow$ &
\textbf{Conflict NA} $\uparrow$ &
\shortstack{\textbf{OptimalAction}\\\textbf{SemSim@1} $\uparrow$} &
\textbf{Equiv@1} $\uparrow$ \\
\midrule
Visual SigLIP & .342 & .000 & .582 & .255 \\
TextDense GoalOnly & .103 & .078 & .480 & .040 \\
Goal Distance & $.463{\pm}.010$ & $.338{\pm}.004$ & $.609{\pm}.006$ & $.413{\pm}.015$ \\
Visual + Distance & $.469{\pm}.007$ & $.333{\pm}.003$ & $.613{\pm}.005$ & $.417{\pm}.012$ \\
GC Value & $.362{\pm}.008$ & $.233{\pm}.003$ & $.565{\pm}.003$ & $.176{\pm}.002$ \\
GC Abstract Q & $.423{\pm}.007$ & $.317{\pm}.009$ & $.600{\pm}.003$ & $.254{\pm}.002$ \\
VisualGNN & $.486{\pm}.004$ & $.386{\pm}.004$ & $.617{\pm}.001$ & $.600{\pm}.014$ \\
\shortstack[l]{Visual SigLIP Top 5\\+ Qwen2.5-VL-7B}
& .339 & .126 & .600 & .280 \\
\midrule
\textbf{GCFSim (ours)}
& $\mathbf{.517{\pm}.005}$ & $\mathbf{.401{\pm}.008}$
& $\mathbf{.637{\pm}.004}$ & $\mathbf{.670{\pm}.005}$ \\
\bottomrule
\end{tabular}%
}
\end{subtable}%
\hfill%
\begin{minipage}[t]{0.48\textwidth}
\centering

\begin{subtable}[t]{\linewidth}
\centering
\caption{\textbf{Controlled supervision ablation.}}
\label{tab:supervision_ablation}
\resizebox{\linewidth}{!}{%
\begin{tabular}{lcccc}
\toprule
\textbf{Supervision relation} &
\textbf{NA@1} $\uparrow$ &
\textbf{Conflict NA} $\uparrow$ &
\textbf{GoalFlip} $\uparrow$ &
\textbf{Equiv@1} $\uparrow$ \\
\midrule
Visual similarity & $.333{\pm}.007$ & $.142{\pm}.006$ & $.345{\pm}.006$ & $.251{\pm}.008$ \\
Goal distance $D_g$ & $.446{\pm}.005$ & $.330{\pm}.014$ & $.440{\pm}.008$ & $.398{\pm}.008$ \\
Abstract Q $\mathcal A_\phi^*$ & $.409{\pm}.003$ & $.285{\pm}.007$ & $.520{\pm}.003$ & $.376{\pm}.001$ \\
Functional continuation $C_g$
& $\mathbf{.486{\pm}.004}$ & $\mathbf{.361{\pm}.001}$
& $\mathbf{.585{\pm}.006}$ & $\mathbf{.569{\pm}.002}$ \\
\bottomrule
\end{tabular}%
}
\end{subtable}

\vspace{1.5em}

\begin{subtable}[t]{\linewidth}
\centering
\caption{\textbf{Closed-loop multi-step task success.}}
\label{tab:multistep_agents_main}
\resizebox{\linewidth}{!}{%
\begin{tabular}{lcccccc}
\toprule
\textbf{Agent} & \textbf{NoMem} & \textbf{Visual} & \textbf{Dist.} &
\textbf{GCFSim} & \textbf{Oracle} &
\shortstack{$\boldsymbol{\Delta}$ \textbf{vs.\ Dist.}\\\textbf{[95\% CI]}} \\
\midrule
MAI-UI-8B      & .20 & .25 & .29 & \textbf{.32} & .36 & +.03 [+.014,\,+.047] \\
UI-TARS-1.5-7B & .12 & .15 & .17 & \textbf{.20} & .23 & +.03 [+.009,\,+.051] \\
Qwen2.5-VL-7B  & .09 & .12 & .14 & \textbf{.16} & .19 & +.02 [+.003,\,+.037] \\
\bottomrule
\end{tabular}%
}
\end{subtable}

\end{minipage}

\end{table*}

Using the original application-specific checkpoints, GCFSim improves
over Goal Distance on both Android (+.054) and HarmonyOS (+.052)
(Appendix~\ref{app:platform_stratified}). These are within-platform
results, not zero-shot cross-platform transfer. Query-time retrieval
takes 29.6\,ms, compared with 420\,ms for the 7B reranking baseline;
full latency and parameter comparisons are provided in
Appendix~\ref{app:retrieval_efficiency}.

\subsection{Downstream Utility for Frozen GUI Agents}
\label{sec:agent_action}

We evaluate retrieval utility at two levels: immediate action selection
and closed-loop multi-step navigation.

\paragraph{First-action evaluation.}
For each query, the retrieved state provides up to three candidate
goal-directed transitions as additional context in a fixed prompt.
Agent weights, decoding settings, and prompts remain fixed across
conditions; only the retrieval source changes. We evaluate seven
agents from different model families and scales.

We use \textsc{FirstActionSuccess}, which counts a prediction as
successful when it is grounded to an outgoing edge whose successor
is exact-target graph optimal for the current goal. Figure~\ref{fig:agent_guidance}
reports the application-macro success rate. GCFSim achieves the
highest non-oracle point estimate for all seven agents. For
MAI-UI-8B, success increases from $.370$ without memory to $.482$
with Goal Distance and $.520$ with GCFSim.

Paired application-level bootstrap comparisons show statistically
distinguishable improvements over Goal Distance for four of the
seven agents: MAI-UI-8B, MAI-UI-2B, UI-TARS-1.5-7B, and
Qwen2.5-VL-7B. The remaining three agents have positive point
estimates but confidence intervals that include zero. Full
comparisons are reported in Appendix~\ref{app:agent_full_results}.

\vspace{-1.4em}

\begin{figure*}[t]
    \centering

    \begin{subfigure}[t]{0.92\textwidth}
        \centering
        \includegraphics[width=\linewidth]
        {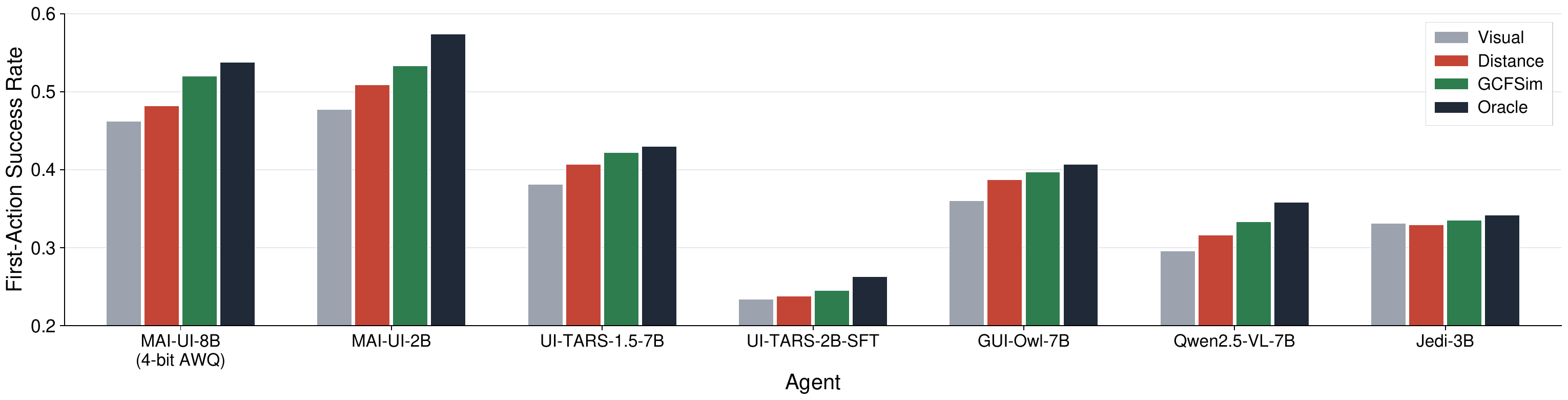}
        \caption{\textbf{Frozen agent guidance}}
        \label{fig:agent_guidance}
    \end{subfigure}

    \vspace{0.7em}

    \begin{subfigure}[t]{0.31\textwidth}
        \centering
        \includegraphics[width=\linewidth]
        {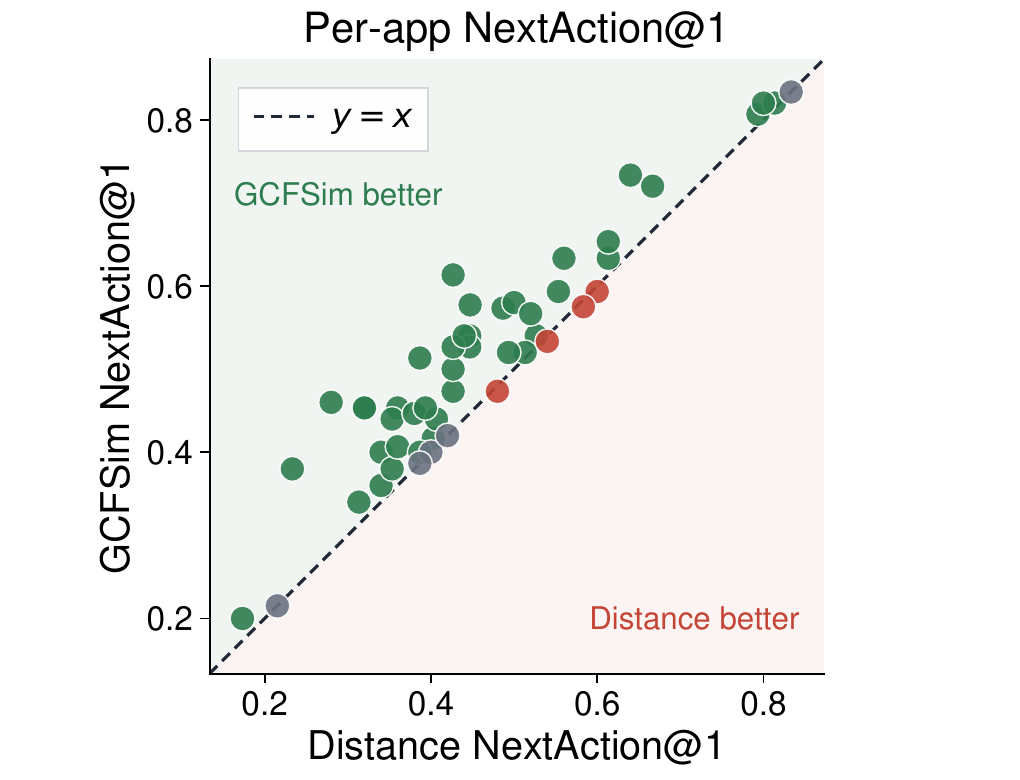}
        \caption{\textbf{Per application retrieval}}
        \label{fig:per_app_scatter}
    \end{subfigure}%
    \hfill%
    \begin{subfigure}[t]{0.31\textwidth}
        \centering
        \includegraphics[width=\linewidth]
        {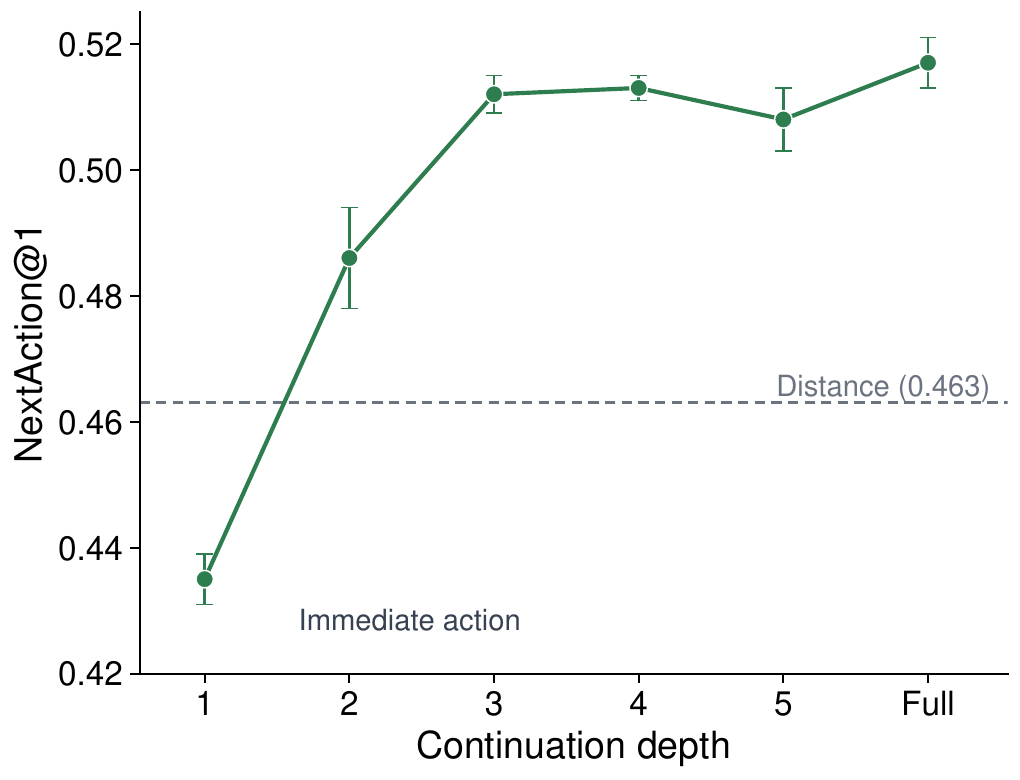}
        \caption{\textbf{Continuation depth}}
        \label{fig:recursion_depth}
    \end{subfigure}%
    \hfill%
    \begin{subfigure}[t]{0.31\textwidth}
        \centering
        \includegraphics[width=\linewidth]
        {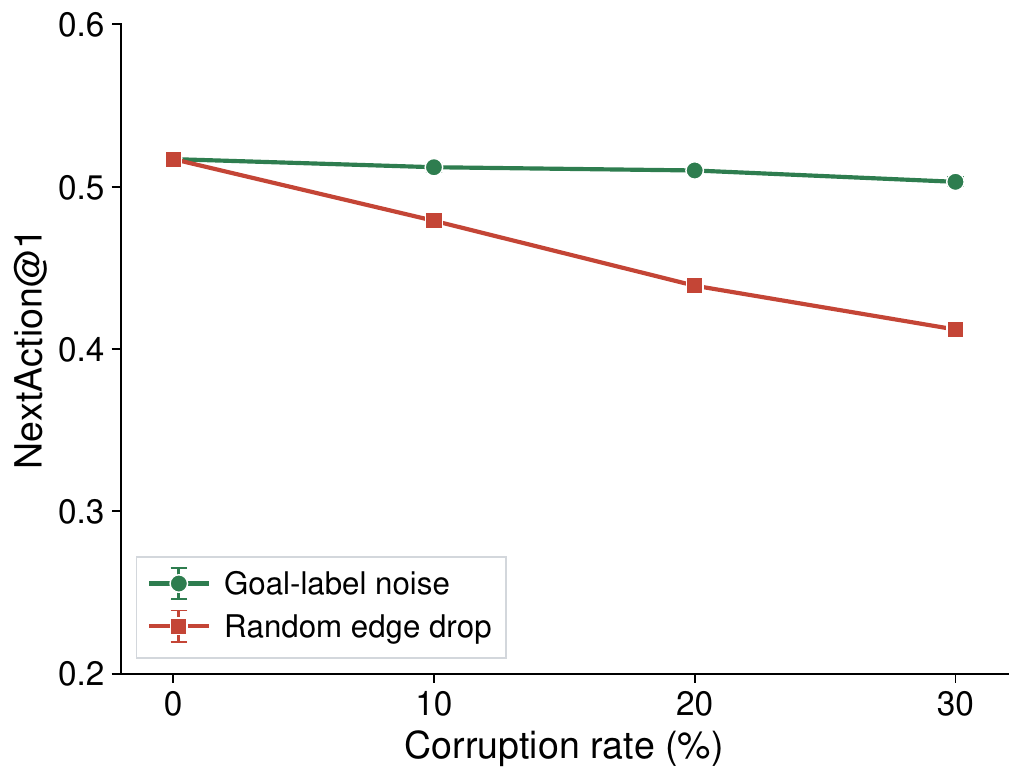}
        \caption{\textbf{Graph robustness}}
        \label{fig:graph_robustness_plot}
    \end{subfigure}

    \caption{
    \textbf{Downstream utility and analysis of functional retrieval.}
    \textbf{(a)} GCFSim memory gives the highest non oracle Success Rate for all
    seven frozen agents.
    \textbf{(b)} GCFSim improves \textsc{NextAction@1} over Goal Distance for
    most applications.
    \textbf{(c)} Adding continuation structure beyond immediate optimal actions
    substantially improves retrieval, with most gains reached by depth $3$.
    \textbf{(d)} GCFSim is robust to goal annotation noise, while missing graph
    edges cause larger degradation.
    }
    \label{fig:main_analysis}
\end{figure*}

\paragraph{Closed-loop multi-step evaluation.}
We evaluate three frozen agents over observed application graphs,
repeating retrieval and action prediction at each state while
executing valid suboptimal actions without resetting.
Table~\ref{tab:multistep_agents_main} shows that GCFSim improves
application-macro Task Success over Goal Distance for MAI-UI-8B
($.32$ vs.\ $.29$), UI-TARS-1.5-7B ($.20$ vs.\ $.17$), and
Qwen2.5-VL-7B ($.16$ vs.\ $.14$), with paired 95\% CIs
$[+.014,+.047]$, $[+.009,+.051]$, and $[+.003,+.037]$.
Interaction steps and episode time remain comparable
(differences $\leq 0.24$ steps and $159$ ms).
Further details appear in Appendix~\ref{app:agent_multistep}.

\paragraph{Live-device evaluation.}
We further evaluate 20 Android applications (five tasks/app,
five seeds), executing actions directly on running devices.
GPT-4o judges goal reach using the interaction trajectory,
user goal, and target-node description. GCFSim achieves
34.2\% goal reach versus 28.6\% for Goal Distance and
24.2\% without memory, improving over Goal Distance by
5.60 percentage points (paired seed-level 95\% CI:
$[+2.48,+8.72]$). See Appendix~\ref{app:live_device}
for details.

\paragraph{Functional retrieval under ambiguous goal distance.}
Goal Distance cannot distinguish states that have the same remaining
distance but require different next decisions. On queries where
same-distance candidates span multiple functional continuation
classes and a functionally compatible candidate remains available,
GCFSim outperforms Goal Distance for all seven agents. The largest
gains occur for MAI-UI-8B ($.591$ vs.\ $.526$) and MAI-UI-2B
($.596$ vs.\ $.556$), supporting the benefit of functional
continuation when distance alone is ambiguous
(Appendix~\ref{app:distance_ambiguity}).

\subsection{What Drives Functional Retrieval?}
\label{sec:supervision_analysis}
\paragraph{Supervision relation.}
We isolate the effect of the supervision target using a strict shared-pair
control. All variants receive identical state-pair instances and serialized
batch schedules and use the same screenshot--goal encoder, metric architecture,
loss formulation, optimization, and training budget; only the supervision
relation changes.

In addition to visual similarity and goal distance, we consider an
\emph{Abstract-Q} relation based on the set of abstract graph-optimal next
actions,
$\mathcal A_\phi^*(s,g)=\{\phi(e):e\in E_g^*(s)\}$.
Two states are Abstract-Q equivalent when
$\mathcal A_\phi^*(s_i,g)=\mathcal A_\phi^*(s_j,g)$.
This captures immediate optimal-action compatibility but ignores the
continuation structure reached after those actions; it therefore corresponds
to the depth-$1$ version of our continuation abstraction.

Table~\ref{tab:supervision_ablation} shows that functional continuation provides
the strongest retrieval under this control. Visual supervision reaches
$.333{\pm}.007$ \textsc{NextAction@1}, while goal-distance supervision improves
to $.446{\pm}.005$. Abstract-Q supervision reaches $.409{\pm}.003$, whereas
full recursive functional continuation achieves $.486{\pm}.004$, improving
over goal distance by $+.040$ and over Abstract-Q by $+.077$. Functional
supervision also achieves the highest \textsc{Conflict NA} ($.361$),
\textsc{GoalFlip} ($.585$), and \textsc{Equiv@1} ($.569$). 
Thus, its advantage persists when training examples and optimization are
controlled: goal distance captures coarse progress and Abstract-Q captures
immediate decision compatibility, whereas recursive continuation additionally
distinguishes the goal-directed futures reached by those decisions.
Qualitative examples of this distinction are provided in
Appendix~\ref{app:qualitative_abstract_q},
Fig.~\ref{fig:abstract_q_examples}. Further details of the shared pair control and supervision relations are
provided in Appendix~\ref{app:controlled_supervision}.

\paragraph{Is recursive continuation necessary?}
We next ask whether the benefit of functional supervision can be explained by
matching only the immediately optimal actions. We truncate the continuation
teacher at depth $h$. At $h=1$, two states are equivalent when they expose the
same set of abstract optimal next actions. Larger values of $h$ additionally
capture the states reached by those actions and their subsequent continuations.

Figure~\ref{fig:main_analysis}c shows a clear benefit from this recursive
structure. \textsc{NextAction@1} increases from $.436$ at $h=1$ to $.486$
at $h=2$ and $.511$ at $h=3$, approaching $.517$ with full recursion.
Full recursion improves over $h=1$ by $+.080$
(95\% CI $[+.061,+.099]$), whereas the difference between $h=3$ and full
recursion is only $+.005$ (95\% CI $[-.007,+.017]$)
(Table~\ref{tab:depth_pairwise}).
Thus, matching immediate optimal actions alone does not explain the full
benefit of functional supervision. Most of the additional information is
captured within the first few continuation levels, while the full construction
avoids choosing a fixed horizon. Full depth results are provided in
Appendix~\ref{app:recursion_depth}.

\paragraph{Loss decomposition and sensitivity.}
Additional loss ablations show that supervised contrastive, NT-Xent, and
goal-flip terms make statistically distinguishable contributions, while BCE
and online hard-negative terms have smaller marginal effects. Performance is
also stable for nonzero
$\lambda_{\mathrm{flip}}\in\{0.5,1,2,4\}$; detailed results are provided in
Appendix~\ref{app:loss_ablation} and
Appendix~\ref{app:flip_sensitivity}.

\paragraph{Sensitivity to transition abstraction $\phi$.}
Collapsing all transitions into one class reduces
\textsc{NextAction@1} from .517 to .465, while $K=2$ reaches
.513. Here, $K$ denotes transition labels, not functional state
classes: recursive continuation induces 26.5 classes per goal
and distinguishes 65.4\% of same-distance pairs. Persistent
controls account for only 2.0\% of edges at the 50\% threshold
and occur similarly across clusters (1.31\% vs.\ 1.57\%).
On control-independent subsets, $K=2$ still outperforms $K=1$
at both 50\% (.482 vs.\ .437; 95\% CI $[.025,.065]$) and
30\% (.461 vs.\ .419; 95\% CI $[.021,.063]$), showing that
its advantage is not simply explained by persistent-control
identity (Appendix~\ref{app:transition_abstraction}).

\paragraph{Robustness to imperfect exploration graphs.}
We perturb training supervision while keeping test queries, candidate
memories, and evaluation ground truth fixed. With 20\% goal-label
corruption, \textsc{NextAction@1} retains 98.7\% of clean performance
(.510), whereas removing 20\% of training edges reduces it to .439
(84.9\% retention), indicating greater sensitivity to incomplete
exploration (Appendix~\ref{app:graph_robustness}).

\subsection{Where Do the Remaining Retrieval Errors Come From?}
\label{sec:failure_analysis}
We distinguish memory coverage from retrieval ranking. Transferable
optimal guidance exists somewhere in memory for .904 of queries,
while NAOracle@3 reaches .675 compared with GCFSim's
\textsc{NextAction@1} of .517. Functional ranking errors account
for 70.6\% of remaining top-1 failures, identifying candidate ranking
as the main remaining bottleneck (Appendix~\ref{app:failure_analysis}).

\section{Conclusion and Limitations}

We introduced GCFSim, a goal-conditioned approach to retrieving useful
application memory for GUI navigation. By learning from graph-derived
functional continuation rather than visual similarity or goal progress
alone, GCFSim improves retrieval across 49 mobile applications and
first-action selection for frozen GUI agents. It also improves
closed-loop task success over observed graph transitions and achieves
higher live-device goal reach on 20 Android applications.

GCFSim assumes prior exploration and application-specific training,
so performance depends on graph coverage and may degrade under
application drift. Its functional teacher relies on automatically
generated goal targets and transition abstraction $\phi$, which may
introduce noise or omit fine-grained distinctions. Although each
application requires a separate checkpoint, the additional offline
training overhead is small. Finally, while the live-device evaluation
demonstrates online interaction within previously explored applications,
it uses GPT-4o-based success judgments and does not establish zero-shot
generalization to unseen applications or versions.

\subsection*{Broader Impact Statement}
GCFSim aims to improve the efficiency and reliability of GUI agents through goal-conditioned application-memory retrieval, with potential applications in digital accessibility, assistive technologies, and routine task automation. However, improved GUI navigation capabilities could also facilitate unauthorized interactions, unwanted automation, or unintended actions in applications involving sensitive information or consequential decisions.
Our corpus is constructed through automated exploration of mobile applications on researcher-controlled devices. To mitigate privacy risks, we apply an anonymization pipeline to screenshots and associated graph metadata, removing or obscuring detected personal identifiers, including faces, names, usernames, contact information, and credentials, as described in Appendix A.5. Because automated anonymization may be imperfect, residual privacy risks cannot be entirely excluded.
The released corpus is intended for research on GUI navigation and application-memory retrieval rather than identifying or profiling individuals. Deployment in sensitive applications should incorporate appropriate authorization, user confirmation for consequential actions, and privacy safeguards.

\subsection*{Reproducibility Statement}
We provide an anonymous implementation and dataset for review, with public
release planned upon acceptance. The appendix documents application exploration
and graph construction, semantic goal construction, training objectives and
hyperparameters, evaluation metrics, baseline implementations, and downstream
agent evaluation. We additionally provide complete proofs, per-application
corpus statistics, annotation-validation results, and robustness and ablation
experiments. Together with the released code and data, these materials specify
the components required to reproduce the reported experiments.
\bibliography{references}
\bibliographystyle{tmlr}

\clearpage
\appendix
\raggedbottom

\appendix

\section{Application Exploration and Graph Construction}
\label{app:graph_construction}

We construct an application-specific directed interaction graph
$G_a=(V_a,E_a)$ by automatically exploring each mobile application on physical
Android or HarmonyOS devices. Nodes correspond to observed UI states, and
directed edges correspond to interactions actually executed on the device.
Importantly, we separate \emph{graph observation} from \emph{semantic
post-processing}: screenshots, UI hierarchies, executed actions, and graph
connectivity are collected during exploration, whereas the natural-language
descriptions and user intents used by the functional teacher are generated
afterward from the observed graph.

\subsection{Automated Application Exploration}
\label{app:exploration_details}

\paragraph{Exploration episodes.}
Each exploration episode begins by resetting the application to a stable
canonical start state. The reset procedure force-stops and relaunches the
configured application, optionally scrolls toward the top of the initial page,
and invokes a GUI agent with an application-specific reset instruction when
additional navigation is required. Exploration is restricted to the configured
application package; an episode is terminated when the foreground application
leaves that package.

We combine three complementary exploration strategies.
\textbf{Random walk} executes available UI interactions for a bounded number of
steps and primarily discovers new trajectories.
\textbf{Local BFS} first reaches an anchor state and then explores multiple
previously untried outgoing interactions, returning to the anchor between
branches.
\textbf{Model-guided BFS} prioritizes previously observed states that retain
unexplored interactions, navigates back to a selected state, and applies the
same local branching procedure. The exploration schedule progressively permits
deeper trajectories as graph construction proceeds.

\paragraph{Interactive-element discovery.}
For a newly observed screenshot, a multimodal VLM extracts actionable elements
using the screenshot as its primary input. The prompt first identifies the
single topmost interactive surface and excludes controls belonging to inactive
background layers when a dialog, sheet, popup, menu, drawer, or similar overlay
is active. It then extracts stable application-level navigation controls,
including tabs, menus, settings entries, and other actionable regions, together
with their bounding boxes and short action descriptions.

The extraction suppresses dynamic or undesirable interaction targets such as
advertisements, repeated content items, personal content, temporary values,
destructive actions, and background controls beneath active overlays. Scroll
and horizontal-swipe actions may additionally be synthesized from the spatial
arrangement of detected controls. Each detected element is stored with its
action type, interaction region, description, and visual features.

Before a previously stored tap-like action is executed on a revisited state,
the live crop at the stored interaction region is compared with its
discovery-time visual feature. Actions whose appearance has changed beyond the
configured similarity threshold are not executed, reducing errors from dynamic
UI content.

\paragraph{State identification.}
After each interaction, the resulting screenshot is matched against previously
observed graph nodes through four progressively more semantic stages:
(i) high-confidence visual similarity,
(ii) joint visual and UI-structure similarity,
(iii) consistency with the action-description sequence from a graph root, and
(iv) similarity of the screen's navigational purpose.

For the final stage, a VLM extracts a compact screen identity consisting of the
active top-level tab, active subtab or filter when applicable, and a
one-sentence functional \emph{page purpose}. The screenshot is treated as the
primary evidence; recent action history and known interactive actions are used
only to disambiguate visually ambiguous states. When an overlay is present,
the prompt treats the foreground overlay rather than the obscured page as the
active state.

Candidate nodes are first filtered by page-purpose embedding similarity. A
second text-only VLM then conservatively determines whether the query and a
candidate represent the same navigational purpose, using page purpose as the
primary signal and action paths as supporting context. If no candidate passes
the configured criteria, the screenshot becomes a new graph node.

\paragraph{Observed transitions.}
Whenever an executed interaction moves the application from state $s$ to
state $s'$, we add a directed edge $(s,s')$ containing the observed action
type, interaction description, and region. Duplicate observations of the same
source--target interaction are deduplicated. Thus, graph connectivity reflects
device-observed transitions rather than VLM-predicted transitions.

\paragraph{Backtracking and exploration control.}
For BFS-style exploration, returning from a newly explored branch to its anchor
uses two stages. First, a multimodal VLM compares the child and parent
screenshots and predicts a single local inverse action, such as switching back
to the previous navigation tab, reversing a scroll or swipe, collapsing an
expanded menu, selecting the previous subtab, or using back navigation. The
resulting state is verified visually and structurally against the intended
parent. If local reversal fails, the application is reset and a known
root-to-anchor graph path is replayed using the GUI agent.

For model-guided BFS, candidate states are ranked using their number and
fraction of unexplored actions, graph depth, visit count, page description, and
the semantic nature of remaining controls. The prompt favors states likely to
expose new application structure while preferring shallower and less repeatedly
visited states when exploration value is otherwise similar. These VLM calls
affect graph coverage but do not directly generate the functional labels used
to train GCFSim.

\subsection{Semantic Post-processing}
\label{app:semantic_postprocessing}

Once exploration is complete, we freeze the observed graph and run a separate
semantic post-processing pipeline. No device actions or new graph transitions
are introduced during this stage. The teacher-relevant pipeline consists of
four semantic annotations: node descriptions, transition descriptions,
path-level intents, and destination-level user intents.

Table~\ref{tab:semantic_annotation_pipeline} summarizes their provenance.

\begin{table}[H]
\centering
\small
\caption{
\textbf{Semantic annotations used to construct goal-conditioned graph
supervision.} Observed screenshots, actions, and topology are fixed before
semantic post-processing.
}
\label{tab:semantic_annotation_pipeline}
\begin{tabular}{p{0.18\linewidth}p{0.36\linewidth}p{0.36\linewidth}}
\toprule
\textbf{Annotation} & \textbf{Inputs} & \textbf{Output} \\
\midrule

Page description &
Node screenshot and exploration-time page summary &
High-, medium-, and low-level description of the active UI surface \\

Transition description &
Source/target descriptions, observed action metadata, interaction-region
location, and optional action crops &
Low-level visual grounding description and high-level functional action \\

Path intent &
Alternating descriptions of states and observed transitions along a
root-to-node shortest path &
User-facing path goals and reliability score in $[0,5]$ \\

User intent &
Destination-state description, selected path goals, and outgoing-transition
descriptions &
Natural-language navigation goals associated with the destination state \\

\bottomrule
\end{tabular}
\end{table}

\paragraph{Node-level page descriptions.}
For each observed node, a multimodal VLM receives its screenshot and the weaker
page summary produced during exploration. It generates three description
levels: a high-level functional purpose, a medium-level description of major
regions and page state, and a low-level description of stable visible content.
The prompt restricts the description to the active foreground surface, avoids
exhaustive element enumeration, and prohibits inference of navigation goals or
outgoing transitions.

\begin{tcolorbox}[
    colback=gray!3,
    colframe=gray!40,
    boxrule=0.5pt,
    arc=2pt,
    left=7pt,
    right=7pt,
    top=6pt,
    bottom=6pt,
    title=\textbf{Abridged page-description prompt},
    fonttitle=\small,
    fontupper=\small
]
\textbf{Task.}
Describe only the visible \emph{active UI surface}. If a modal, dialog, popup,
bottom sheet, dropdown, picker, menu, or other overlay is open, treat that
foreground surface as the page being described.

\medskip
\textbf{Output.}
Produce a high-level functional purpose, a medium-level description of the
main regions and state, and a low-level description of stable visible labels
and content.

\medskip
\textbf{Constraints.}
Do not infer navigation goals or outgoing transitions, and do not report
coordinates, element identifiers, confidence values, or inactive background
content.
\end{tcolorbox}

\paragraph{Transition descriptions.}
For each directed source--target pair, all observed parallel interactions are
processed together. The VLM receives the source and target page descriptions,
observed edge metadata, interaction regions, and, when available, crops of the
acted-on controls. Similar parallel actions may be grouped into a common action
cluster.

Each cluster receives a low-level description for visual grounding and a
high-level description of the generalized functional action. Bounding boxes
are used only to infer coarse locations such as \emph{top-right} or
\emph{bottom navigation}; raw coordinates are not included. Dynamic labels,
personal names, prices, counts, and other transient attributes are explicitly
discouraged.

\begin{tcolorbox}[
    colback=gray!3,
    colframe=gray!40,
    boxrule=0.5pt,
    arc=2pt,
    left=7pt,
    right=7pt,
    top=6pt,
    bottom=6pt,
    title=\textbf{Abridged transition-description prompt},
    fonttitle=\small,
    fontupper=\small
]
\textbf{Task.}
Describe each observed action between the source and target UI states.

\medskip
\textbf{Low level.}
Describe what control should be visually located, including its stable
appearance, visible label or icon when applicable, component type, and rough
screen location.

\medskip
\textbf{High level.}
Describe the generalized functional action performed by the interaction.

\medskip
\textbf{Constraints.}
Group visually and functionally equivalent parallel actions. Prefer stable
descriptions over personal, product-specific, price-specific, or temporary
content. Do not output raw coordinates or infer an unobserved transition.
\end{tcolorbox}

\paragraph{Path-level navigation intents.}
To provide context for destination-state goal generation, we enumerate shortest
paths from each graph root to each reachable node. For every path, the VLM
receives the alternating sequence of node descriptions and observed transition
descriptions and generates
(i) concise user-facing goals supported by that path and
(ii) a reliability score from $0$ to $5$.

The reliability prompt favors direct, stable, reusable routes and penalizes
loops, unnecessary detours, repeated section switching, and interactions tied
to dynamic or personalized content. Candidate paths are first ordered by this
score. A second text-only VLM selects at most three paths per destination,
favoring reliable paths that provide semantically or structurally diverse
routes and avoiding near-duplicates that differ only through scrolling.

These path-level goals provide context for destination-intent generation; they
are not treated as additional graph states or transitions.

\begin{tcolorbox}[
    colback=gray!3,
    colframe=gray!40,
    boxrule=0.5pt,
    arc=2pt,
    left=7pt,
    right=7pt,
    top=6pt,
    bottom=6pt,
    title=\textbf{Abridged path-intent prompt},
    fonttitle=\small,
    fontupper=\small
]
Given one observed root-to-node navigation trajectory, generate concise
user-facing goals describing why a user would follow the path and assign a
reliability score from $0$ to $5$. Favor direct, stable, general paths aligned
with the final state, and penalize loops, detours, or navigation that depends on
personalized or temporary content.
\end{tcolorbox}

\subsection{Automatic User-Intent and Goal Generation}
\label{app:intent_generation}

The goals used by the graph teacher are generated at the
\emph{destination-state} level. For every observed node $v$, a text-only VLM
receives
(i) its multi-level page description,
(ii) goals associated with its selected root-to-$v$ paths, and
(iii) descriptions of its outgoing interactions.

The model produces concise commands that a user could naturally provide to a
navigation agent, covering different levels of specificity from broad page
purpose to specific capabilities available on the current state. Crucially,
the prompt excludes goals corresponding to outgoing transitions: if an
interaction from $v$ leads to another state, the capability of that successor
should not be described as a goal satisfied by $v$. Dynamic, personalized,
product-specific, price-specific, badge-specific, timestamp-specific, and other
transient details are also excluded.

\begin{tcolorbox}[
    colback=gray!3,
    colframe=gray!40,
    boxrule=0.5pt,
    arc=2pt,
    left=7pt,
    right=7pt,
    top=6pt,
    bottom=6pt,
    title=\textbf{Abridged user-intent generation prompt},
    fonttitle=\small,
    fontupper=\small
]
\textbf{Task.}
Generate possible user intents for the \emph{current screen only}. Write each
intent as a natural command to a navigation agent, covering broad page-level,
section-level, and specific current-screen capabilities.

\medskip
\textbf{Target constraint.}
Do not include goals corresponding to outgoing edges. If an action appears
among the outgoing edges, assume that its destination goal belongs to another
screen/state rather than the current one.

\medskip
\textbf{Content constraint.}
Exclude dynamic, personal, product-specific, price-specific, badge-specific,
timestamp-specific, and other temporary details.
\end{tcolorbox}

Each generated intent $g$ is attached to the destination node $v$ for which it
was produced. Consequently, $v$ defines an \emph{exact target} of $g$ in the
graph teacher. The resulting goals are therefore automatically generated from
observed UI states and their graph context; they are not independently
human-authored task descriptions.

Given an intent $g$, we first define its exact target set $T_g$ from its
associated destination state(s). The semantic target expansion described in
Appendix~\ref{app:semantic_targets} may subsequently include other observed
states whose associated goal descriptions indicate that they satisfy the same
goal, yielding $T_g^{\mathrm{sem}}$. The fixed observed graph and semantic target set $T_g^{\mathrm{sem}}$ then
determine
\[
D_g(s),\; E_g^*(s),\; C_g(s),
\]
i.e., semantic goal distance, graph-optimal transitions, and functional
continuation classes.

Accordingly, an ``optimal'' transition in our experiments means optimal
\emph{within the observed interaction graph}; it does not assert global
optimality over application transitions that were never discovered during
exploration.

Semantic post-processing uses structured JSON outputs. Node descriptions,
transition descriptions, path intents, path selection, and user-intent
generation use temperature $0$ and seed $42$; complete prompts and model
configurations are provided with the released implementation.

\paragraph{Goal selection and data splits.}
For each application, we select at most 24 unique generated intents
with at least one valid target state. Multi-target intents are
prioritized, and remaining slots are filled using a deterministic
hash-based ordering of single-target intents with a fixed seed.
The selected goals are then deterministically shuffled per
application and divided approximately 60/20/20 into training,
validation, and test sets, yielding 14/5/5 goals when 24 are
available. Across 49 applications, this produces 686 training,
245 validation, and 245 test goals, corresponding to 2,403
test queries. The same fixed splits are used for all learned
methods, each evaluated with three training seeds.
\label{app:goal_splits}

\subsection{Observed and Generated Information}
\label{app:graph_provenance}

The corpus preserves the distinction between physical observations and
model-generated semantic metadata:

\begin{itemize}
    \item \textbf{Observed on device:} screenshots, UI hierarchies, executed
    interactions, interaction regions, and graph connectivity.

    \item \textbf{Generated during exploration:} actionable-element
    descriptions, compact page-purpose information used for localization,
    local undo suggestions, and BFS exploration priorities.

    \item \textbf{Generated after exploration:} multi-level page descriptions,
    transition descriptions, path-level goals and reliability scores, and
    destination-level user intents.
\end{itemize}

Only the final group, together with the frozen observed topology, contributes
semantic information to construction of the goal-conditioned functional
teacher. Exploration-time VLM decisions influence graph coverage and
localization but are not themselves continuation-class labels.

The post-processing pipeline additionally generates navigation plans and
GUI-agent reasoning samples for separate downstream uses. These artifacts are
\emph{not} used to construct $T_g^{\mathrm{sem}}$, $D_g$, $E_g^*$, or $C_g$,
and are therefore not part of GCFSim's functional-supervision definition.

\begin{figure}[H]
    \centering
    \includegraphics[
        width=0.98\textwidth,
        keepaspectratio
    ]{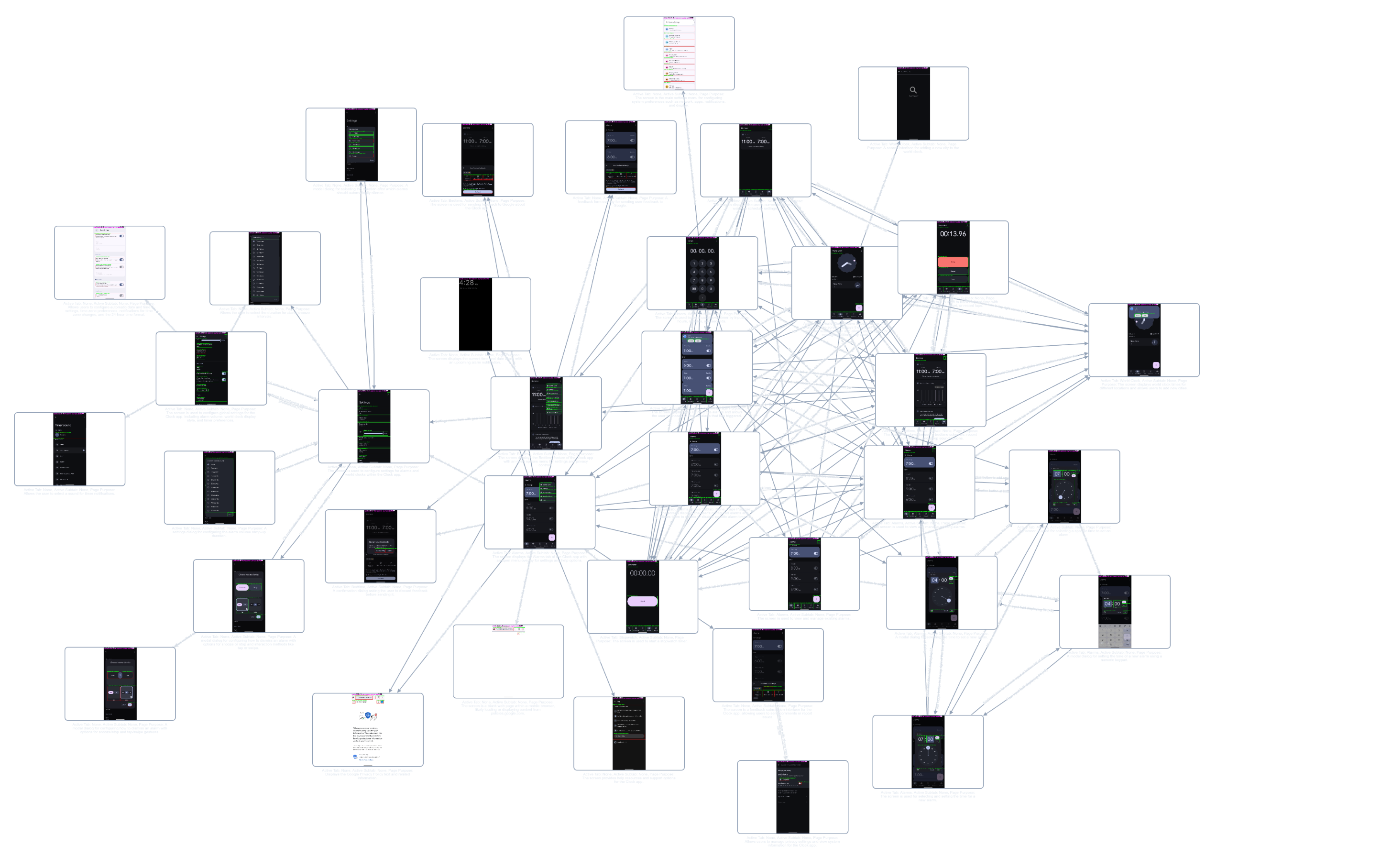}
    \caption{
    \textbf{Example explored application graph.}
    Representative interaction graph constructed for one application during
    offline exploration. Nodes correspond to observed UI states and display their
    associated screenshots, while directed edges correspond to interactions
    executed on the device. The dense branching and cross-links illustrate the
    scale and structural diversity of the application-specific memories used in
    our corpus.
    }
    \label{fig:graph_example2}
\end{figure}

Figure~\ref{fig:graph_example2} shows a representative explored application
graph, illustrating the branching structure and diversity of UI states captured
during offline exploration.

\subsection{Dataset Anonymization} \label{app:dataset_anonymization} Prior to public release, we apply an automated anonymization pipeline to the explored application graphs to remove potentially identifying information about third parties while preserving the visual and semantic structure required for navigation research. Anonymization is performed consistently across screenshots and their associated textual graph artifacts. For each observed screenshot, we detect faces using YuNet and extract visible text and corresponding image regions using EasyOCR. OCR text is screened using regular-expression rules for common personal identifiers, including names, usernames, email addresses, and phone numbers. A text VLM is additionally used to audit uncertain OCR fields and the low-level node and transition descriptions for potentially identifying content. Detected entities from these sources are consolidated into an application-level registry and assigned deterministic typed placeholders, such as \texttt{[PERSON\_1]}, \texttt{[USERNAME\_1]}, and \texttt{[EMAIL\_1]}, so that repeated occurrences of the same entity are anonymized consistently across the graph. In the released screenshots, detected faces are blurred and text regions containing personal information are replaced with either type-preserving synthetic text, category labels (e.g., \texttt{NAME}, \texttt{EMAIL}, or \texttt{USERNAME}), or background-colored masks when a meaningful replacement is not appropriate. Registered entities are simultaneously replaced throughout the corresponding JSON artifacts, including node descriptions, transition descriptions, user intents, UI information, and other graph metadata. Learned embeddings are removed from the released artifacts, and credentials or API keys present in metadata are explicitly redacted. This procedure preserves observed graph connectivity and non-sensitive application content while preventing third-party identifying information from being propagated through either the visual or textual representation of a graph node.

\subsection{Corpus Statistics}
\label{app:corpus_statistics}

\begin{table}[H]
\centering
\caption{\textbf{Per-application statistics of the 49-app navigation corpus.}
UI states and transitions correspond to nodes and directed edges in the
explored application graphs. Intents are unique automatically generated
navigation goals associated with observed destination states.}
\label{tab:full_corpus_stats}

\renewcommand{\arraystretch}{1.05}
\resizebox{\textwidth}{!}{%
\begin{tabular}{
    lrrr@{\hspace{1.2em}}
    lrrr@{\hspace{1.2em}}
    lrrr
}
\toprule
\textbf{Application} & \textbf{States} & \textbf{Trans.} & \textbf{Intents} &
\textbf{Application} & \textbf{States} & \textbf{Trans.} & \textbf{Intents} &
\textbf{Application} & \textbf{States} & \textbf{Trans.} & \textbf{Intents} \\
\midrule

AliExpress & 214 & 846 & 1,042 &
Walmart & 152 & 867 & 702 &
Google Play Store & 133 & 790 & 588 \\

Baidu (HarmonyOS) & 348 & 1,680 & 1,710 &
Clock & 37 & 255 & 150 &
Breaking News & 17 & 33 & 71 \\

Weibo (HarmonyOS) & 335 & 1,343 & 1,674 &
Instagram & 199 & 634 & 948 &
AutoScout24 & 59 & 462 & 257 \\

Trip.com & 310 & 987 & 1,589 &
OsmAnd & 178 & 1,137 & 829 &
Books (HarmonyOS) & 134 & 601 & 634 \\

wikiHow & 120 & 595 & 442 &
Yahoo Finance & 99 & 685 & 470 &
Wallet (HarmonyOS) & 95 & 313 & 406 \\

AccuWeather & 140 & 854 & 630 &
Temu & 228 & 1,467 & 1,166 &
Bloomberg & 137 & 1,116 & 627 \\

LinkedIn & 257 & 1,021 & 1,231 &
TikTok & 317 & 1,469 & 1,486 &
Markor & 62 & 377 & 278 \\

Xiaohongshu (HarmonyOS) & 249 & 1,281 & 1,201 &
Yelp & 76 & 508 & 331 &
Chrome & 149 & 635 & 705 \\

YouTube & 289 & 1,205 & 1,304 &
Spotify & 119 & 802 & 547 &
Ctrip (HarmonyOS) & 494 & 1,677 & 2,521 \\

Alibaba (HarmonyOS) & 199 & 935 & 961 &
Target & 109 & 625 & 508 &
IMDb & 98 & 491 & 423 \\

SSENSE & 107 & 1,008 & 319 &
Dongqiudi News (HarmonyOS) & 339 & 1,728 & 1,271 &
Settings & 139 & 434 & 628 \\

Wish & 141 & 987 & 646 &
DiDi (HarmonyOS) & 157 & 836 & 711 &
Uber Eats & 185 & 990 & 875 \\

Amazon & 218 & 1,078 & 1,042 &
Outlook & 171 & 1,026 & 740 &
BBC Sport & 126 & 807 & 531 \\

AP News & 115 & 638 & 498 &
Simple Calendar Pro & 41 & 172 & 181 &
Game Center (HarmonyOS) & 96 & 521 & 439 \\

Huawei ToDo (HarmonyOS) & 141 & 712 & 590 &
VLC (HarmonyOS) & 46 & 363 & 182 \\

X & 179 & 850 & 766 &
eBooks Reader & 63 & 379 & 234 &
Home Workout & 141 & 308 & 636 \\

Babbel & 44 & 231 & 174 &
Google Maps & 101 & 395 & 457 &
& & & \\

\midrule
\multicolumn{12}{c}{
\textbf{Total: 49 apps, 7,903 states, 39,154 transitions,
36,351 navigation intents}} \\
\bottomrule
\end{tabular}%
}
\end{table}

\section{Semantic Goal Target Expansion}
\label{app:semantic_targets}

Each automatically generated user intent is initially associated with the
observed destination state for which it was produced, yielding an exact target
set $T_g$. However, semantically equivalent navigation goals may be generated
with different surface forms for multiple states. Restricting goal completion
to exact intent-string matches would therefore miss states that satisfy the
same goal under a different description.

Let $\mathcal{G}(v)$ denote the set of generated goal descriptions associated
with state $v$. We use a separate frozen semantic text encoder
$E_{\mathrm{sem}}$ to compare goal descriptions and define
\begin{equation}
q(v,g)
=
\max_{g'\in\mathcal{G}(v)}
\cos\!\left(
E_{\mathrm{sem}}(g),
E_{\mathrm{sem}}(g')
\right).
\label{eq:app_semantic_goal_score}
\end{equation}
In our implementation, $E_{\mathrm{sem}}$ is the frozen
\texttt{all-mpnet-base-v2} encoder based on MPNet~\citep{song2020mpnet},
used only for teacher construction; it is not an input to the learned GCFSim
representation.

The exact target set is
\begin{equation}
T_g
=
\left\{
v\in V_a:
g\in\mathcal{G}(v)
\right\},
\end{equation}
and we conservatively expand it as
\begin{equation}
T_g^{\mathrm{sem}}
=
T_g
\cup
\left\{
v\in V_a:
q(v,g)\ge\tau_g
\right\}.
\label{eq:app_semantic_target_set}
\end{equation}
Unless otherwise stated, $\tau_g=0.95$.

This expansion is used only to identify alternative observed states whose
associated goal descriptions strongly match $g$; semantic similarity between
arbitrary UI states does \emph{not} define functional equivalence. Once
$T_g^{\mathrm{sem}}$ is fixed, goal distances, optimal graph transitions, and
continuation classes are computed as in
Sec.~\ref{sec:functional_equivalence}.

\section{Transition Abstraction Sensitivity and Graph Robustness}
\label{app:sensitivity_robustness}

\subsection{Transition Abstraction}
\label{app:transition_abstraction}

The continuation construction associates each graph transition $e$ with an
abstract type $\phi(e)$. Our default mapping uses nine broad interaction
intents:
\emph{scroll, dismiss, input, select, open, navigate, play, purchase,} and
\emph{share}, together with a residual \emph{other} category.

We compare three abstraction families:
\begin{itemize}
    \item \textbf{Manual:} the default nine interaction intents plus
    \emph{other};
    \item \textbf{Identity:} each transition description is retained as its
    own transition type;
    \item \textbf{Semantic:} transition descriptions are clustered
    automatically in a frozen semantic embedding space.
\end{itemize}

For semantic clustering, let $d(e)$ denote the transition description. Using
the frozen MPNet semantic encoder introduced in
Appendix~\ref{app:semantic_targets}, we compute
\[
h(e)
=
\frac{E_{\mathrm{sem}}(d(e))}
{\|E_{\mathrm{sem}}(d(e))\|_2},
\qquad
\phi_K(e)
=
\operatorname{KMeans}_K(h(e)).
\]
The clustering is independent of the user goal and uses no goal distances,
target labels, continuation classes, or evaluation outcomes. For each $K$, we
recompute the continuation classes and retrain GCFSim using the same data
split, architecture, optimization procedure, and retrieval protocol.

\begin{figure}[H]
    \centering
    \includegraphics[width=0.5\linewidth]
    {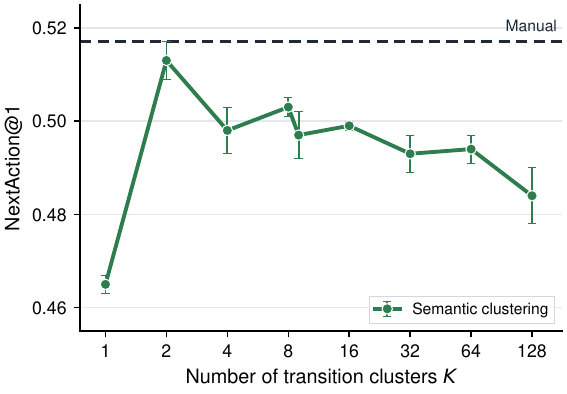}
    \caption{
    \textbf{Transition abstraction sensitivity.}
    Collapsing all transitions into one class reduces retrieval quality,
    while performance is relatively stable once multiple transition types
    are retained.
    }
    \label{fig:phi_sensitivity}
\end{figure}

\begin{table}[H]
\centering
\small
\caption{
\textbf{Sensitivity to transition abstraction $\phi$.}
Semantic variants cluster transition descriptions using a frozen semantic
encoder. Results use application macro averaging and report
mean$\pm$standard deviation across three seeds.
}
\label{tab:app_phi_ablation}

\resizebox{0.76\linewidth}{!}{%
\begin{tabular}{lcccc}
\toprule
\textbf{Abstraction}
& \textbf{$K$}
& \textbf{NA@1}
& \textbf{Conflict NA}
& \shortstack{\textbf{OptimalAction}\\\textbf{SemSim@1}} \\
\midrule

Identity & N/A
& $.504{\pm}.006$
& $.390{\pm}.009$
& $.633{\pm}.003$ \\

\midrule

Semantic & 1
& $.465{\pm}.002$
& $.346{\pm}.004$
& $.614{\pm}.003$ \\

Semantic & 2
& $.513{\pm}.004$
& $.399{\pm}.002$
& $.634{\pm}.001$ \\

Semantic & 4
& $.498{\pm}.005$
& $.386{\pm}.011$
& $.639{\pm}.002$ \\

Semantic & 8
& $.503{\pm}.002$
& $.390{\pm}.008$
& $.641{\pm}.002$ \\

Semantic & 9
& $.497{\pm}.005$
& $.388{\pm}.008$
& $.636{\pm}.003$ \\

Semantic & 16
& $.499{\pm}.001$
& $.384{\pm}.005$
& $.641{\pm}.002$ \\

Semantic & 32
& $.493{\pm}.004$
& $.384{\pm}.002$
& $.642{\pm}.002$ \\

Semantic & 64
& $.494{\pm}.003$
& $.378{\pm}.002$
& $.640{\pm}.001$ \\

Semantic & 128
& $.484{\pm}.006$
& $.368{\pm}.008$
& $\mathbf{.643{\pm}.003}$ \\

\midrule

Manual & $9+\mathrm{other}$
& $\mathbf{.517{\pm}.005}$
& $\mathbf{.401{\pm}.008}$
& $.637{\pm}.004$ \\

\bottomrule
\end{tabular}%
}
\end{table}

As shown in Fig.~\ref{fig:phi_sensitivity}, collapsing all transitions into a
single class reduces \textsc{NextAction@1} from $.517$ to $.465$, indicating
that preserving some distinction between alternative transitions is important.
Once multiple transition types are retained, however, performance becomes much
less sensitive to abstraction granularity. Semantic clustering with only
$K=2$ transition classes reaches $.513$, within $.004$ of the default mapping,
while the identity abstraction reaches $.504$. Across semantic abstractions
from $K=2$ to $K=128$, there is no sharp optimum near the size of the manually
defined vocabulary.

\paragraph{What does the $K=2$ abstraction represent?}
The strong $K=2$ result does not imply that the continuation teacher reduces
states to only two functional classes. The parameter $K$ controls only the
transition abstraction $\phi_K(e)$. Continuation classes are subsequently
constructed recursively from both these transition labels and the continuation
classes of optimal successor states. Consequently, even a small transition
alphabet can induce a substantially richer state partition.

To inspect the two learned transition clusters, we cross-tabulate their
assignments against the manually defined interaction intents. The clusters are
not a clean binary separation such as navigation versus scrolling.
Both clusters contain large numbers of \emph{select} transitions; cluster~0
contains relatively more \emph{open} and \emph{navigate} transitions, whereas
cluster~1 contains relatively more \emph{scroll} and \emph{input} transitions.
For example, \emph{select} contributes 7,603 and 7,462 transitions to clusters
0 and 1, respectively; \emph{open} contributes 5,965 versus 1,468, while
\emph{scroll} contributes 1,380 versus 5,486. Thus, the two clusters provide a
coarse but mixed transition vocabulary rather than two directly interpretable
navigation controls.

We further measure the state partition induced after recursively constructing
$C_g$ under several transition abstractions. Results are shown in
Table~\ref{tab:continuation_class_complexity}.

\begin{table}[H]
\centering
\small
\caption{
\textbf{Continuation-class complexity under different transition abstractions.}
Although $K$ specifies the number of transition labels, recursive continuation
induces many more goal-conditioned state classes. ``Distinguished'' denotes the
fraction of same-distance state pairs assigned to different continuation
classes.
}
\label{tab:continuation_class_complexity}

\resizebox{0.82\linewidth}{!}{%
\begin{tabular}{lcccc}
\toprule
\textbf{Abstraction}
& \shortstack{\textbf{Mean classes}\\\textbf{per goal}}
& \shortstack{\textbf{Median classes}\\\textbf{per goal}}
& \shortstack{\textbf{Unique}\\\textbf{$(g,C_g)$}}
& \shortstack{\textbf{Same-distance}\\\textbf{distinguished}} \\
\midrule
Semantic $K=1$
& 7.34 & 7 & 8,629 & .000 \\

Semantic $K=2$
& 26.54 & 23 & 31,209 & .654 \\

Manual $9+\mathrm{other}$
& 41.69 & 39 & 49,029 & .811 \\

Identity
& 40.13 & 37 & 47,187 & .772 \\
\bottomrule
\end{tabular}%
}
\end{table}

With only two transition labels, the recursive construction therefore induces
an average of $26.54$ continuation classes per goal and distinguishes $65.4\%$
of state pairs that have identical goal distance. The default manual
abstraction induces $41.69$ classes per goal and distinguishes $81.1\%$ of
same-distance pairs. In contrast, with $K=1$, continuation classes largely
encode remaining depth: states at the same goal distance are not further
distinguished.

\paragraph{Persistent-control identification.}
For each graph transition, we first match its bounding box to clickable
or long-clickable nodes in the source state's XML layout using an
intersection-over-union (IoU) threshold of $0.30$. This matching
threshold is distinct from the persistence thresholds used below.
We assign control identities using a hierarchical cascade:
resource ID, accessibility label and class, graph description and
action type, and finally class, spatial bucket, and action type.
Bounding boxes alone are never used to establish identity.
Gestures (scroll and swipe) are excluded from persistent-control
bookkeeping.

An identity is considered persistent within an application if it
appears in at least a fraction $\tau$ of distinct source states
(states with at least one outgoing edge). We evaluate
$\tau\in\{0.30,0.50,0.70\}$.

For each application, edge prevalence is calculated as the percentage
of all graph transitions whose matched control identity is persistent
at threshold $\tau$. Table~\ref{tab:k2_persistent_thresholds}
reports the unweighted arithmetic mean of these per-application
percentages across all 49 applications, including applications with
zero persistent controls. Thus, the reported mean is application-macro
averaged rather than pooled across all corpus transitions.

\begin{table}[H]
\centering
\small
\caption{
\textbf{Persistent-control prevalence under different source-state
coverage thresholds.}
The mean edge prevalence is the unweighted mean of the per-application
edge-prevalence percentages across all 49 applications.
}
\label{tab:k2_persistent_thresholds}
\begin{tabular}{lcc}
\toprule
\textbf{Threshold}
& \textbf{Apps with persistent IDs}
& \textbf{Mean per-app edge prevalence (\%)} \\
\midrule
30\% & 17/49 & 7.3 \\
50\% & 3/49 & 2.0 \\
70\% & 0/49 & 0.0 \\
\bottomrule
\end{tabular}
\end{table}

For reference, the corresponding corpus-pooled edge-prevalence
rates, calculated using all 39,154 graph transitions, are
5.36\%, 1.41\%, and 0.0\% at the 30\%, 50\%, and 70\%
thresholds, respectively. These pooled rates differ from the
application-macro averages reported in the table because applications
contribute equally to the macro average regardless of their graph size.

At the 50\% threshold, the three applications containing persistent
IDs are Bloomberg, Breaking News, and IMDb. We further examine
the composition of the two $K=2$ transition clusters at the 50\%
threshold.

Importantly, the persistent-control audit uses an edge-level parser
that requires a non-empty \texttt{high\_level\_action\_description}.
Unlike the standard graph loader used for Table~3, this parser does
not fall back to the corresponding graph description in
\texttt{links[].description}. Consequently, the audit cross-tabulation
covers 38,211 transitions rather than all 39,154 corpus transitions.
The remaining 943 transitions are not included in this cross-tabulation:
935 belong to \texttt{alibaba\_harmony}, five to \texttt{ssense},
two to \texttt{linkedin}, and one to \texttt{trip\_com}.
These transitions are nevertheless included in the corpus statistics
and in the standard-loader analysis reported in Table~3.
Their absence from the audit cross-tabulation is due to the
different high-level-description parsing behavior, not to
persistent-control status or gesture exclusion.

Table~\ref{tab:k2_cluster_composition} reports the mutually exclusive
and exhaustive composition of the 38,211 transitions assigned to
the two clusters by the persistent-control audit. Within each cluster,
transitions are classified as gestures, persistent-control transitions,
or screen-specific transitions. No transitions remain in the residual
category.

\begin{table}[H]
\centering
\small
\caption{
\textbf{Composition of the two semantic transition clusters at the
50\% persistent-control threshold.}
Counts and percentages are calculated within each cluster, over
the 38,211 transitions covered by the persistent-control audit loader.
}
\label{tab:k2_cluster_composition}
\begin{tabular}{lccccc}
\toprule
\textbf{Cluster}
& \textbf{Edges ($N$)}
& \textbf{Persistent ($n$, \%)}
& \textbf{Screen-specific ($n$, \%)}
& \textbf{Gesture ($n$, \%)}
& \textbf{Persistent IDs} \\
\midrule
0 & 18,786 & 247 (1.31) & 17,292 (92.05) & 1,247 (6.64) & 8 \\
1 & 19,425 & 304 (1.57) & 13,880 (71.45) & 5,241 (26.98) & 8 \\
\bottomrule
\end{tabular}
\end{table}

Persistent-control prevalence is similar across the two clusters
(1.31\% versus 1.57\%, a difference of approximately +0.25
percentage points using unrounded values). Across the 38,211
transitions represented in this cross-tabulation, the pooled
persistent-control prevalence is 551/38,211, or approximately
1.44\%. This pooled cluster-level statistic uses a different
edge population and aggregation procedure from the application-macro
prevalence reported in Table~\ref{tab:k2_persistent_thresholds}.

At the 30\% threshold, the difference in persistent-control prevalence
between the two clusters reverses direction (-1.14 percentage points).
Thus, persistent-control prevalence does not consistently distinguish
the two clusters. Instead, the clusters differ more substantially
in their proportions of screen-specific and gesture transitions.

\paragraph{Control-independent retrieval evaluation.}
To test whether persistent-control identity explains the $K=2$
advantage, we construct control-independent subsets of the original
test queries. A query is excluded if at least one of its exact
goal-optimal outgoing transitions is identified as persistent.
Importantly, this filtering does not depend on the query screenshot
containing a persistent control or on the retrieved candidate memory.
It is applied at the query level using the original
\texttt{optimal\_query\_edge\_ids}.

Formally, let $\mathcal{O}(q)$ denote the exact goal-optimal outgoing
edges of query $q$, and let $\mathcal{P}_a(\tau)$ denote the persistent
control identities in application $a$ at threshold $\tau$.
A query is retained if
\[
q\in\mathcal{Q}_{\tau}
\iff
\forall e\in\mathcal{O}(q),\quad
\operatorname{Gesture}(e)
\;\lor\;
\operatorname{id}(e)\notin\mathcal{P}_{a(q)}(\tau).
\]
Queries with no optimal outgoing edges are retained. Unknown edge
lookups are treated as non-persistent; none occurred in this evaluation.

We apply this filter post hoc to the existing per-query predictions,
using the same retained query set for $K=1$, $K=2$, and Manual-9.
No retraining, candidate-memory recomputation, or changes to
ground-truth labels are performed. The original leave-one-visual
candidate restriction is preserved.

The original evaluation contains 2,403 queries across 49 applications.
The 50\% and 30\% thresholds retain 2,306 and 2,095 queries,
respectively, excluding 97 and 308 queries.

\begin{table}[H]
\centering
\small
\caption{
\textbf{Control-independent retrieval performance.}
Existing checkpoints are evaluated without retraining.
Values are mean$\pm$standard deviation. Confidence intervals are
paired 95\% intervals for the difference between $K=2$ and $K=1$.
}
\label{tab:k2_control_independent}
\resizebox{0.95\linewidth}{!}{%
\begin{tabular}{lcccc}
\toprule
\textbf{Subset}
& \textbf{$K=1$}
& \textbf{$K=2$}
& \textbf{Manual-9}
& \shortstack{$\boldsymbol{\Delta(K=2-K=1)}$\\
\textbf{95\% CI}} \\
\midrule
50\% (2,306 queries)
& $.437\pm.002$
& $.482\pm.003$
& $.489\pm.003$
& $[.025,.065]$ \\

30\% (2,095 queries)
& $.419\pm.002$
& $.461\pm.003$
& $.465\pm.004$
& $[.021,.063]$ \\
\bottomrule
\end{tabular}%
}
\end{table}

The $K=2$ advantage over $K=1$ persists under both thresholds.
At 50\%, $K=2$ achieves $.482$ compared with $.437$ for $K=1$,
with a paired 95\% confidence interval of $[.025,.065]$.
At 30\%, it achieves $.461$ compared with $.419$, with a
confidence interval of $[.021,.063]$. Both intervals exclude zero.
These results indicate that the $K=2$ advantage is not explained
simply by persistent-control identity.

Overall, functional continuation benefits from distinguishing
alternative transitions but does not depend strongly on the exact
semantics or granularity of the transition taxonomy. Even a coarse
transition vocabulary preserves substantial goal-conditioned
functional structure through recursive continuation, and the
$K=2$ retrieval advantage persists when persistent UI-control
identity is excluded from the evaluation.

\subsection{Robustness to Imperfect Exploration Graphs}
\label{app:graph_robustness}

We perturb only the graph used to construct training supervision. Test queries,
candidate memories, optimal action labels, and evaluation ground truth remain
fixed to the clean graph.

We consider two forms of corruption:
\begin{itemize}
    \item \textbf{Goal annotation noise:} a fraction $\rho$ of the goal
    annotations used to construct the training teacher is corrupted;
    \item \textbf{Random edge removal:} a fraction $\rho$ of graph transitions
    used for training is removed, simulating incomplete exploration.
\end{itemize}

For each corrupted graph, all affected graph quantities are recomputed before
training. GCFSim and Goal Distance are trained using the same corruption level,
while evaluation always uses the clean graph.

\begin{table}[H]
\centering
\small
\caption{
\textbf{Robustness to imperfect graph supervision.}
Evaluation uses the fixed clean test set. Retention is measured relative to
clean GCFSim \textsc{NextAction@1} ($.517$).
}
\label{tab:app_graph_robustness}

\resizebox{0.72\linewidth}{!}{%
\begin{tabular}{lcccc}
\toprule
\textbf{Teacher corruption}
& $\boldsymbol{\rho}$
& \textbf{Goal Distance}
& \textbf{GCFSim}
& \textbf{Retention} \\
\midrule

Clean & 0\%
& $.463{\pm}.010$
& $\mathbf{.517{\pm}.005}$
& 100.0\% \\

\midrule

Goal annotation noise & 10\%
& $.457{\pm}.003$
& $\mathbf{.512{\pm}.003}$
& 99.1\% \\

& 20\%
& $.454{\pm}.002$
& $\mathbf{.510{\pm}.001}$
& 98.7\% \\

& 30\%
& $.445{\pm}.003$
& $\mathbf{.503{\pm}.003}$
& 97.4\% \\

\midrule

Random edge removal & 10\%
& $.436{\pm}.001$
& $\mathbf{.479{\pm}.005}$
& 92.6\% \\

& 20\%
& $.402{\pm}.001$
& $\mathbf{.439{\pm}.003}$
& 84.9\% \\

& 30\%
& $.390{\pm}.000$
& $\mathbf{.412{\pm}.002}$
& 79.7\% \\

\bottomrule
\end{tabular}%
}
\end{table}

Goal annotation noise has relatively little effect over the tested range.
At 10\%, 20\%, and 30\% corruption, GCFSim retains
99.1\%, 98.7\%, and 97.4\% of its clean performance, respectively.
Random edge removal has a larger effect because missing transitions alter
reachability, shortest paths, and recursive continuation structure.
After removing 10\%, 20\%, and 30\% of the training edges, GCFSim retains
92.6\%, 84.9\%, and 79.7\% of clean performance, respectively.

GCFSim remains above the corresponding Goal Distance baseline at every tested
corruption level. The gap narrows as more edges are removed, indicating that
functional continuation tolerates moderate annotation noise but benefits from
sufficiently complete graph exploration.

\section{Proofs of Theoretical Results}
\label{app:theory_proofs}

\subsection{Proof of Proposition~\ref{prop:goal_conditioning}}

\begin{proof}
Consider two states $s_i$ and $s_j$ and two goal targets $t_1$ and $t_2$.
Suppose that under goal $g_1$, whose target is $t_1$, both states have a
graph-optimal transition of the same abstract type $\alpha$ directly to the
target:
\[
s_i \xrightarrow{\alpha} t_1,
\qquad
s_j \xrightarrow{\alpha} t_1.
\]
Their continuation signatures are therefore identical,
\[
\mathcal N_{g_1}(s_i)
=
\mathcal N_{g_1}(s_j)
=
\{(\alpha,0)\},
\]
and hence
\[
s_i\sim_{g_1}s_j.
\]

Now consider a second goal $g_2$ with target $t_2$. Suppose the corresponding
optimal transitions are
\[
s_i \xrightarrow{\alpha} t_2,
\qquad
s_j \xrightarrow{\beta} t_2,
\qquad
\alpha\neq\beta.
\]
Then
\[
\mathcal N_{g_2}(s_i)=\{(\alpha,0)\},
\qquad
\mathcal N_{g_2}(s_j)=\{(\beta,0)\},
\]
so
\[
s_i\not\sim_{g_2}s_j.
\]

Thus, whether the two states are functionally equivalent depends on the goal.
A goal-independent representation therefore cannot in general preserve this
equivalence relation for all goals.
\end{proof}

\subsection{Proof of Proposition~\ref{prop:coarsest_abstraction}}
\label{app:proof_coarsest}

\begin{proof}
Fix a goal $g$. Since every edge $e=(s,s')\in E_g^*$ satisfies
\[
D_g(s')=D_g(s)-1,
\]
the optimal goal-directed subgraph $G_g^*$ is acyclic when states are ordered
by their distance to the target. Hence the recursive definition of $C_g$ is
well defined.

For any abstraction $\psi_g:V_g\rightarrow\mathcal Z$, define its abstract
optimal-transition signature as
\[
\Sigma_g^\psi(s)
=
\left\{
\bigl(\phi(e),\psi_g(s')\bigr):
e=(s,s')\in E_g^*(s)
\right\}.
\]
The plan-preservation condition can therefore be written as
\[
\psi_g(s_i)=\psi_g(s_j)
\Longrightarrow
\Sigma_g^\psi(s_i)=\Sigma_g^\psi(s_j).
\]

We first show that $C_g$ is itself plan preserving. For non-terminal states,
\[
\mathcal N_g(s)
=
\left\{
\bigl(\phi(e),C_g(s')\bigr):
e=(s,s')\in E_g^*(s)
\right\}.
\]
By construction, $\Phi_g$ assigns the same class identifier exactly to
identical continuation signatures. Hence
\begin{equation}
C_g(s_i)=C_g(s_j)
\Longleftrightarrow
\mathcal N_g(s_i)=\mathcal N_g(s_j)
\label{eq:proof_signature_equivalence}
\end{equation}
for non-terminal states, while all target states share terminal class $0$.
Thus states in the same $C_g$ class expose identical abstract optimal
transition types whose corresponding successors also belong to identical
$C_g$ classes. Therefore $C_g$ is plan preserving.

It remains to show that every plan-preserving abstraction refines $C_g$.
Let $\psi_g$ be any plan-preserving abstraction. We prove by induction on
\[
m=\max\{D_g(s_i),D_g(s_j)\}
\]
that
\begin{equation}
\psi_g(s_i)=\psi_g(s_j)
\Longrightarrow
C_g(s_i)=C_g(s_j).
\label{eq:psi_refines_c}
\end{equation}

For $m=0$, both states are target states and therefore
$C_g(s_i)=C_g(s_j)=0$.

Assume the claim holds for all pairs with maximum distance smaller than $m$,
and consider a pair satisfying $\psi_g(s_i)=\psi_g(s_j)$ with $m>0$.
A target state has no remaining optimal transition, whereas every reachable
non-terminal state has at least one edge in $E_g^*$ along a shortest path.
Plan preservation therefore cannot identify a target state with a non-terminal
state.

For the non-terminal case, plan preservation gives
\[
\Sigma_g^\psi(s_i)=\Sigma_g^\psi(s_j).
\]
Hence every optimal transition
$e_i=(s_i,s_i')$ has a corresponding transition
$e_j=(s_j,s_j')$ such that
\[
\phi(e_i)=\phi(e_j),
\qquad
\psi_g(s_i')=\psi_g(s_j'),
\]
and conversely. Since both transitions are optimal,
\[
D_g(s_i')=D_g(s_i)-1,
\qquad
D_g(s_j')=D_g(s_j)-1.
\]
The successor pair therefore has maximum distance strictly smaller than $m$,
so the induction hypothesis gives
\[
C_g(s_i')=C_g(s_j').
\]
Applying this argument to every corresponding optimal transition yields
\[
\mathcal N_g(s_i)=\mathcal N_g(s_j),
\]
and Eq.~(\ref{eq:proof_signature_equivalence}) gives
$C_g(s_i)=C_g(s_j)$.

Thus every plan-preserving abstraction $\psi_g$ refines the partition induced
by $C_g$. Since $C_g$ is itself plan preserving, it is the coarsest
plan-preserving abstraction.
\end{proof}

\section{Metric-Learning and Training Details}
\label{app:metric_training}

\subsection{Training Pair Construction}
\label{app:pair_construction}

For each goal $g$, continuation classes induce binary pair supervision:
\begin{equation}
y_{ij}^{g}
=
\mathbbm{1}
\!\left[
C_g(s_i)=C_g(s_j)
\right].
\label{eq:app_pair_label}
\end{equation}
Pairs with $y_{ij}^{g}=1$ are functionally equivalent positives, while pairs
from different continuation classes are negatives.

To prevent training from being dominated by easy negatives, the fixed sampling
mixture emphasizes several informative cases:

\begin{itemize}
    \item \textbf{Same-distance negatives:}
    \[
    D_g(s_i)=D_g(s_j),
    \qquad
    C_g(s_i)\neq C_g(s_j),
    \]
    which separate states with identical remaining goal distance but different
    functional continuations.

    \item \textbf{Visual hard negatives:}
    visually similar state pairs under the frozen screenshot encoder satisfying
    $C_g(s_i)\neq C_g(s_j)$.

    \item \textbf{Goal-flip units:}
    state pairs whose functional relation changes with the goal, e.g.,
    \[
    C_{g^+}(s_i)=C_{g^+}(s_j),
    \qquad
    C_{g^-}(s_i)\neq C_{g^-}(s_j).
    \]

    \item \textbf{Random negatives:}
    pairs from different continuation classes sampled without an additional
    hardness constraint.
\end{itemize}

For each goal, we sample approximately 400 training pairs using a fixed mixture
of $30\%$ positives, $25\%$ same-distance negatives, $20\%$ visual hard
negatives, $15\%$ goal-flip units, and $10\%$ random negatives. These form the
offline training set. During optimization, GCFSim additionally applies an
online hard-negative term using difficult negatives identified from the current
embedding space.

\subsection{Pairwise Functional Prediction}
\label{app:pair_prediction}

In addition to optimizing the embedding geometry, we use a lightweight pairwise
classification head. For
\[
z_i=z_\theta(S_i,g),
\qquad
z_j=z_\theta(S_j,g),
\]
the predicted probability of functional equivalence is
\begin{equation}
p_\theta(s_i,s_j,g)
=
\sigma
\left(
H_\theta
\left[
|z_i-z_j|,
z_i\odot z_j
\right]
\right),
\label{eq:app_pair_head}
\end{equation}
where $H_\theta$ is a trainable pairwise head and $\sigma$ denotes the sigmoid.

\subsection{Training Objective}
\label{app:training_objective}

The complete objective is
\begin{equation}
\mathcal{L}
=
\mathcal{L}_{\mathrm{BCE}}
+
\lambda_f\mathcal{L}_{\mathrm{flip}}
+
\lambda_s\mathcal{L}_{\mathrm{sup}}
+
\lambda_n\mathcal{L}_{\mathrm{NCE}}
+
\lambda_h\mathcal{L}_{\mathrm{hard}}.
\label{eq:app_full_objective}
\end{equation}

The binary pair-classification term is
\begin{equation}
\mathcal{L}_{\mathrm{BCE}}
=
-
y_{ij}^{g}\log p_\theta(s_i,s_j,g)
-
(1-y_{ij}^{g})
\log
\left(
1-p_\theta(s_i,s_j,g)
\right).
\label{eq:app_bce}
\end{equation}

The goal-flip term explicitly enforces goal dependence. For a pair equivalent
under $g^+$ but non-equivalent under $g^-$, we use
\begin{equation}
\mathcal{L}_{\mathrm{flip}}
=
\max
\left(
0,\,
m
-
\operatorname{sim}_{g^+}(s_i,s_j)
+
\operatorname{sim}_{g^-}(s_i,s_j)
\right),
\label{eq:app_goal_flip}
\end{equation}
where
\[
\operatorname{sim}_{g}(s_i,s_j)
=
\cos
\left(
z_\theta(S_i,g),
z_\theta(S_j,g)
\right).
\]

The supervised contrastive term
$\mathcal{L}_{\mathrm{sup}}$ brings states from the same continuation class
together while separating different classes. The NT-Xent term
$\mathcal{L}_{\mathrm{NCE}}$ provides additional in-batch contrastive
regularization. Finally, $\mathcal{L}_{\mathrm{hard}}$ is an online
hard-negative/hard-triplet term constructed from negatives that remain close
in the current embedding space.

\subsection{Optimization and Batch Construction}
\label{app:optimization_details}

The image and text encoders remain frozen; only the goal-conditioned projection
$F_\theta$ and auxiliary pairwise components are optimized. GCFSim uses AdamW
with learning rate $10^{-3}$ and weight decay $10^{-4}$. A single learning rate
is applied to all trainable parameters, with no learning-rate schedule or
gradual unfreezing.

Each epoch contains 25 mini-batches of size 128. A balanced sampler constructs
each batch from
\[
1\ \text{application}
\times
4\ \text{goals}
\times
32\ \text{pairs}.
\]
Training runs for at most 20 epochs with early stopping on validation AUROC
(patience 6).

The instantiated loss is
\begin{equation}
\mathcal{L}
=
1.0\,\mathcal{L}_{\mathrm{BCE}}
+
2.0\,\mathcal{L}_{\mathrm{flip}}
+
1.0\,\mathcal{L}_{\mathrm{sup}}
+
0.5\,\mathcal{L}_{\mathrm{NCE}}
+
0.5\,\mathcal{L}_{\mathrm{hard}}.
\end{equation}
The goal-flip and online hard-negative terms use margin $0.2$, while the
supervised contrastive and NT-Xent losses use temperature $\tau=0.07$.

\section{Manual Audit of Semantic Annotations}
\label{app:semantic_audit}

Because the graph teacher depends on automatically generated semantic
annotations, we manually audit components that can be judged independently of
graph completeness. We sample 300 items across the application corpus:
100 page descriptions, 100 goal--target pairs, and 100 observed transition
descriptions.

For page descriptions, the annotator judges whether the generated description
accurately represents the visible purpose and content of the screen. For
goal--target pairs, the annotator judges whether reaching the displayed state
satisfies the stated user goal. For transition descriptions, the annotator
judges whether the generated description accurately characterizes the observed
before--action--after transition. The annotator is not shown graph-derived
labels such as $D_g$, $E_g^*$, or $C_g$.

We deliberately do not ask the annotator to judge whether an action is globally
optimal, since the explored graph may omit valid application transitions.

Table~\ref{tab:semantic_audit} shows high manual-validity rates across all
three semantic components. One of the 100 sampled goal--target pairs was judged
unclear and is therefore excluded from the corresponding validity denominator.

\begin{table}[H]
\centering
\small
\caption{
\textbf{Manual audit of semantic annotations.}
Human-valid denotes \emph{Accurate} or \emph{Partially accurate} for page and
transition descriptions and \emph{Yes} for goal--target satisfaction.
Unclear judgments are excluded from the validity denominator. Confidence
intervals are 95\% application-bootstrap intervals over per-application rates.
}
\label{tab:semantic_audit}

\begin{tabular}{lccc}
\toprule
\textbf{Annotation} &
\textbf{N} &
\textbf{Human-valid (\%)} &
\textbf{95\% CI} \\
\midrule

Page description
& 100 & 99.0 & [97.0, 100.0] \\

Goal target
& 99 & 91.9 & [87.0, 97.0] \\

\quad Exact
& 60 & 95.0 & -- \\

\quad Semantic-expanded
& 39 & 87.2 & -- \\

Transition description
& 100 & 96.0 & [92.0, 99.0] \\

\bottomrule
\end{tabular}
\end{table}

Exact destination targets are judged to satisfy their associated goal in
$95.0\%$ of cases, while states introduced only through semantic expansion are
valid in $87.2\%$ of cases. Thus, the automatically generated destination goals
are highly consistent with their associated screens, while semantic expansion
introduces a modest amount of additional label noise.

\section{Evaluation Metrics}
\label{app:evaluation_metrics}

\paragraph{Exact target evaluation.}
Functional continuation classes are constructed using the semantic target set
$T_g^{\mathrm{sem}}$, as described in
Sec.~\ref{sec:functional_equivalence}. For action-level evaluation, however,
we use the original target set $T_g$ associated with the generated goal. We
define the exact target distance as
\[
D_g^{\mathrm{exact}}(s)
=
\min_{t\in T_g} d_{G_a}(s,t),
\]
and the corresponding graph optimal outgoing edges as
\[
E_g^{*,\mathrm{exact}}(s)
=
\left\{
(s,s')\in E_a :
D_g^{\mathrm{exact}}(s')
=
D_g^{\mathrm{exact}}(s)-1
\right\}.
\]
Thus, semantic target expansion is used to construct functional equivalence
$C_g$, while action-level evaluation is tied to the original goal target.

\paragraph{Action transfer.}
For a retrieved state $r$, we first consider its exact-target optimal outgoing
edges $E_g^{*,\mathrm{exact}}(r)$. Let $\iota(e)$ denote the high-level action
description associated with edge $e$, falling back to its available transition
description, low-level action description, or action type when necessary.

For an edge $e=(r,s')$, the evaluator orders candidate optimal actions by
\[
\left(
D_g^{\mathrm{exact}}(s'),
\operatorname{key}(e),
\operatorname{norm}(\iota(e))
\right),
\]
in ascending lexicographic order, where $\operatorname{key}(e)$ is the stored
edge key and $\operatorname{norm}(\cdot)$ denotes normalized action text.
The first edge under this ordering is denoted
$e^\star=(r,s^\star)$, with action description
$\iota^\star(r,g)=\iota(e^\star)$. Since all edges in
$E_g^{*,\mathrm{exact}}(r)$ reduce the exact target distance by one, remaining
ties are resolved by edge key and normalized text.

We then transfer $\iota^\star(r,g)$ to the query state $s_q$ by grounding it
to an observed outgoing edge $(s_q,s')\in E_a$. Grounding is performed in the
following order:
(i) an exact match of normalized action text, or a match of action type and
successor state;
(ii) otherwise, the outgoing edge whose SigLIP action-text embedding has
maximum cosine similarity to $\iota^\star(r,g)$, provided that the similarity
is at least the validation-selected threshold
$\tau_{\mathrm{intent}}=0.83$; and
(iii) otherwise, an outgoing edge whose successor state is $s^\star$.

We denote the action associated with the resulting grounded edge by
$\hat a(s_q\mid r,g)$. If no outgoing edge of $s_q$ satisfies any of these
grounding rules, $\hat a(s_q\mid r,g)$ is undefined.

Let $r^\star$ denote the top retrieved state for query $s_q$ and goal $g$.
The set of exact-target graph optimal next actions is
\[
\mathcal A_{\mathrm{exact}}^*(s_q,g)
=
\left\{
a(s_q,s') :
D_g^{\mathrm{exact}}(s')
=
D_g^{\mathrm{exact}}(s_q)-1
\right\}.
\]
We define
\[
\textsc{NextAction@1}
=
\mathbbm{1}
\left[
\hat a(s_q\mid r^\star,g)
\in
\mathcal A_{\mathrm{exact}}^*(s_q,g)
\right].
\]
If action transfer is undefined, \textsc{NextAction@1} is zero. When several
optimal continuations exist, any corresponding action is considered correct.

For \textsc{OptimalActionSemSim@1}, let
$u(e)=E_{\mathrm{txt}}(h(e))$, where $h(e)$ is the semantic action description
associated with edge $e$ and $E_{\mathrm{txt}}$ is a frozen sentence encoder.
The metric is
\[
\textsc{OptimalActionSemSim@1}
=
\max_{\substack{
e\in E_g^{*,\mathrm{exact}}(s_q)\\
e'\in E_g^{*,\mathrm{exact}}(r^\star)
}}
\cos\!\left(u(e),u(e')\right),
\]
and measures the highest semantic similarity between exact-target optimal
outgoing actions of the query and retrieved states.

Table~\ref{tab:retrieval_metrics} summarizes all retrieval metrics.

\begin{table}[H]
\centering
\caption{
\textbf{Retrieval evaluation metrics.}
$r^\star$ denotes the top retrieved state,
$E_g^{*,\mathrm{exact}}(s)$ denotes the exact-target graph-optimal outgoing
edges, and $\mathcal A_{\mathrm{exact}}^*(s,g)$ denotes the corresponding
optimal next actions.
}
\label{tab:retrieval_metrics}

\resizebox{0.8\columnwidth}{!}{%
\begin{tabularx}{\columnwidth}{
@{}
>{\raggedright\arraybackslash}p{0.20\columnwidth}
>{\raggedright\arraybackslash}p{0.43\columnwidth}
>{\raggedright\arraybackslash}X
@{}}
\toprule
\textbf{Metric} & \textbf{Definition} & \textbf{Measures} \\
\midrule

\textsc{NextAction@1}
&
$\mathbbm{1}
[\hat a(s_q\mid r^\star,g)\in
\mathcal A_{\mathrm{exact}}^*(s_q,g)]$
&
Whether the top retrieval provides an optimal next action for the query.
\\
\addlinespace[2pt]

\textsc{Conflict NA}
&
\textsc{NextAction@1} on visual conflict queries
&
Whether retrieval recovers an optimal action when visual retrieval is
misleading.
\\
\addlinespace[2pt]

\shortstack[l]{\textsc{OptimalAction}\\\textsc{SemSim@1}}
&
$\displaystyle
\max_{\substack{
e\in E_g^{*,\mathrm{exact}}(s_q)\\
e'\in E_g^{*,\mathrm{exact}}(r^\star)
}}
\cos(u(e),u(e'))$
&
Best semantic similarity between the optimal next actions of the query and
retrieved state.
\\
\addlinespace[2pt]

\textsc{Equiv@1}
&
$\mathbbm{1}\!\left[
C_g(s_q)=C_g(r^\star)
\right]$
&
Whether the retrieved state belongs to the same functional continuation class.
\\
\addlinespace[2pt]

\textsc{GoalFlip}
&
$\mathbbm{1}\!\left[
\operatorname{sim}_{\theta}(s_i,s_j,g^+)
>
\operatorname{sim}_{\theta}(s_i,s_j,g^-)
\right]$
&
Whether similarity changes correctly when the user goal changes.
\\

\bottomrule
\end{tabularx}%
}

\end{table}
\section{Retrieval and Baseline Details}
\label{app:retrieval_details}

\subsection{Retrieval Implementation}
\label{app:retrieval}

At inference time, GCFSim requires only the current screenshot and
natural-language user goal. For query screenshot $S_q$ and goal $g$, we compute
\[
z_q=z_\theta(S_q,g).
\]
Each stored screenshot $S_s$ from application $a$ is represented under the
same goal as $z_\theta(S_s,g)$. Retrieval is
\begin{equation}
\hat{s}
=
\arg\max_{s\in\mathcal M_a}
\cos
\left(
z_\theta(S_q,g),
z_\theta(S_s,g)
\right),
\label{eq:app_retrieval}
\end{equation}
where $\mathcal M_a$ denotes the candidate memory for application $a$.

During evaluation, $\mathcal M_a$ follows the leave-one-visual protocol from
Sec.~\ref{sec:experimental_setup}: the query node itself and near-duplicate
screenshots are removed identically for all retrieval methods.

No graph traversal or graph-derived feature is required to compute the
query representation or retrieval score. Graph topology, shortest-path
distances, continuation classes, node identifiers, and semantic graph
annotations are used to construct training supervision and offline
evaluation labels, but are not inputs to GCFSim retrieval at inference.

\subsection{Distance Ambiguity Analysis}
\label{app:distance_ambiguity_stats}

For each application and goal, we consider pairs of reachable states
$(s_i,s_j)$ satisfying
\[
D_g(s_i)=D_g(s_j).
\]
Among these pairs, we measure the fraction that belong to different functional
continuation classes:
\[
\mathbbm{1}
\!\left[
C_g(s_i)\neq C_g(s_j)
\right].
\]

The reported ambiguity rate is computed per application and then macro averaged
across the 49 applications. In total, the analysis contains 1,030,979
equal distance state pairs. The resulting macro average is $72.8\%$.

\subsection{Retrieval Baselines}
\label{app:retrieval_baselines}

All baselines use the same test queries and the same candidate memories under
the leave-one-visual protocol. Unless otherwise noted, the baselines below are
implemented by us; published models used as frozen encoders or architectural
components are cited explicitly.

\paragraph{Visual SigLIP.}
We use the pretrained SigLIP image encoder~\citep{zhai2023sigmoid} as a frozen
visual backbone and rank states by cosine similarity between screenshot
embeddings. This baseline uses visual appearance alone and does not condition
retrieval on the user goal.

\paragraph{TextDense GoalOnly.}
Each candidate state is represented by a stored structured node document
containing its page description, associated user intents, and available
outgoing high-level action descriptions from the explored application graph.
The query contains only the user goal text, with no screenshot or graph
structure. Candidate documents are ranked by dense textual similarity to the
goal. This provides a goal-aware semantic retrieval baseline without using
visual information or navigation topology at query time.

\paragraph{Goal Distance.}
We train a goal conditioned metric using remaining shortest path distance as
the supervision signal. For a goal $g$, two reachable states are treated as
equivalent when
\[
s_i \sim_g^D s_j
\iff
D_g(s_i)=D_g(s_j).
\]
Thus, states with the same remaining number of graph steps form positive
pairs, while states at different distances form negative pairs. The model
learns this relation from screenshots and goals; retrieval uses cosine
similarity in the learned embedding space, and $D_g$ itself is not available
at inference. This baseline tests whether goal progress alone provides
sufficient structure for retrieval.

\paragraph{Visual + Distance.}
We test whether combining visual appearance with goal progress can recover the
benefit of functional supervision. Visual and Goal Distance scores are
independently standardized using the mean and standard deviation computed on
the validation set, then combined as
\[
s_\alpha
=
(1-\alpha)\widetilde{s}_{D}
+
\alpha\widetilde{s}_{V}.
\]
The mixing coefficient is selected using validation
\textsc{NextAction@1}, yielding $\alpha=0.025$. The resulting fusion is
therefore strongly dominated by Goal Distance. On the test set, it reaches
$.469{\pm}.007$ \textsc{NextAction@1}, compared with
$.463{\pm}.010$ for Goal Distance and $.517{\pm}.005$ for GCFSim.
The paired difference between GCFSim and the fusion baseline is $+.048$
with a 95\% application bootstrap CI of $[+.034,+.062]$.

As an additional fusion control, reciprocal rank fusion with $k=60$ reaches
$.448{\pm}.010$. Visual and Goal Distance retrieval nevertheless make
different errors: visual retrieval fails while Goal Distance succeeds on
$21.4\%$ of queries, whereas the reverse occurs on $10.2\%$. Their combination
therefore provides some complementary information, but closes only a small
part of the gap to GCFSim.

\paragraph{GC Value.}
GC Value uses the same graph derived goal progress signal $D_g$ as the Goal
Distance baseline, but with a different learning objective. Goal Distance
uses equality of remaining distance as pairwise supervision and directly
optimizes a retrieval embedding. GC Value instead learns to predict a scalar
goal value from the screenshot and goal. Its hidden representation is then
used for retrieval, although its training objective does not directly constrain
the retrieval geometry. This baseline therefore tests whether a representation
learned for goal progress prediction is itself sufficient for useful state
retrieval. For each reachable state, we construct the normalized
graph value
\[
V_g(s)
=
-\frac{D_g(s)}{D_g^{\max}},
\]
where $D_g^{\max}$ is the maximum finite goal distance used for normalization.
Given screenshot $S$ and goal $g$, the model produces a goal conditioned hidden
representation $z_V(S,g)$ followed by a scalar prediction head,
\[
\widehat V(S,g)=H_V\!\left(z_V(S,g)\right).
\]
The model is trained by Huber regression,
\[
\mathcal L_V
=
\operatorname{Huber}
\!\left(
\widehat V(S,g),V_g(s)
\right).
\]
Thus, states closer to the goal receive larger target values, while states
farther from the goal receive smaller values.

At retrieval time, we discard the scalar prediction head and use the normalized
256 dimensional hidden representation $z_V(S,g)$ as the retrieval embedding.
Memory states are ranked by cosine similarity under the query goal. Therefore,
GC Value tests whether a representation that successfully encodes remaining
goal progress also organizes states in a way that is useful for transferring
navigation guidance.

\paragraph{GC Abstract Q.}
GC Abstract Q provides a stronger baseline that learns which abstract actions
are useful for the current state and goal. Let $\mathcal A$ be the same
abstract action vocabulary used by the graph teacher (Manual-9 intents plus
\texttt{other}), and define the set of optimal abstract actions as
\[
\mathcal A_\phi^*(s,g)
=
\left\{
\phi(e):e\in E_g^*(s)
\right\}.
\]

For each abstract action $\alpha\in\mathcal A$, we construct a graph-derived
action-value target $Q_g(s,\alpha)$ from the observed goal-directed graph.
Let $D_g$ denote the reverse goal distance and define
\[
D_g^{\max}
=
\max_{u:\,D_g(u)<\infty} D_g(u).
\]
For an abstract action $\alpha$, let
\[
d_g(s,\alpha)
=
\min_{\substack{
(s,s')\in E_a\\
\phi(s,s')=\alpha\\
D_g(s')<\infty
}}
D_g(s').
\]
Whenever $d_g(s,\alpha)$ is defined, we set
\[
Q_g(s,\alpha)
=
-\frac{1+d_g(s,\alpha)}
{D_g^{\max}+1}.
\]

i.e., the best one-step progress achievable by any observed transition of
abstract type $\alpha$, normalized by $D_g^{\max}+1$.
Let $m_\alpha(s,g)$ indicate whether such a finite-distance successor of type
$\alpha$ is available; targets are supervised only where $m_\alpha(s,g)=1$.

We additionally define the optimality label
\[
y_\alpha(s,g)
=
\mathbbm{1}
\!\left[
\alpha\in\mathcal A_\phi^*(s,g)
\right].
\]

Given screenshot $S$ and goal $g$, the model computes a goal conditioned
hidden representation $z_Q(S,g)$. Separate prediction heads produce an
abstract action value vector and optimality scores,
\[
\widehat{\mathbf Q}(S,g)=H_Q(z_Q(S,g)),
\qquad
\widehat{\mathbf p}(S,g)=H_{\mathrm{opt}}(z_Q(S,g)).
\]

Training combines masked Q regression with optimal action classification:
\begin{equation}
\mathcal L_Q
=
\frac{
\sum_{\alpha\in\mathcal A}
m_\alpha\,
\operatorname{Huber}
\!\left(
\widehat Q_\alpha,Q_g(s,\alpha)
\right)}
{\sum_{\alpha\in\mathcal A}m_\alpha}
+
0.25\,
\operatorname{BCE}
\!\left(
\widehat{\mathbf p},\mathbf y
\right).
\label{eq:gc_abstract_q_loss}
\end{equation}

At retrieval time, neither the predicted Q values nor the optimality scores
are used directly. We discard the prediction heads and rank memory states by
cosine similarity between the normalized 256 dimensional hidden
representations $z_Q(S,g)$. GC Abstract Q therefore tests whether a
representation trained to encode immediate optimal action information is
sufficient for retrieval.

This prediction baseline is distinct from the controlled \emph{Abstract Q
relation} in Table~\ref{tab:supervision_ablation}. GC Abstract Q is trained
using its native graph derived Q and optimality prediction objectives. In the
controlled experiment, the relation
\[
s_i\sim_g^Q s_j
\iff
\mathcal A_\phi^*(s_i,g)
=
\mathcal A_\phi^*(s_j,g)
\]
instead provides pair labels within the common metric learning recipe. The
former evaluates a standalone Q based representation, while the latter isolates
the effect of immediate optimal action supervision under controlled training.

\paragraph{VisualGNN.}
VisualGNN is our graph-structured baseline built using a two-layer
GraphSAGE encoder~\citep{hamilton2017Inductive}. It explicitly incorporates
the explored application topology into the learned state representations.
Each node is initialized as
\[
\mathbf{h}_v^{(0)}
=
F_0\!\left(
[\mathbf{x}_v;\mathbf{x}_g;\mathbf{x}_v\odot\mathbf{x}_g]
\right),
\]
where $\mathbf{x}_v$ is the frozen SigLIP screenshot embedding of state $v$,
$\mathbf{x}_g$ is the frozen SigLIP text embedding of the user goal, and
$F_0$ is a lightweight fusion MLP followed by $\ell_2$ normalization.

The node representations are then updated using a two layer GraphSAGE encoder
with mean aggregation over the bidirectional, untyped adjacency of the
observed application graph. Edge types and semantic transition descriptions
are not provided to the GNN, and the goal representation is reintroduced at
each message passing layer.

VisualGNN uses the same functional pair supervision and objective family as
GCFSim:
\[
\mathcal{L}
=
\mathcal{L}_{\mathrm{BCE}}
+
2\,\mathcal{L}_{\mathrm{flip}}
+
\mathcal{L}_{\mathrm{sup}}
+
\tfrac{1}{2}\mathcal{L}_{\mathrm{NCE}}
+
\tfrac{1}{2}\mathcal{L}_{\mathrm{hard}},
\]
with pair labels derived from $C_g$. Thus, differences between VisualGNN and
GCFSim are not due to replacing the functional supervision relation with a
different teacher.

At retrieval time, the query is encoded directly from its screenshot and goal
without inserting the query into the graph, while candidate representations
are obtained through goal conditioned GraphSAGE message passing over the
stored application graph. Candidates are ranked by cosine similarity to the
query representation. VisualGNN therefore requires the explored graph at
inference, whereas GCFSim distills the graph derived supervision into a
screenshot and goal representation and requires no graph message passing at
query time.

\paragraph{Visual SigLIP Top-5 + Qwen2.5-VL-7B.}
SigLIP~\citep{zhai2023sigmoid} first retrieves the five nearest visual states.
We then use the frozen Qwen2.5-VL-7B checkpoint~\citep{bai2025qwen25vl}
to rerank these candidates using the user goal and candidate information.
This tests whether a more expensive semantic reranking stage can compensate
for retrieval based initially on visual similarity.

\paragraph{GCFSim.}
GCFSim ranks the same candidate memory by cosine similarity in the learned
goal conditioned functional embedding space $z_\theta(S,g)$.

\subsection{Goal Conditioned Baseline Training and Sanity Checks}
\label{app:value_q_sanity}

GC Value and GC Abstract Q use the same frozen encoders as GCFSim and
comparable lightweight goal conditioned fusion networks. Their trainable
parameter counts are $1.74$M, $1.81$M, and $1.87$M for GC Value,
GC Abstract Q, and GCFSim, respectively. A separate frozen MPNet encoder is
used only when constructing semantic graph supervision and is not an input to
any of these learned retrieval models.

Table~\ref{tab:gc_training_comparison} summarizes their training recipes.
GC Value and GC Abstract Q retain the native prediction objectives associated
with the representations they are intended to test, whereas GCFSim is trained
directly to shape a retrieval space.

\begin{table}[H]
\centering
\small
\caption{
\textbf{Training recipes for the goal conditioned prediction baselines and
GCFSim.}
The models use the same frozen encoders and comparable trainable capacity,
while retaining objectives appropriate to each representation. Hyperparameters
for GC Value and GC Abstract Q are selected using validation data only.
}
\label{tab:gc_training_comparison}

\resizebox{\textwidth}{!}{%
\begin{tabular}{lccc}
\toprule
\textbf{Detail}
& \textbf{GC Value}
& \textbf{GC Abstract Q}
& \textbf{GCFSim} \\
\midrule

Trainable parameters
& $1.74$M
& $1.81$M
& $1.87$M \\

Target
& $V(s,g)$
& abstract $Q$ and optimality
& functional relation \\

Objective
& Huber$(V,-D/\max D)$
& masked Huber$(Q)+0.25\,\mathrm{BCE}$
& $1\,\mathrm{BCE}+2\,\mathrm{flip}+1\,\mathrm{SupCon}
  +0.5\,\mathrm{NT\mbox{-}Xent}+0.5\,\mathrm{hard}$ \\

Offline hard negative sampling
& No
& No
& Yes \\

Online hard negative term
& No
& No
& Yes, every optimization step \\

SupCon / NT Xent
& No
& No
& Yes, $\tau=0.07$ \\

Optimizer
& AdamW
& AdamW
& AdamW \\

Learning rate
& $3{\times}10^{-4}$
& $3{\times}10^{-4}$
& $10^{-3}$ \\

Weight decay
& $10^{-4}$
& $0$
& $10^{-4}$ \\

Batch size
& $128$
& $128$
& $128$ ($1{\times}4{\times}32$ pairs) \\

Training budget
& $\leq 40$ epochs
& $\leq 40$ epochs
& $\leq 20$ epochs $\times$ 25 steps \\

Early stopping
& patience 6, validation loss
& patience 6, validation loss
& patience 6, validation AUROC \\

Supervision budget
& $\leq 60$ states per goal
& $\leq 60$ states per goal
& $\sim 400$ pairs per goal \\

\bottomrule
\end{tabular}%
}
\end{table}

Both prediction baselines successfully learn their intended targets.
GC Value obtains Pearson correlation $.610$, Spearman correlation $.593$,
MAE $.127$, and $R^2=.358$ on held out value targets; a global mean predictor
has MAE $.169$. GC Abstract Q identifies an optimal abstract action with
$.809$ top 1 accuracy and achieves $.815$ recall over the optimal action set.
Its macro F1 is $.407$, and the predicted masked Q values have Spearman
correlation $.575$ with their targets.

Validation tuning improves \textsc{NextAction@1} from $.333$ to $.362$ for
GC Value and from $.354$ to $.423$ for GC Abstract Q. The corresponding paired
improvements are $+.029$ with 95\% application bootstrap CI
$[+.016,+.042]$ and $+.070$ with CI $[+.054,+.085]$, respectively.
GCFSim reaches $.517$; relative to the tuned GC Abstract Q baseline, the paired
difference is $+.091$ with 95\% CI $[+.075,+.109]$.

These results show that the retrieval gap cannot be attributed simply to the
value or Q predictors failing to learn their intended targets. However, this is
not an identical recipe comparison: GC Value and GC Abstract Q optimize their
native prediction objectives, whereas GCFSim directly learns a retrieval
geometry. We therefore isolate the effect of the supervision relation
separately under a common metric learning recipe in
Appendix~\ref{app:controlled_supervision}.

\subsection{Online and Offline Efficiency}
\label{app:retrieval_efficiency}

\paragraph{Online retrieval cost.}
Table~\ref{tab:retrieval_efficiency} reports parameter count and online
localization latency after model warm-up, measured on an NVIDIA RTX 5080.
Application-memory representations that can be constructed offline are
excluded from the timer, including frozen SigLIP image embeddings and
TextDense node-document MPNet embeddings. The reported cost includes the
runtime processing required for a new user goal, any goal-conditioned memory
projection or graph message passing required by the method, and
nearest-neighbor search over the leave-one-visual candidate memory.
Parameter counts include frozen encoders required at inference.

\begin{table}[H]
\centering
\small
\caption{
\textbf{Retrieval efficiency.}
Online localization latency after model warm-up. Reusable candidate
representations are precomputed offline. For TextDense GoalOnly, the reported
latency includes MPNet encoding of a previously unseen goal.
}
\label{tab:retrieval_efficiency}

\begin{tabular}{lcc}
\toprule
\textbf{Method}
& \textbf{Latency (ms)} $\downarrow$
& \textbf{Params. (M)} $\downarrow$ \\
\midrule

Visual SigLIP
& 26.0 & 203 \\

TextDense GoalOnly
& 3.0 & 109 \\

Goal Distance
& 29.6 & 205 \\

GC Value
& 29.6 & 205 \\

GC Abstract Q
& 29.6 & 205 \\

VisualGNN
& 30.6 & 205 \\

Visual SigLIP Top 5 + Qwen2.5-VL-7B
& 420 & 8500 \\

\textbf{GCFSim (ours)}
& 29.6 & 205 \\

\bottomrule
\end{tabular}
\end{table}

For TextDense GoalOnly, candidate node-document embeddings are constructed
offline. Processing a previously unseen goal requires one MPNet forward pass,
which takes approximately $3$\,ms, followed by a negligible cosine search over
the cached document bank. During the evaluation workload, many queries share
the same goal, so caching the goal embedding reduces subsequent localization
calls for that goal to approximately $0.04$\,ms. We report the new-goal cost
in Table~\ref{tab:retrieval_efficiency} to avoid attributing this cache reuse
to the underlying retrieval model.

For VisualGNN, the approximately $30$\,ms cost is dominated by SigLIP query
encoding, while GraphSAGE adds only a lightweight per-query message-passing
step. GCFSim requires no graph traversal or additional language-model call at
inference and remains comparable in cost to the other lightweight learned
retrieval methods, while the visual-plus-LLM reranking baseline is
substantially more expensive.

\paragraph{Application-specific offline cost.}
Because GCFSim trains a separate lightweight checkpoint for each application,
we additionally measure the GCFSim-specific offline cost required after an
application graph and its frozen SigLIP features have been constructed. We
benchmark 10 applications spanning the graph-size distribution and run the
standard training procedure with three seeds on a single NVIDIA RTX 5080 GPU.
The measured pipeline includes functional-teacher construction, training-pair
generation, model training, and validation.

As shown in Table~\ref{tab:offline_cost}, functional-teacher construction
requires only $0.10$\,s per application at the median, while training-pair
generation requires $0.42$\,s. GCFSim training including validation takes a
median of $4.86$\,s, giving a total median GCFSim-specific offline overhead of
only $5.38$\,s per application. These are full training runs using the same
procedure as the main experiments, typically requiring 9--20 epochs and
225--500 optimization steps. Training is fast because the lightweight
GCFSim model operates on cached frozen SigLIP features.

\begin{table}[H]
\centering
\small
\caption{
\textbf{Application-specific offline cost.}
Results are measured over 10 applications spanning the graph-size distribution.
Times report the additional GCFSim-specific cost after the explored graph and
cached frozen visual features are available.
}
\label{tab:offline_cost}

\begin{tabular}{lcc}
\toprule
\textbf{Stage}
& \textbf{Median / app}
& \textbf{IQR} \\
\midrule

Teacher construction
& 0.10 s & 0.06 s \\

Training-pair generation
& 0.42 s & 0.54 s \\

GCFSim training + validation
& 4.86 s & 1.11 s \\

\textbf{Total GCFSim-specific overhead}
& \textbf{5.38 s} & \textbf{0.95 s} \\

\midrule
Peak GPU memory
& 1.29 GB & -- \\

Checkpoint size
& 7.16 MB & -- \\

\bottomrule
\end{tabular}
\end{table}

The median peak GPU memory usage is $1.29$\,GB, and the resulting
application-specific checkpoint is only $7.16$\,MB. Teacher-construction time
also scales closely with application size: across the benchmarked applications,
its Pearson correlation with the number of graph states is approximately
$r=0.99$.

These measurements do not include the initial device exploration or semantic
annotation used to construct the application memory; rather, they isolate the
additional cost introduced by GCFSim once that memory is available. This
distinction is important because application exploration and memory
construction are shared prerequisites of the application-memory setting,
whereas teacher construction and checkpoint training are specific to GCFSim.

\paragraph{Sensitivity to application-specific supervision.}
We additionally test how much per-application supervision is required to
obtain the full GCFSim benefit. Starting from the fixed 14 training goals for
each application, we construct deterministic nested subsets containing
4, 7, 10, and 14 goals while keeping the validation and test sets unchanged.
Model architecture, optimization, pair sampling, and evaluation settings
remain fixed across budgets. Results are averaged over the same 49
applications and three training seeds.

\begin{table}[H]
\centering
\small
\caption{
\textbf{Sensitivity to application-specific supervision budget.}
Validation and test goals remain fixed while GCFSim is trained using nested
subsets of the original 14 training goals per application.
}
\label{tab:training_budget}

\resizebox{\linewidth}{!}{%
\begin{tabular}{rccccc}
\toprule
\textbf{Goals/app}
& \textbf{NextAction@1}
& \textbf{Conflict NA}
& \textbf{SemPlanSim@1}
& \textbf{Equiv@1}
& \textbf{Train time} \\
\midrule
4
& $0.470 \pm 0.009$
& $0.351 \pm 0.011$
& $0.620 \pm 0.004$
& $0.571 \pm 0.010$
& 3.3 s \\

7
& $0.490 \pm 0.003$
& $0.367 \pm 0.008$
& $0.629 \pm 0.004$
& $0.614 \pm 0.010$
& 4.0 s \\

10
& $0.509 \pm 0.004$
& $0.392 \pm 0.003$
& $0.636 \pm 0.002$
& $0.648 \pm 0.010$
& 4.4 s \\

14
& $\mathbf{0.517 \pm 0.005}$
& $0.401 \pm 0.005$
& $0.635 \pm 0.002$
& $0.663 \pm 0.004$
& 4.9 s \\
\bottomrule
\end{tabular}%
}
\end{table}

Performance approaches saturation before using the complete supervision
budget. With 10 of the 14 training goals, GCFSim reaches $0.509$
NextAction@1 compared with $0.517$ under full supervision, a difference of
only $-0.008$. Using 7 goals yields $0.490$, while even the 4-goal setting
reaches $0.470$. Median training time increases only modestly from $3.3$\,s
with 4 goals to $4.9$\,s with all 14 goals.

To quantify the effect of reducing supervision, we perform paired
application-level bootstrap resampling over the same 49 applications.
Table~\ref{tab:training_budget_bootstrap} reports reduced-budget minus
full-budget differences in NextAction@1.

\begin{table}[H]
\centering
\small
\caption{
\textbf{Paired comparison of reduced supervision budgets against full
supervision.}
$\Delta$ denotes reduced-budget minus full-budget NextAction@1.
}
\label{tab:training_budget_bootstrap}

\begin{tabular}{lccc}
\toprule
\textbf{Comparison}
& $\boldsymbol{\Delta}$ \textbf{NextAction@1}
& \textbf{95\% CI}
& \textbf{W/T/L} \\
\midrule
4 vs.\ 14 goals
& $-0.047$
& $[-0.055,-0.027]$
& 11/2/36 \\

7 vs.\ 14 goals
& $-0.027$
& $[-0.033,-0.009]$
& 14/3/32 \\

10 vs.\ 14 goals
& $-0.008$
& $[-0.012,+0.009]$
& 19/7/23 \\
\bottomrule
\end{tabular}
\end{table}

The 10-goal setting is not statistically distinguishable from full
supervision because its 95\% confidence interval includes zero, whereas the
4- and 7-goal settings show statistically distinguishable decreases. Thus,
approximately three quarters of the available application-specific training
goals are sufficient to recover full-budget NextAction@1 under this
evaluation, while requiring only $4.4$\,s of median training time per
application.

\paragraph{Application updates.}
When the explored application graph changes, graph-dependent supervision must
be refreshed. In particular, changes to graph topology or goal targets can
affect shortest-path distances $D_g$, optimal edges $E_g^*$, continuation
classes $C_g$, and the resulting training pairs. Unchanged screenshots and
their cached frozen visual features can be reused. Our current implementation
recomputes the graph-derived supervision and retrains the lightweight
application-specific checkpoint after the application memory is updated.
Given the measurements above, this GCFSim-specific refresh remains inexpensive;
we do not currently assume or evaluate an incremental graph-update algorithm.

\section{Frozen Agent Guidance Evaluation}
\label{app:agent_results}

\subsection{Evaluation Protocol}
\label{app:agent_protocol}

For each query state $q$ and user goal $g$, the retrieval method selects a
memory state from the same application. Up to three goal directed transitions
associated with the retrieved state are inserted into a fixed guidance prompt.
The downstream agent then predicts its first action on the original query
screen.

Agent parameters, decoding settings, query screenshots, user goals, and prompt
templates are identical across retrieval conditions; only the retrieved memory
changes. The agents are used as frozen policies and are not fine tuned on
GCFSim outputs.

We compare five memory conditions: \emph{No Memory}, \emph{Visual},
\emph{Distance}, \emph{GCFSim}, and \emph{Oracle}. No Memory provides no
retrieved application guidance. Visual and Distance use the corresponding
retrieval baselines, while GCFSim uses the learned functional representation.
Oracle is included as a ground truth informed diagnostic of memory selection.

\paragraph{Oracle memory.}
Oracle uses the same leave-one-visual candidate memory as all other retrieval
methods, but selects a memory state using graph information unavailable to the
learned retrievers. For each query $(q,g)$, candidates are considered using the
following priority rule:

\begin{enumerate}
    \item If one or more candidates belong to the same functional continuation
    class as the query,
    \[
    C_g(r)=C_g(q),
    \]
    Oracle selects the candidate with the lexicographically smallest node
    identifier. Here $C_g$ is constructed using semantic goal targets.

    \item Otherwise, each candidate is evaluated using the same exact-target
    action-transfer procedure as \textsc{NextAction@1}. Candidates are retained
    when their transferred action is exact-target optimal for the query,
    \[
    \hat a(q\mid r,g)
    \in
    \mathcal A_{\mathrm{exact}}^*(q,g).
    \]
    If several candidates satisfy this condition, Oracle selects the one with
    the lexicographically smallest node identifier.

    \item If neither condition is satisfied, Oracle selects the
    lexicographically first candidate with finite positive
    $D_g^{\mathrm{exact}}$ and at least one outgoing edge in
    $E_g^{*,\mathrm{exact}}$. If no such candidate exists, Oracle selects the
    lexicographically first candidate in the available memory.
\end{enumerate}

The selected state's guidance is then inserted into exactly the same prompt
used for the other memory conditions, and the frozen agent predicts its action
with identical decoding settings. Oracle is therefore a ground truth informed
diagnostic of memory selection quality rather than an oracle policy: the
downstream agent must still interpret the retrieved guidance and ground a
valid action on the query screen.

This Oracle condition is distinct from the $.904$ memory coverage rate in
Appendix~\ref{app:failure_analysis}. Memory coverage asks only whether some
candidate in the full memory contains transferable optimal guidance. Oracle
instead selects a single candidate according to the deterministic rule above,
after which the frozen agent must still convert the retrieved guidance into a
correct action.

We evaluate seven frozen GUI agents spanning different architectures and model
scales: MAI-UI-8B and MAI-UI-2B~\citep{zhou2025maiui},
UI-TARS-1.5-7B and UI-TARS-2B-SFT~\citep{qin2025uitars},
GUI-Owl-7B~\citep{ye2025guiowl},
Qwen2.5-VL-7B~\citep{bai2025qwen25vl}, and
Jedi-3B~\citep{xie2025jedi}.
MAI-UI-8B uses the deployed checkpoint with its LLM component quantized to
4-bit AWQ.

\subsection{First Action Evaluation}
\label{app:first_action_eval}

For each query, we evaluate whether the agent's first predicted action is a
valid graph optimal next action for the current state and goal. Let $a$ denote
the action predicted by the frozen agent on query state $q$. We ground $a$ to
an observed outgoing graph edge of $q$ using UI bounding box matching.

Let
\[
\mathcal S_{g,\mathrm{exact}}^*(q)
=
\left\{
s' : (q,s')\in E_g^{*,\mathrm{exact}}(q)
\right\}
\]
denote the exact-target graph-optimal successor states. If the grounded action
corresponds to an edge $(q,s_a)$, we define
\[
\textsc{FirstActionSuccess}(q,g,a)
=
\mathbbm{1}
\left[
s_a\in\mathcal S_{g,\mathrm{exact}}^*(q)
\right].
\]

Thus, a prediction is successful when its grounded action reaches any optimal
successor of the current query state. This also accepts distinct grounded
actions that lead to the same optimal successor. When multiple optimal
successors exist, any of them is considered correct.

This metric is distinct from functional equivalence $C_g$.
Functional continuation classes are used to train GCFSim, whereas downstream
agent scoring depends only on whether the predicted action makes immediate
optimal progress according to $D_g^{\mathrm{exact}}$. The evaluation therefore
does not directly score agreement with GCFSim's semantic continuation-class
labels.

For an application $A$ with evaluation queries $\mathcal Q_A$, we report its
success rate as
\[
\mathrm{SR}_A
=
\frac{1}{|\mathcal Q_A|}
\sum_{(q,g)\in\mathcal Q_A}
\textsc{FirstActionSuccess}(q,g,a_{q,g}),
\]
where $a_{q,g}$ is the first action predicted by the agent. The reported
\emph{Success Rate} is the macro average of $\mathrm{SR}_A$ across
applications. This is the quantity shown in
Fig.~\ref{fig:agent_guidance} and
Table~\ref{tab:app_multi_agent_guidance}.

\subsection{Full Per Agent Results}
\label{app:agent_full_results}

\begin{table}[H]
\centering
\caption{
\textbf{Effect of retrieved application memory on frozen GUI agents.}
Values are application-macro Success Rate, obtained by averaging
\textsc{FirstActionSuccess} within each application and then across
applications. GCFSim provides the strongest non-oracle memory by point estimate
for all seven agents.
}
\label{tab:app_multi_agent_guidance}

\begin{tabular}{lccccc}
\toprule
\textbf{Agent}
& \textbf{No Memory}
& \textbf{Visual}
& \textbf{Distance}
& \textbf{GCFSim}
& \textbf{Oracle} \\
\midrule

MAI-UI-8B (4 bit AWQ LLM)
& .370 & .462 & .482 & \textbf{.520} & .538 \\

MAI-UI-2B
& .391 & .477 & .509 & \textbf{.533} & .574 \\

UI-TARS-1.5-7B
& .327 & .381 & .407 & \textbf{.422} & .430 \\

UI-TARS-2B-SFT
& .161 & .234 & .238 & \textbf{.245} & .263 \\

GUI-Owl-7B
& .323 & .360 & .387 & \textbf{.397} & .407 \\

Qwen2.5-VL-7B
& .235 & .296 & .316 & \textbf{.333} & .358 \\

Jedi-3B
& .321 & .331 & .329 & \textbf{.335} & .342 \\

\bottomrule
\end{tabular}
\end{table}

GCFSim yields the highest non-oracle Success Rate by point estimate for every
evaluated agent. To assess the uncertainty of the improvements over Goal
Distance, we perform paired application-level bootstrap resampling with
10,000 samples over the same 49 applications used in
Table~\ref{tab:app_multi_agent_guidance}. Table~\ref{tab:agent_bootstrap}
reports the paired differences.

\begin{table}[H]
\centering
\small
\caption{
\textbf{Paired downstream improvement of GCFSim over Goal Distance.}
Confidence intervals are obtained from 10,000 paired application-level
bootstrap samples. W/T/L denotes the number of applications on which GCFSim
has higher, equal, or lower \textsc{FirstActionSuccess}, respectively.
}
\label{tab:agent_bootstrap}

\begin{tabular}{lccc}
\toprule
\textbf{Agent}
& \textbf{$\Delta$ Success Rate}
& \textbf{95\% CI}
& \textbf{W/T/L} \\
\midrule

MAI-UI-8B (4 bit AWQ LLM)
& \textbf{+.040} & $[+.023,+.056]$ & 33/5/11 \\

MAI-UI-2B
& \textbf{+.024} & $[+.012,+.036]$ & 32/5/12 \\

UI-TARS-1.5-7B
& \textbf{+.016} & $[+.003,+.029]$ & 27/8/14 \\

UI-TARS-2B-SFT
& +.007 & $[-.004,+.018]$ & 25/11/13 \\

GUI-Owl-7B
& +.011 & $[-.005,+.026]$ & 23/10/16 \\

Qwen2.5-VL-7B
& \textbf{+.018} & $[+.004,+.032]$ & 27/9/13 \\

Jedi-3B
& +.006 & $[-.006,+.017]$ & 19/13/17 \\

\bottomrule
\end{tabular}
\end{table}

The paired improvement is positive for all seven agents. The 95\% confidence
interval excludes zero for MAI-UI-8B, MAI-UI-2B, UI-TARS-1.5-7B, and
Qwen2.5-VL-7B. For UI-TARS-2B-SFT, GUI-Owl-7B, and Jedi-3B, the intervals
include zero, so the corresponding per-agent gains should not be interpreted
as statistically distinguishable in this evaluation.

These results indicate that improved functional retrieval can translate into
better first-action decisions across several frozen agent architectures, while
also showing that the magnitude and statistical strength of the improvement
varies across agents. Complete multi-step task success is evaluated separately
in Appendix~\ref{app:agent_multistep}.

\subsection{Closed-Loop Multi-Step Evaluation}
\label{app:agent_multistep}

We additionally evaluate whether the benefit of retrieved guidance persists
when retrieval and agent inference are repeated over multiple navigation
decisions. Starting from a test query state $s_0$, the agent retrieves memory
using the current screenshot and goal, predicts an action, and grounds that
action to an observed outgoing edge of the current state. If the predicted
action corresponds to a valid but suboptimal edge, that transition is executed
rather than resetting the agent to an optimal path. Retrieval and inference
are then repeated from the resulting state. An episode succeeds only when the
agent reaches an exact goal target within the rollout horizon. 

This evaluation therefore differs from
\textsc{FirstActionSuccess}: the latter tests whether a single predicted
action is graph optimal, whereas the closed-loop evaluation allows early
mistakes to change all subsequent states and decisions.

\paragraph{Rollout horizon and termination.}
For each episode, we determine the rollout horizon from the exact
graph distance between the initial state and the goal. Specifically,
the maximum number of transitions is

\[
H = \max(10, 2D_0),
\]

where $D_0$ denotes the exact graph distance from the initial state
to the goal. No explicit maximum-step override was specified, so this default horizon was
used throughout the evaluation.

An episode terminates when the first of the following conditions
is met:
\begin{enumerate}
    \item \textbf{Success:} The current state belongs to the exact
    target set $T_g$.
    \item \textbf{Loop:} The same state has been visited more than
    three times.
    \item \textbf{No outgoing edge:} The current state has no
    observed outgoing transitions or associated action bounding boxes.
    \item \textbf{Ungrounded action:} The agent's predicted action
    cannot be grounded to an observed outgoing edge.
    \item \textbf{Horizon:} The rollout exhausts $H$ transitions
    without reaching $T_g$.
\end{enumerate}

All transitions follow the observed edge grounded to the agent's
predicted action. We do not reset the agent to an optimal trajectory
or use teacher actions following suboptimal decisions. Success is
determined exclusively using the exact target set, without using
semantic target equivalence.

\begin{table}[H]
\centering
\small
\caption{
\textbf{Closed-loop multi-step task success.}
At each visited state, retrieval and frozen-agent inference are repeated, and
valid suboptimal actions transition to their observed successor states.
$\Delta$ and 95\% CIs compare GCFSim against Goal Distance using paired
application-level bootstrap resampling.
}
\label{tab:multistep_agents}

\resizebox{\linewidth}{!}{%
\begin{tabular}{lccccccc}
\toprule
\textbf{Agent}
& \textbf{NoMem}
& \textbf{Visual}
& \textbf{Distance}
& \textbf{GCFSim}
& \textbf{Oracle}
& $\boldsymbol{\Delta}$ \textbf{vs.\ Distance}
& \textbf{95\% CI} \\
\midrule

MAI-UI-8B
& .20 & .25 & .29 & \textbf{.32} & .36
& +.03 & $[+.014,+.047]$ \\

UI-TARS-1.5-7B
& .12 & .15 & .17 & \textbf{.20} & .23
& +.03 & $[+.009,+.051]$ \\

Qwen2.5-VL-7B
& .09 & .12 & .14 & \textbf{.16} & .19
& +.02 & $[+.003,+.037]$ \\

\bottomrule
\end{tabular}%
}
\end{table}

GCFSim improves application-macro Task Success over Goal Distance for all
three evaluated agents. The absolute success rates are lower than the
first-action results because successful completion requires multiple
consecutive navigation decisions and retrieval, grounding, and action errors
can accumulate throughout the trajectory. Nevertheless, the advantage of
functional retrieval persists under repeated closed-loop use.

\paragraph{Multi-step retrieval cost.}
We also measure cumulative retrieval latency during the same closed-loop
episodes. Retrieval placement depends on the frozen agent's GPU usage.
For MAI-UI-8B, the agent occupies one GPU and retrieval runs on a separate
GPU. UI-TARS-1.5-7B and Qwen2.5-VL-7B use two-GPU tensor parallelism, so
retrieval runs on CPU. We therefore compare retrieval methods only within the
same agent and execution setting rather than comparing absolute latency across
agents.

Within each execution setting, GCFSim and Goal Distance have nearly identical
per-call retrieval cost: $2.8$ vs.\ $2.7$\,ms for MAI-UI-8B,
$86.7$ vs.\ $86.7$\,ms for UI-TARS-1.5-7B, and $86.6$ vs.\
$86.5$\,ms for Qwen2.5-VL-7B. The corresponding cumulative
GCFSim--Distance differences are $+1.3$\,ms, $+10.9$\,ms, and
$-2.6$\,ms per episode, respectively.

\begin{table}[H]
\centering
\small
\caption{
\textbf{Closed-loop retrieval latency.}
Distance and GCFSim are compared within the same agent execution setting.
MAI-UI-8B uses GPU retrieval, while UI-TARS-1.5-7B and Qwen2.5-VL-7B use
CPU retrieval because two-GPU tensor-parallel agent inference occupies both
GPUs. $\Delta$ denotes GCFSim minus Goal Distance cumulative retrieval
latency per episode.
}
\label{tab:multistep_latency}

\resizebox{\linewidth}{!}{%
\begin{tabular}{lccccc}
\toprule
\textbf{Agent}
& \textbf{Device}
& \textbf{Distance/call}
& \textbf{GCFSim/call}
& $\boldsymbol{\Delta}$ \textbf{/episode}
& \textbf{95\% CI} \\
\midrule

MAI-UI-8B
& GPU
& 2.7 ms
& 2.8 ms
& +1.3 ms
& $[+0.78,+1.77]$ \\

UI-TARS-1.5-7B
& CPU
& 86.7 ms
& 86.7 ms
& +10.9 ms
& $[-3.43,+25.57]$ \\

Qwen2.5-VL-7B
& CPU
& 86.5 ms
& 86.6 ms
& -2.6 ms
& $[-10.69,+4.74]$ \\

\bottomrule
\end{tabular}%
}
\end{table}

Thus, repeated GCFSim retrieval introduces essentially no additional per-call
retrieval cost relative to Goal Distance. Small differences in cumulative
episode latency primarily reflect differences in trajectory length and the
number of retrieval calls.

This evaluation operates over transitions observed during offline application
exploration rather than dynamic live-device execution. 

\paragraph{Interaction steps and episode execution time.}
We additionally report the mean number of interaction steps and
end-to-end computational time per episode to assess whether the
task-success improvements introduce additional interaction or
computational costs.

Table~\ref{tab:multistep_efficiency} reports application-macro
mean interaction steps and the average computational time per
episode, decomposed into retrieval and agent inference.

GCFSim uses a comparable number of interaction steps to Goal
Distance, with differences of $+0.24$, $+0.17$, and $-0.01$
steps for MAI-UI-8B, UI-TARS-1.5-7B, and Qwen2.5-VL-7B,
respectively.

End-to-end episode computation is dominated by agent inference.
The total computational time differs from Goal Distance by
approximately $+88$ ms, $+159$ ms, and $-11$ ms for the
three agents, respectively. In particular, retrieval accounts
for only a small fraction of the total episode computation.

These results indicate that the downstream benefits of GCFSim
are obtained with comparable interaction and computational
costs, without introducing a substantial retrieval bottleneck.

\begin{table}[t]
\centering
\small
\caption{
\textbf{Closed-loop interaction and computational efficiency.}
MeanSteps denotes the application-macro average number of
interaction steps across all episodes. Computational time is
reported in milliseconds per episode and includes retrieval
and agent inference.
}
\label{tab:multistep_efficiency}

\begin{tabular}{llrrrr}
\toprule
Agent & Method & MeanSteps & Retrieval & Agent & Total \\
 & & & (ms) & (ms) & (ms) \\
\midrule

MAI-UI-8B
& Distance & 3.44 & 10 & 4881 & 4891 \\
& GCFSim   & 3.68 & 11 & 4968 & 4979 \\

\midrule

UI-TARS-1.5-7B
& Distance & 3.49 & 334 & 4070 & 4405 \\
& GCFSim   & 3.66 & 345 & 4219 & 4564 \\

\midrule

Qwen2.5-VL-7B
& Distance & 2.50 & 258 & 2226 & 2483 \\
& GCFSim   & 2.49 & 255 & 2217 & 2472 \\

\bottomrule
\end{tabular}
\end{table}

\subsection{Distance Ambiguous Queries}
\label{app:distance_ambiguity}

To isolate cases in which goal distance cannot uniquely identify useful
navigation guidance, we define a \emph{distance ambiguous} subset. A query
$(q,g)$ belongs to this subset when the remaining candidate memory contains
states at the same goal distance that belong to different functional
continuation classes, and at least one candidate with
$C_g(s)=C_g(q)$ remains available. Thus, distance alone treats multiple
functionally different states as equally progressed toward the goal, even
though a functionally compatible retrieval is possible.

The subset is constructed from the application graph after applying the same
candidate memory filtering used in the main evaluation. It does not depend on
the state retrieved by GCFSim or any other method.

\begin{table}[H]
\centering
\small
\caption{
\textbf{Frozen agent performance on distance ambiguous queries.}
Values are application macro Success Rate on the distance ambiguous subset.
$\Delta$ denotes the improvement of GCFSim over Goal Distance.
}
\label{tab:app_distance_ambiguity}

\begin{tabular}{lccc}
\toprule
\textbf{Agent}
& \textbf{Goal Distance}
& \textbf{GCFSim}
& $\boldsymbol{\Delta}$ \\
\midrule

MAI-UI-8B (4 bit AWQ LLM) & .526 & \textbf{.591} & +.065 \\
MAI-UI-2B                  & .556 & \textbf{.596} & +.040 \\
UI-TARS-1.5-7B             & .434 & \textbf{.459} & +.025 \\
UI-TARS-2B-SFT              & .260 & \textbf{.266} & +.006 \\
GUI-Owl-7B                  & .415 & \textbf{.427} & +.012 \\
Qwen2.5-VL-7B               & .354 & \textbf{.369} & +.015 \\
Jedi-3B                      & .325 & \textbf{.338} & +.013 \\

\bottomrule
\end{tabular}
\end{table}

GCFSim improves Success Rate over Goal Distance for all seven agents. The
largest gains are observed for MAI-UI-8B ($+6.5$ points) and MAI-UI-2B
($+4.0$ points). These results provide a targeted test of the limitation of
distance based retrieval: when states with identical goal progress correspond
to different useful decisions, recursive functional information provides
additional guidance.

\subsection{Live-Device Navigation Evaluation}
\label{app:live_device}

To evaluate whether the benefits of functional memory retrieval
extend beyond navigation over recorded graph transitions, we conduct
an additional live-device evaluation on 20 Android applications.
Unlike the graph-based closed-loop evaluation in Appendix~\ref{app:agent_multistep},
predicted actions are executed directly in running applications,
and subsequent screenshots are obtained from the device rather
than retrieved from the exploration graph.

\paragraph{Experimental setup.}
We evaluate 20 Android applications with five navigation tasks per
application, yielding 100 distinct evaluation tasks. Each task
is executed under five random seeds, resulting in 500 live-device
episodes per retrieval method. We compare three settings:
\emph{No Memory}, \emph{Goal Distance}, and \emph{GCFSim}.
All methods use the same applications, tasks, and execution seeds and MAI-UI-8B as agent.

The evaluated applications are AliExpress, AutoScout24, eBooks Reader,
Google Maps, Wish, BBC Sport, Clock, wikiHow, Yelp, Walmart, OsmAnd,
SSENSE, IMDb, Chrome, Outlook, Breaking News, YouTube, TikTok,
Spotify, and Trip.com.

At each interaction step, the frozen GUI agent receives the
current device screenshot and user goal, uses the corresponding
retrieval method when applicable, and predicts an action.
The predicted action is executed on the running application,
and the resulting device observation is used for the next
decision. Thus, the agent interacts with the application
online rather than following predetermined graph successors.

\paragraph{Trajectory-based success evaluation.}
We use GPT-4o as a trajectory-level judge to assess
whether the agent reaches the intended goal. For each
live-device episode, the judge receives three inputs:
(i) the user goal, (ii) the desired target-node
description from the application graph, and
(iii) the recorded interaction trajectory, including
screenshots and executed actions.

GPT-4o compares the observed trajectory against
the user goal and target-node description to determine
whether the intended destination was reached. The judge
produces a binary success/failure judgment.

This protocol follows the trajectory-based LLM-as-judge
evaluation paradigm investigated by
\citet{wang2026benchmarking}. The same judging procedure
is applied consistently across all retrieval methods.

We define \emph{Goal Reach} as the percentage of
episodes judged successful by GPT-4o. The target-node
description is used exclusively for evaluation and
is not provided to the acting GUI agent. Accordingly,
the metric represents model-assessed goal reach rather
than programmatically verified device-state success.

\paragraph{Results.}
Table~\ref{tab:live_device_reach} reports the mean
GPT-4o-judged goal-reach rates across five seeds.
GCFSim achieves the highest performance, reaching
34.2\% of goals compared with 28.6\% for Goal Distance
and 24.2\% without memory.

\begin{table}[H]
\centering
\caption{GPT-4o-judged live-device goal reach across
20 Android applications (100 tasks, five execution seeds).
Confidence intervals are 95\% Student's $t$ intervals
over seeds.}
\label{tab:live_device_reach}
\small
\begin{tabular}{lcc}
\toprule
Method & Goal Reach (\%) & 95\% CI (\%) \\
\midrule
No Memory     & 24.2 & [23.2, 25.2] \\
Goal Distance & 28.6 & [26.3, 30.9] \\
\textbf{GCFSim} & \textbf{34.2} & \textbf{[31.7, 36.7]} \\
\bottomrule
\end{tabular}
\end{table}

\paragraph{Paired statistical comparisons.}
For each seed $s$, we compute the goal-reach rate
of method $M$ over the same 100 tasks:
\begin{equation}
r_M(s) =
\frac{1}{100}
\sum_{i=1}^{100} y_{M,i,s},
\end{equation}
where $y_{M,i,s}\in\{0,1\}$ denotes the GPT-4o
success judgment for task $i$ under method $M$
and seed $s$.

For methods $A$ and $B$, we form the paired
seed-level difference:
\begin{equation}
\delta_s = r_A(s)-r_B(s).
\end{equation}

We report the mean difference and its 95\%
Student's $t$ confidence interval:
\begin{equation}
\bar{\delta}
\pm t_{0.975,4}\frac{s_{\delta}}{\sqrt{5}},
\end{equation}
where $s_{\delta}$ is the sample standard deviation
of the five paired differences and
$t_{0.975,4}=2.776$.

Pairing is performed within each seed, with all
methods evaluated on the same applications and
tasks. This controls for shared variation across
matched executions.

\begin{table}[t]
\centering
\caption{Paired differences in GPT-4o-judged live-device
goal reach. Positive values favor the first method.
Confidence intervals are computed across five matched
execution seeds using Student's $t$ distribution.
Differences are reported in percentage points (pp).}
\label{tab:live_device_paired}
\small
\begin{tabular}{lcc}
\toprule
Comparison & Difference (pp) & Paired 95\% CI \\
\midrule
GCFSim $-$ Distance
& \textbf{+5.60} & \textbf{[+2.48, +8.72]} \\
Distance $-$ No Memory
& +4.40 & [+2.98, +5.82] \\
GCFSim $-$ No Memory
& +10.00 & [+7.52, +12.48] \\
\bottomrule
\end{tabular}
\end{table}

GCFSim improves goal reach over Goal Distance
by \textbf{5.60 percentage points}, with a paired
95\% confidence interval of $[+2.48,+8.72]$
percentage points. The improvement over No Memory
is 10.00 percentage points (95\% CI:
$[+7.52,+12.48]$).

All three reported paired confidence intervals
exclude zero, indicating statistically
distinguishable improvements under the
five-seed evaluation protocol.

\paragraph{Interpretation and limitations.}
These results complement the graph-based closed-loop
evaluation by demonstrating that GCFSim's retrieval
advantage can translate into improved goal reach
when predicted actions are executed directly in
running Android applications.

Unlike graph-based rollouts, live-device execution
allows subsequent observations to be determined
by the actual application rather than restricted
to previously observed graph transitions.

The reported confidence intervals characterize
variability across repeated executions of the fixed
100-task evaluation set. They do not directly
quantify generalization uncertainty across newly
sampled applications or tasks. Moreover, the
small number of execution seeds limits the precision
of the seed-level uncertainty estimates.

Task completion is assessed using GPT-4o rather
than a programmatic success checker. Although
trajectory-based LLM judging is an established
evaluation approach, such judgments can contain
false positives or false negatives, as discussed
by \citet{wang2026benchmarking}. We therefore
interpret the reported results as GPT-4o-assessed
goal reach.

Finally, this evaluation uses previously explored
applications with existing application-specific
memories and checkpoints. It supports live-device
navigation within the intended application-specific
setting but does not establish zero-shot
generalization to unseen applications, platforms,
or application versions.

\section{Additional Supervision Ablations}
\label{app:supervision_ablations}

\subsection{Controlled Supervision Relations}
\label{app:controlled_supervision}

The controlled experiment in
Table~\ref{tab:supervision_ablation} isolates the effect of the relation used
to supervise state similarity. All variants receive exactly the same state
pair instances in the same serialized batches. They also use the same
screenshot and goal encoder, metric architecture, loss formulation,
optimization settings, training budget, and evaluation candidate memories.
Only the supervision relation and the labels induced by that relation change.

For visual supervision, let
\[
v(s)
=
\frac{E_I(S_s)}
{\|E_I(S_s)\|_2}
\]
denote the normalized frozen SigLIP embedding of the screenshot associated
with state $s$. We define visual equivalence by
\[
s_i \sim^V s_j
\iff
v(s_i)^\top v(s_j) \ge \tau_V,
\]
where $\tau_V=0.85$ is the fixed visual-similarity threshold used to construct
the binary pair labels. This relation depends only on screenshot appearance
and is independent of the user goal.

For goal distance, two states are considered equivalent when they have the same
remaining distance to the goal:
\[
s_i \sim_g^D s_j
\iff
D_g(s_i)=D_g(s_j).
\]

For Abstract Q, equivalence is determined by the set of graph optimal abstract
actions,
\[
\mathcal A_\phi^*(s,g)
=
\{\phi(e):e\in E_g^*(s)\},
\]
such that
\[
s_i \sim_g^Q s_j
\iff
\mathcal A_\phi^*(s_i,g)
=
\mathcal A_\phi^*(s_j,g).
\]
This relation captures which abstract actions are immediately optimal, but
does not distinguish the continuation reached after taking those actions.

Functional supervision instead uses the recursive continuation classes:
\[
s_i\sim_g s_j
\iff
C_g(s_i)=C_g(s_j).
\]
It therefore preserves both the abstract optimal actions available at a state
and the functional structure of the states reached by those actions.

Because the underlying pair instances and batch order are fixed across all
four variants, differences in retrieval performance cannot be explained by
exposure to different training examples or optimization schedules.
Relation-dependent labels may change which pairs contribute as positives,
negatives, goal-flip constraints, or hard negatives, but the overall loss
formulation remains unchanged.
\subsection{Recursive Continuation Depth}
\label{app:recursion_depth}

To measure how much of the benefit comes from looking beyond the immediately
optimal actions, we construct truncated continuation teachers with
$h\in\{1,2,3,4,5\}$, together with the full recursive teacher. All depth
variants use the same data split, transition abstraction $\phi$, model
architecture, optimization procedure, and retrieval protocol.

At depth $h=1$, the continuation signature contains only the abstract optimal
actions:
\[
\mathcal N_g^{(1)}(s)
=
\{\phi(e):e\in E_g^*(s)\}.
\]
States with identical signatures receive the same class $C_g^{(1)}$. Thus,
$h=1$ captures immediate optimal action compatibility but does not consider
where those actions lead.

For $h>1$, we recursively include the continuation class of each optimal
successor:
\[
\mathcal N_g^{(h)}(s)
=
\left\{
\bigl(\phi(e),C_g^{(h-1)}(s')\bigr):
e=(s,s')\in E_g^*(s)
\right\},
\qquad
C_g^{(h)}(s)
=
\Phi_g^{(h)}\!\left(\mathcal N_g^{(h)}(s)\right).
\]
Target states retain the terminal class at every depth. Increasing $h$
therefore increases how much of the goal directed future structure is
preserved by the teacher.

The $h=1$ relation captures the same immediate optimal action information as
the Abstract Q relation in Table~\ref{tab:supervision_ablation}. The numerical
results differ because Table~\ref{tab:supervision_ablation} uses the strict
shared pair control, whereas the depth experiment follows the standard
continuation training construction. The former isolates the supervision
relation; the latter measures how retrieval changes as progressively deeper
continuation structure is added.

\begin{table}[H]
\centering
\small
\caption{
\textbf{Effect of continuation depth.}
Results use the 49-application corpus with application macro averaging and
report mean$\pm$standard deviation across three seeds.
}
\label{tab:recursion_depth_full}

\begin{tabular}{lccc}
\toprule
\textbf{Teacher}
& \textbf{NA@1}
& \textbf{Conflict NA}
& \shortstack{\textbf{OptimalAction}\\\textbf{SemSim@1}} \\
\midrule

$h=1$
& $.436{\pm}.005$
& $.311{\pm}.007$
& $.613{\pm}.003$ \\

$h=2$
& $.486{\pm}.008$
& $.371{\pm}.006$
& $.631{\pm}.004$ \\

$h=3$
& $.511{\pm}.003$
& $.400{\pm}.004$
& $.634{\pm}.001$ \\

$h=4$
& $.512{\pm}.002$
& $.403{\pm}.005$
& $.636{\pm}.001$ \\

$h=5$
& $.506{\pm}.005$
& $.401{\pm}.007$
& $.634{\pm}.002$ \\

Full
& $\mathbf{.517{\pm}.005}$
& $.401{\pm}.008$
& $\mathbf{.637{\pm}.004}$ \\

\bottomrule
\end{tabular}
\end{table}

Immediate action supervision reaches $.436$ \textsc{NextAction@1}. Adding one
level of successor structure raises performance to $.486$, and $h=3$ reaches
$.511$, close to the full recursive teacher at $.517$. The largest gains
therefore come from incorporating the first few levels of continuation
structure rather than from matching immediate optimal actions alone.

\paragraph{Paired Comparisons Across Continuation Depths}

\begin{table}[H]
\centering
\small
\caption{
\textbf{Paired \textsc{NextAction@1} comparisons across continuation depths.}
Confidence intervals are computed from 10,000 application-level bootstrap
samples. W/T/L gives application-level wins, ties, and losses for the first
method in each comparison. Paired differences are computed from unrounded
per-application scores and therefore need not exactly equal differences between
the rounded macro means in Table~\ref{tab:recursion_depth_full}.
}
\label{tab:depth_pairwise}

\begin{tabular}{lccc}
\toprule
\textbf{Comparison}
& $\boldsymbol{\Delta}$ \textbf{NA@1}
& \textbf{95\% CI}
& \textbf{W/T/L} \\
\midrule

Full $-\, h=1$
& $+.080$
& $[+.061,+.099]$
& $41/0/8$ \\

Full $-\, h=2$
& $+.030$
& $[+.018,+.041]$
& $38/1/10$ \\

Full $-\, h=3$
& $+.005$
& $[-.007,+.017]$
& $24/5/20$ \\

$h=2 - h=1$
& $+.050$
& $[+.034,+.066]$
& $35/4/10$ \\

$h=3 - h=1$
& $+.075$
& $[+.056,+.095]$
& $41/1/7$ \\

\bottomrule
\end{tabular}
\end{table}

Full recursion substantially improves over immediate action equivalence.
However, $h=3$ is already close to the full teacher, and the confidence
interval for their difference includes zero. These results suggest that most
of the useful structural information lies within the first few continuation
levels. The full recursive definition remains useful because it captures the
complete goal directed continuation structure without introducing a manually
chosen horizon.

\subsection{Loss-Term Ablation}
\label{app:loss_ablation}

The full-model reference scores are reported separately for each
experiment. The continuation-depth experiment reports
$0.517\pm0.005$, whereas the loss-term and goal-flip sensitivity
experiments use their corresponding full-model reference of
$0.519\pm0.007$. All paired comparisons within each experiment
are calculated relative to its respective full-model reference.

\begin{table}[H]
\centering
\small
\caption{\textbf{Ablation of GCFSim loss terms.}
Each condition removes one term from the full objective while keeping the
architecture, training pairs, optimization, data splits, and training budget
fixed. Results are application-macro means over 49 applications and three
training seeds.}
\label{tab:loss_ablation}
\begin{tabular}{lcccc}
\toprule
\textbf{Loss condition}
& \textbf{NextAction@1}
& \textbf{Conflict NA}
& \textbf{SemPlanSim@1}
& \textbf{Equiv@1} \\
\midrule
Full
& $.519\pm.007$
& $.405\pm.004$
& $.638\pm.002$
& $.665\pm.005$ \\

w/o BCE
& $.513\pm.004$
& $.405\pm.005$
& $.631\pm.003$
& $.678\pm.011$ \\

w/o Flip
& $.501\pm.006$
& $.381\pm.005$
& $.629\pm.002$
& $.594\pm.009$ \\

w/o SupCon
& $.478\pm.016$
& $.331\pm.014$
& $.625\pm.002$
& $.529\pm.004$ \\

w/o NCE
& $.493\pm.013$
& $.380\pm.018$
& $.625\pm.004$
& $.637\pm.013$ \\

w/o Hard
& $.514\pm.005$
& $.402\pm.009$
& $.634\pm.001$
& $.665\pm.009$ \\
\bottomrule
\end{tabular}
\end{table}

\begin{table}[H]
\centering
\small
\caption{\textbf{Paired effect of removing individual loss terms.}
$\Delta$ denotes ablation minus the full GCFSim objective. Confidence
intervals use 10,000 paired application-level bootstrap samples.}
\label{tab:loss_ablation_bootstrap}
\begin{tabular}{lccc}
\toprule
\textbf{Comparison}
& $\boldsymbol{\Delta}$ \textbf{NA@1}
& \textbf{95\% CI}
& \textbf{W/T/L} \\
\midrule
w/o BCE $-$ Full
& $-.005$ & $[-.017,+.006]$ & 22/2/25 \\

w/o Flip $-$ Full
& $-.018$ & $[-.030,-.007]$ & 18/1/30 \\

w/o SupCon $-$ Full
& $-.041$ & $[-.058,-.024]$ & 12/1/36 \\

w/o NCE $-$ Full
& $-.026$ & $[-.037,-.015]$ & 11/5/33 \\

w/o Hard $-$ Full
& $-.005$ & $[-.015,+.005]$ & 22/7/20 \\
\bottomrule
\end{tabular}
\end{table}

Removing supervised contrastive learning produces the largest degradation
($\Delta=-.041$), followed by NT-Xent ($-.026$) and goal-flip supervision
($-.018$); all three confidence intervals exclude zero. In contrast, removing
the BCE or online hard-negative term produces only small differences whose
confidence intervals include zero. The auxiliary metrics show a similar
pattern: removing goal-flip or supervised contrastive supervision causes
particularly large reductions in \textsc{Equiv@1}. Thus, the main retrieval
gain is driven primarily by the contrastive and goal-conditioned components of
the objective, while BCE and online hard-negative terms provide smaller
marginal contributions under the current recipe.

\subsection{Sensitivity to the Goal-Flip Weight}
\label{app:flip_sensitivity}

\begin{table}[H]
\centering
\small
\caption{\textbf{Sensitivity to the goal-flip coefficient.}
All coefficients except $\lambda_{\mathrm{flip}}$ are fixed to their default
values. Results are application-macro means over 49 applications and three
training seeds.}
\label{tab:flip_sensitivity}
\begin{tabular}{ccccc}
\toprule
$\boldsymbol{\lambda_{\mathrm{flip}}}$
& \textbf{NextAction@1}
& \textbf{Conflict NA}
& \textbf{SemPlanSim@1}
& \textbf{Equiv@1} \\
\midrule
0.0 & $.501\pm.006$ & $.381\pm.005$ & $.629\pm.002$ & $.594\pm.009$ \\
0.5 & $.514\pm.007$ & $.406\pm.005$ & $.631\pm.002$ & $.651\pm.014$ \\
1.0 & $.524\pm.001$ & $.415\pm.004$ & $.636\pm.005$ & $.665\pm.007$ \\
\textbf{2.0} & $\mathbf{.519\pm.007}$ & $\mathbf{.405\pm.004}$ &
$\mathbf{.638\pm.002}$ & $\mathbf{.665\pm.005}$ \\
4.0 & $.510\pm.005$ & $.393\pm.004$ & $.638\pm.000$ & $.641\pm.013$ \\
\bottomrule
\end{tabular}
\end{table}

\begin{table}[H]
\centering
\small
\caption{\textbf{Paired sensitivity to $\lambda_{\mathrm{flip}}$.}
$\Delta$ denotes each setting minus the default
$\lambda_{\mathrm{flip}}=2$.}
\label{tab:flip_sensitivity_bootstrap}
\begin{tabular}{lccc}
\toprule
\textbf{Comparison}
& $\boldsymbol{\Delta}$ \textbf{NA@1}
& \textbf{95\% CI}
& \textbf{W/T/L} \\
\midrule
0.0 vs.\ 2.0 & $-.018$ & $[-.030,-.007]$ & 18/1/30 \\
0.5 vs.\ 2.0 & $-.004$ & $[-.014,+.005]$ & 18/4/27 \\
1.0 vs.\ 2.0 & $+.005$ & $[-.005,+.014]$ & 22/4/23 \\
4.0 vs.\ 2.0 & $-.009$ & $[-.020,+.002]$ & 21/2/26 \\
\bottomrule
\end{tabular}
\end{table}

Removing goal-flip supervision entirely significantly degrades retrieval
relative to the default ($\Delta=-.018$, 95\% CI $[-.030,-.007]$).
However, all tested nonzero weights in
$\lambda_{\mathrm{flip}}\in\{0.5,1,2,4\}$ are statistically
indistinguishable from the default under paired application-level bootstrap.
Although $\lambda_{\mathrm{flip}}=1$ has the highest point estimate
($.524$), its difference from the default is only $+.005$ with a confidence
interval spanning zero. Thus, goal-flip supervision is important, but
performance is not sensitive to its precise coefficient over a broad nonzero
range.
\section{Additional Qualitative Examples}
\label{app:visualization}

\subsection{Retrieval Examples}

\begin{figure}[H]
    \centering
    \includegraphics[
        height=0.76\textheight,
        keepaspectratio
    ]{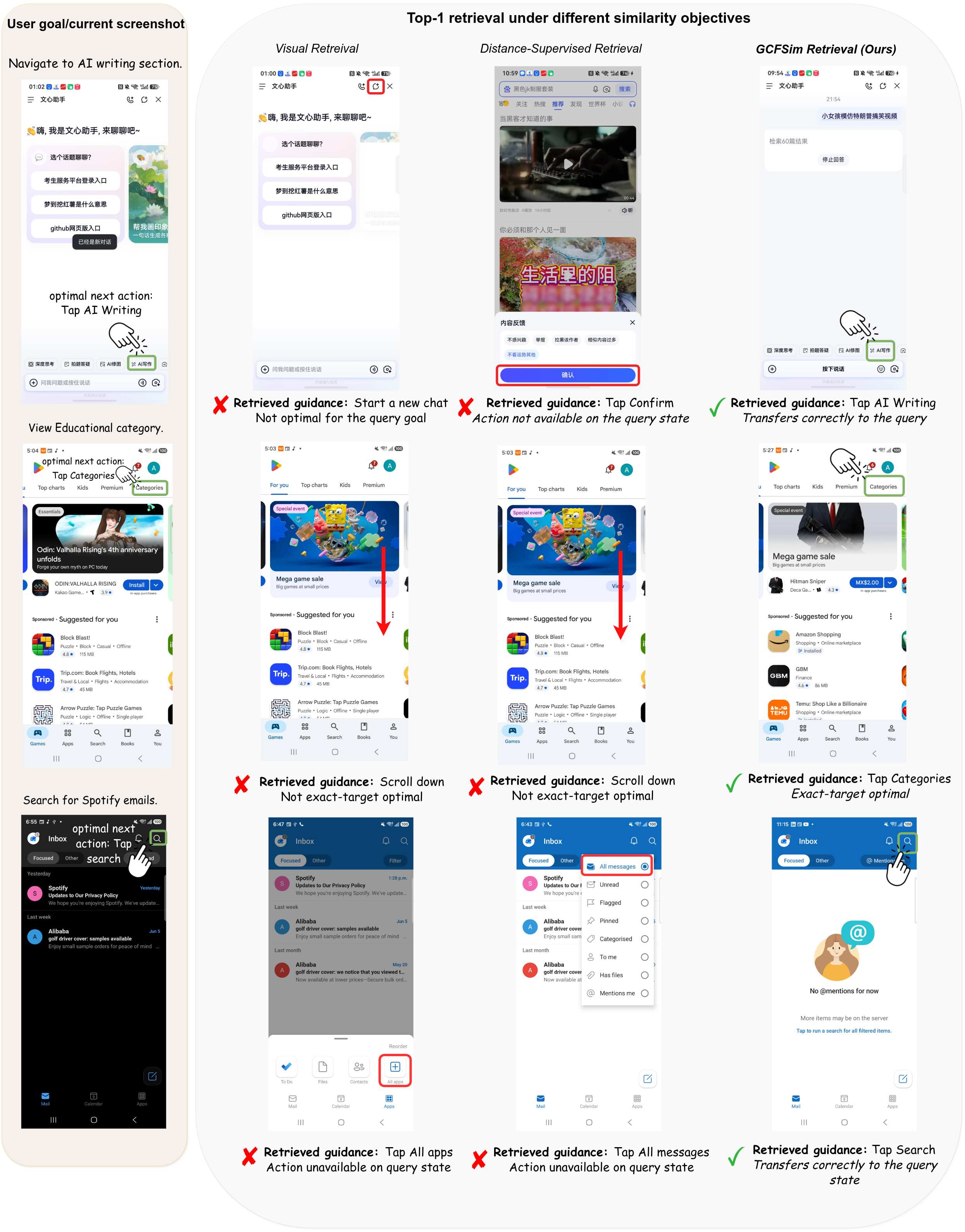}
    \caption{
    \textbf{Additional qualitative retrieval examples.}
    Visual and distance-supervised retrieval can return non-optimal or
    non-transferable guidance, while GCFSim retrieves functionally compatible
    states whose guidance transfers to the query.
    }
    \label{fig:qualitative_examples}
\end{figure}

Figure~\ref{fig:qualitative_examples} compares visual retrieval,
distance-supervised retrieval, and GCFSim. Visual or distance-based retrieval
can return states with similar appearance or goal progress but non-transferable
guidance, whereas GCFSim retrieves functionally compatible states whose
guidance yields an exact-target optimal next action,
$\hat a(s_q\mid r,g)\in\mathcal A_{\mathrm{exact}}^*(s_q,g)$.

\subsection{Qualitative Comparison with Immediate-Action Supervision}
\label{app:qualitative_abstract_q}

\begin{figure}[H]
    \centering
    \includegraphics[
        height=0.68\textheight,
        keepaspectratio
    ]{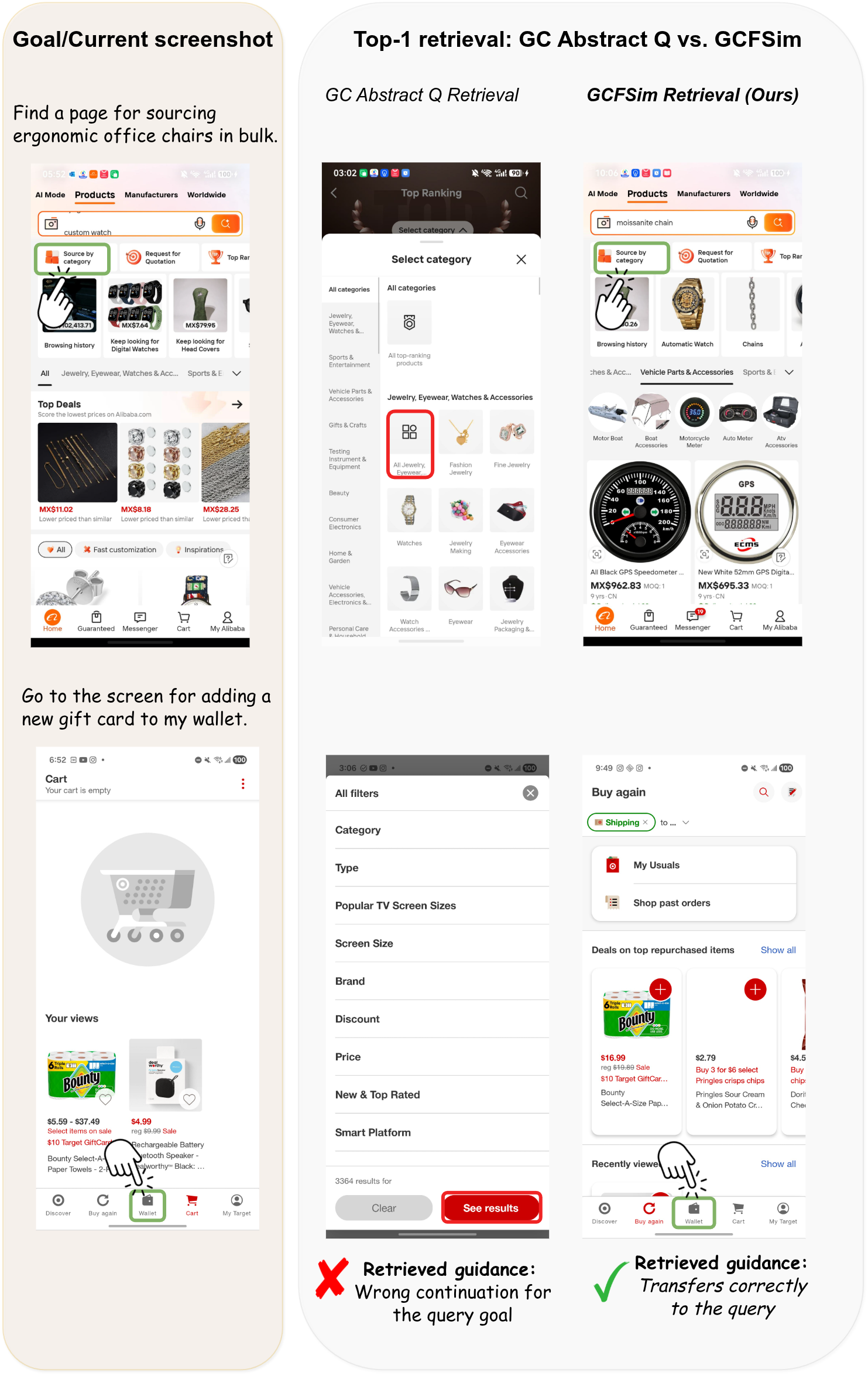}
    \caption{
    \textbf{GC Abstract Q vs.\ GCFSim.}
    GC Abstract Q can retrieve states whose immediate action structure appears
    compatible but whose continuation is incompatible with the query goal.
    GCFSim retrieves states whose guidance transfers correctly to the query.
    }
    \label{fig:abstract_q_examples}
\end{figure}

Figure~\ref{fig:abstract_q_examples} illustrates why immediate optimal-action
information alone is insufficient. GC Abstract Q can retrieve states with
compatible immediate actions but incompatible continuations, whereas GCFSim
retrieves guidance that transfers correctly to the query.

\subsection{Goal-Dependent Functional Equivalence}
\label{app:goal_flip_examples}

\begin{figure}[H]
    \centering
    \includegraphics[
        height=0.66\textheight,
        keepaspectratio
    ]{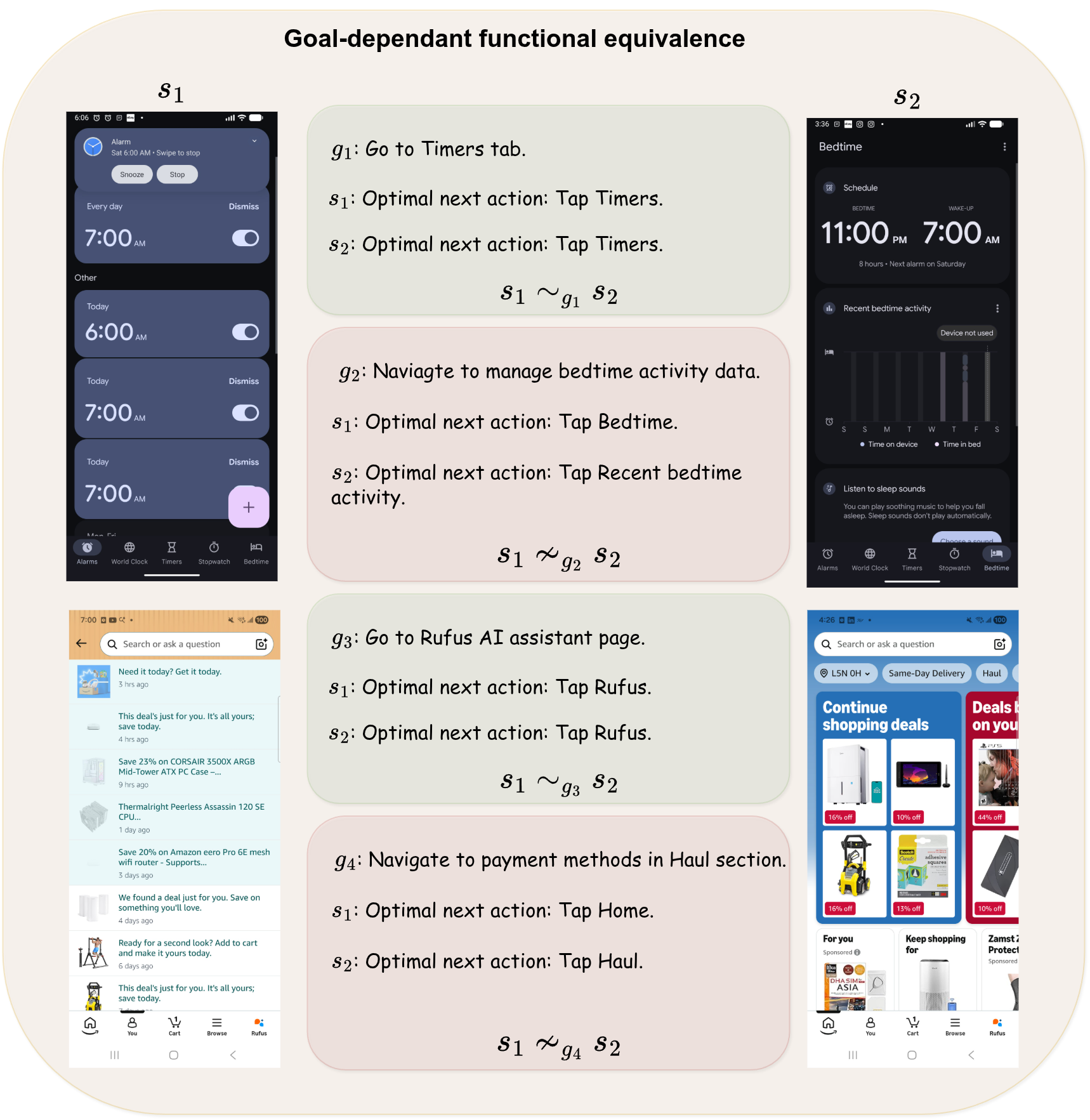}
    \caption{
    \textbf{Goal-dependent functional equivalence.}
    For the same pair of UI states, the functional relation can change with the
    user goal. Under one goal the states provide equivalent goal-directed
    guidance, while under another they require different useful decisions,
    illustrating why functional similarity must be conditioned on the goal.
    }
    \label{fig:goal_flip_examples}
\end{figure}

Functional similarity depends on the user goal.
Figure~\ref{fig:goal_flip_examples} shows two cases in which the same pair of
UI states is functionally equivalent for one goal but not for another.
Under one goal, both states support the same useful next decision; under the
other, they require different goal-directed decisions. This qualitatively
illustrates the goal-flip phenomenon underlying
Proposition~\ref{prop:goal_conditioning}.

\section{Retrieval Failure Analysis}
\label{app:failure_analysis}

\subsection{Oracle Analysis Within the Top $K$}
\label{app:na_oracle}

We first separate errors caused by insufficient memory coverage from errors
caused by retrieval ranking. All analyses use the same candidate memory as the
main evaluation after applying the leave one visual filtering protocol.

For a query state $s_q$ and goal $g$, let
$\operatorname{TopK}(s_q,g)$ denote the $K$ highest ranked memory states.
A retrieved state $r$ provides useful guidance when its transferred action is
exact-target optimal for the query, i.e.,
\[
\hat a(s_q\mid r,g)
\in
\mathcal A_{\mathrm{exact}}^*(s_q,g).
\]

We define
\[
\textsc{NAOracle@K}(s_q,g)
=
\mathbbm{1}
\left[
\exists\, r\in \operatorname{TopK}(s_q,g)
\;:\;
\hat a(s_q\mid r,g)
\in
\mathcal A_{\mathrm{exact}}^*(s_q,g)
\right].
\]

Thus, \textsc{NAOracle@1} is identical to \textsc{NextAction@1}.
For $K>1$, the metric asks whether at least one of the top $K$ retrieved states
contains transferable optimal guidance, assuming an oracle can select the
useful state from that set. This separates the ordering of candidates from
whether useful guidance is present in memory at all.

\begin{figure}[H]
    \centering
    \includegraphics[width=0.5\linewidth]
    {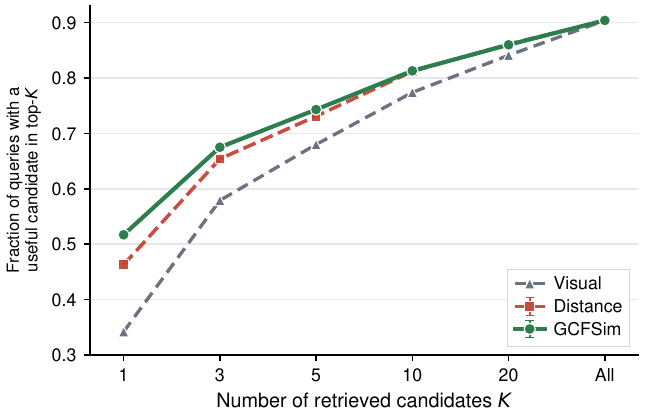}
    \caption{
    \textbf{Top $K$ guidance coverage.}
    Fraction of queries for which at least one of the top $K$ retrieved states
    provides transferable optimal guidance.
    }
    \label{fig:na_oracle_k}
\end{figure}

For GCFSim, \textsc{NextAction@1} is $.517$, while
\textsc{NAOracle@3} reaches $.675$. Thus, an additional $15.8\%$ of queries
already contain useful guidance within the first three retrieved states even
though it is not ranked first.

When the entire candidate memory is searched, transferable optimal guidance
exists for $.904$ of queries. The memory coverage failure rate is therefore
only $.096$, whereas the difference between full memory coverage and GCFSim
top 1 retrieval is $.387$.

Figure~\ref{fig:na_oracle_k} further shows that the advantage of GCFSim over
Goal Distance is largest at small $K$ and narrows as more candidates are
considered. This indicates that functional retrieval primarily improves the
ordering of useful states near the top of the ranking rather than changing
whether useful guidance exists somewhere in memory.

\subsection{Top 1 Failure Decomposition}
\label{app:failure_decomposition}

We next decompose GCFSim's top 1 outcomes to identify the source of the
remaining errors. A \emph{useful candidate} is any memory state whose
transferred action belongs to $\mathcal A_{\mathrm{exact}}^*(s_q,g)$.

Each query is assigned to one of four mutually exclusive outcomes:

\begin{itemize}
    \item \textbf{Success:} the top retrieved state provides transferable
    optimal guidance.

    \item \textbf{Memory coverage failure:} no candidate in the available
    memory provides transferable optimal guidance.

    \item \textbf{Functional ranking failure:} useful guidance exists
    somewhere in memory, but the top retrieved state fails to transfer an
    optimal action and belongs to a different continuation class from the
    query.

    \item \textbf{Action transfer or grounding failure:} useful guidance
    exists somewhere in memory, and the top retrieved state belongs to the
    same continuation class as the query, but its concrete action does not
    transfer successfully.
\end{itemize}

\begin{table}[H]
\centering
\small
\caption{
\textbf{GCFSim top 1 outcome decomposition.}
Fractions use application macro averaging and sum to one.
}
\label{tab:failure_decomposition_table}

\begin{tabular}{lc}
\toprule
\textbf{Outcome} & \textbf{Fraction} \\
\midrule

Success
& $.517{\pm}.005$ \\

Memory coverage failure
& $.096$ \\

Functional ranking failure
& $.341{\pm}.004$ \\

Action transfer or grounding failure
& $.046{\pm}.002$ \\

\bottomrule
\end{tabular}
\end{table}

Functional ranking is the dominant residual failure mode. Since the total top-1
failure rate is $1-.517=.483$, functional ranking failures account for
approximately $.341/.483=70.6\%$ of unsuccessful queries. By comparison, memory coverage failures account for
$9.6\%$ of all queries, while another $4.6\%$ retrieve a state from the
correct continuation class whose concrete action still fails to transfer.

Thus, for most remaining failures, useful guidance is already present in
memory but is not ranked first. Insufficient memory coverage and concrete
action transfer account for substantially smaller portions of the error,
identifying improved discrimination near the top of the ranking as the main
opportunity for further gains.
\section{Generalization and Semantic-Retrieval Controls}
\label{app:generalization_controls}

The primary evaluation in Sec.~\ref{sec:experimental_setup} holds out user
goals within each explored application, but does not require query states or
goal targets to be disjoint across the train, validation, and test goal sets.
We therefore perform two stricter generalization evaluations and an additional
training-free semantic retrieval control.

\subsection{Unseen-State Evaluation}
\label{app:unseen_state}

The primary goal split permits a test-query state to have appeared during
representation training under a different goal. To test whether GCFSim's
advantage depends on such exposure, we construct an unseen-state evaluation
that removes entire visual groups from representation training.

States are grouped using the frozen SigLIP screenshot encoder with cosine
similarity threshold $\tau_{\mathrm{dup}}=0.92$, matching the near-duplicate
criterion used by the leave-one-visual evaluation protocol. We select held-out
visual groups containing test-query states and exclude every state in those
groups from all training and validation model inputs, including positive and
negative pairs and hard-negative sampling. The original train/validation/test
goal split is otherwise unchanged. The explored application graph remains
available for constructing supervision for the remaining training states; this
experiment therefore tests unseen screenshot/state representations within the
intended previously explored application setting rather than cross-application
generalization.

The resulting evaluation contains 578 held-out queries across all 49
applications. Table~\ref{tab:unseen_state_results} reports
\textsc{NextAction@1}.

\begin{table}[t]
\centering
\caption{Unseen-state retrieval performance. Query screens and their
near-duplicates are excluded from representation training. Learned methods
report mean$\pm$standard deviation over three seeds.}
\label{tab:unseen_state_results}
\begin{tabular}{lc}
\toprule
Method & \textsc{NextAction@1} $\uparrow$ \\
\midrule
Visual SigLIP & \textbf{.325} \\
Goal Distance & .273$\pm$.016 \\
Visual + Distance & .281$\pm$.005 \\
GC Abstract Q & .259$\pm$.009 \\
GCFSim & .306$\pm$.007 \\
\bottomrule
\end{tabular}
\end{table}

Relative to the learned goal-conditioned baselines, GCFSim improves
\textsc{NextAction@1} over Goal Distance by $+.033$ with a 95\%
application-bootstrap confidence interval of $[+.008,+.060]$, over GC Abstract
Q by $+.047$ with interval $[+.009,+.085]$, and over Visual + Distance by
$+.025$ with interval $[+.001,+.050]$. Thus, the benefit of functional
continuation supervision over goal-distance, immediate-action, and
visual--distance supervision persists when the query screen and its
near-duplicates are absent from representation training.

Visual SigLIP is particularly competitive in this harder unseen-state setting,
reaching .325 compared with .306 for GCFSim. We therefore do not interpret
this experiment as showing that GCFSim universally dominates visual retrieval
on entirely unseen screens. Rather, it shows that GCFSim's advantage over the
learned goal-conditioned alternatives is not explained solely by memorization
of screenshots observed during representation training.

\subsection{Target-Disjoint Goal Splits}
\label{app:target_disjoint}

The primary split holds out natural-language goals but does not explicitly
prevent training and test goals from referring to overlapping destination
states. We therefore construct a stricter target-disjoint split.

For two goals $g_i$ and $g_j$, we place them in the same connected component
if any of the following holds: their exact target sets overlap, the Jaccard
similarity between their semantic target sets is at least $0.5$, or their
semantic target-set containment is at least $0.8$. We define containment as
\[
\max\left(
\frac{|T_i^{\mathrm{sem}}\cap T_j^{\mathrm{sem}}|}
{|T_i^{\mathrm{sem}}|},
\frac{|T_i^{\mathrm{sem}}\cap T_j^{\mathrm{sem}}|}
{|T_j^{\mathrm{sem}}|}
\right).
\]
Connected components are assigned atomically to train, validation, and test
partitions while preserving the original $14/5/5$ split sizes as closely as
possible. Under this construction, there is no train--test, train--validation,
or validation--test exact-target overlap, and no cross-split semantic overlap
under the criteria above.

We evaluate five independently constructed target-disjoint splits, with three
training seeds per split, on the same 49-application corpus. Table
~\ref{tab:target_disjoint_results} reports application-macro results.

\begin{table}[t]
\centering
\caption{Retrieval under target-disjoint goal splits. Means and standard
deviations are computed across five independently constructed splits.}
\label{tab:target_disjoint_results}
\begin{tabular}{lcccc}
\toprule
Method &
\textsc{NA@1} $\uparrow$ &
\textsc{Conflict NA} $\uparrow$ &
\textsc{OptimalActionSemSim@1} $\uparrow$ &
\textsc{Equiv@1} $\uparrow$ \\
\midrule
Visual &
.318$\pm$.013 &
.206$\pm$.011 &
.535$\pm$.017 &
.151$\pm$.010 \\
Goal Distance &
.433$\pm$.008 &
.348$\pm$.008 &
.588$\pm$.005 &
.229$\pm$.007 \\
GC Abstract Q &
.399$\pm$.006 &
.321$\pm$.005 &
.586$\pm$.009 &
.223$\pm$.008 \\
GCFSim &
\textbf{.454$\pm$.008} &
\textbf{.364$\pm$.008} &
\textbf{.617$\pm$.014} &
\textbf{.298$\pm$.008} \\
\bottomrule
\end{tabular}
\end{table}

Using paired application-level bootstrap resampling on split-averaged
per-application scores, GCFSim improves \textsc{NextAction@1} over Goal
Distance by $+.021$ with a 95\% confidence interval of $[+.007,+.035]$ and
over GC Abstract Q by $+.055$ with interval $[+.038,+.074]$. The corresponding
application-level win/tie/loss counts are $33/1/15$ and $41/0/8$,
respectively.

The margin over Goal Distance is smaller than in the primary split, indicating
that overlapping destinations make the original setting somewhat easier.
Nevertheless, the advantage of functional continuation remains positive when
exact and strongly overlapping semantic targets are separated across splits.
This experiment does not establish cross-application transfer or the absence
of all possible soft semantic relatedness between goals.

\subsection{Platform-Stratified Retrieval Evaluation}
\label{app:platform_stratified}

We examine whether the retrieval advantage of application-specific GCFSim
is consistent across the two platforms represented in our corpus.
Applications are grouped by their platform metadata into 37 Android and 12 HarmonyOS
applications. Importantly, this analysis uses the original
application-specific checkpoints without retraining or modifying the
experimental protocol.

Table~\ref{tab:platform_stratified} reports application-macro
\textsc{NextAction@1} separately for each platform. GCFSim outperforms
Goal Distance on both Android and HarmonyOS applications. On Android,
GCFSim achieves $.544{\pm}.009$, compared with $.490{\pm}.011$ for
Goal Distance. On HarmonyOS, it achieves $.428{\pm}.008$, compared
with $.376{\pm}.022$.

The paired application-level bootstrap comparison confirms that these
improvements are positive on both platforms. GCFSim improves over Goal
Distance by $+.054$ on Android (95\% CI $[+.039,+.070]$) and
$+.052$ on HarmonyOS (95\% CI $[+.020,+.088]$). Thus, despite differences
in the application interfaces and platform environments, the advantage
of functional continuation supervision remains consistent across both
platform groups.

These results establish platform-stratified performance under the
application-specific training protocol; they do not imply zero-shot
transfer between applications or platforms.

\begin{table}[t]
\centering
\small
\caption{
\textbf{Platform-stratified retrieval performance.}
Results are application-macro \textsc{NextAction@1}, separately
averaged over 37 Android and 12 HarmonyOS applications.
Learned methods report mean$\pm$standard deviation across three seeds.
}
\label{tab:platform_stratified}

\begin{tabular}{lcc}
\toprule
\textbf{Method}
& \textbf{Android (37)}
& \textbf{HarmonyOS (12)} \\
\midrule

Visual SigLIP
& .361
& .273 \\

Goal Distance
& $.490{\pm}.011$
& $.376{\pm}.022$ \\

\textbf{GCFSim}
& $\mathbf{.544{\pm}.009}$
& $\mathbf{.428{\pm}.008}$ \\

\bottomrule
\end{tabular}
\end{table}

\begin{table}[t]
\centering
\small
\caption{
\textbf{Paired platform-specific comparison of GCFSim against Goal Distance.}
$\Delta$ denotes GCFSim minus Goal Distance. Confidence intervals
are obtained using paired application-level bootstrap resampling.
W/T/L denotes application-level wins, ties, and losses.
}
\label{tab:platform_stratified_bootstrap}

\begin{tabular}{lccc}
\toprule
\textbf{Platform}
& $\boldsymbol{\Delta}$ \textbf{NA@1}
& \textbf{95\% CI}
& \textbf{W/T/L} \\
\midrule

Android
& $+.054$
& $[+.039,+.070]$
& 31/4/2 \\

HarmonyOS
& $+.052$
& $[+.020,+.088]$
& 9/1/2 \\

\bottomrule
\end{tabular}
\end{table}

\subsection{Cross-Application Transfer Diagnostic}
\label{app:cross_app_transfer}

GCFSim is designed for application-specific retrieval, where each
application has its own exploration graph, functional supervision, and
trained checkpoint. It does not assume that functional representations
learned from one application can be directly transferred to unrelated
applications. Nevertheless, we investigate whether a shared model trained
across multiple applications can provide a practical alternative to
application-specific training.

To examine this question, we train a single shared GCFSim model using
training data from the 37 Android applications and evaluate it on both
held-out Android test goals and the 12 HarmonyOS applications, which are
excluded from training. We use the same pooled-training setting for the
Goal Distance baseline. No HarmonyOS training examples or target-platform
fine-tuning are used. Visual SigLIP serves as a training-free retrieval
baseline.

Table~\ref{tab:cross_app_transfer} reports the results. On Android,
pooled GCFSim achieves $.432{\pm}.007$, outperforming pooled Goal
Distance at $.379{\pm}.008$. However, on HarmonyOS, the improvement
is substantially smaller: pooled GCFSim achieves $.222{\pm}.008$,
compared with $.218{\pm}.007$ for pooled Goal Distance.

For reference, we additionally report the original application-specific
GCFSim results on HarmonyOS, which reach $.428{\pm}.008$. This reference
uses independently trained HarmonyOS application checkpoints and is
therefore not a zero-shot transfer result.

These results suggest that the pooled model does not recover the performance of application-specific checkpoints in this setting. Because the pooled and application-specific results arise from different training regimes, we interpret the difference as descriptive evidence rather than as a controlled estimate of the causal benefit of application-specific training.

Overall, this experiment characterizes cross-application transfer as a
distinct setting from the application-specific retrieval problem
addressed by GCFSim.

\begin{table}[t]
\centering
\small
\caption{
\textbf{Zero-shot cross-application transfer.}
The pooled models are trained using Android applications only and
evaluated on held-out Android and unseen HarmonyOS applications.
The application-specific GCFSim result is an in-domain reference
trained separately on each HarmonyOS application; it is not a
zero-shot result. Learned methods report mean$\pm$standard deviation
across three seeds.
}
\label{tab:cross_app_transfer}

\begin{tabular}{lcc}
\toprule
\textbf{Method}
& \textbf{Android}
& \textbf{HarmonyOS} \\
\midrule

Visual SigLIP
& .361
& .273 \\

Pooled Goal Distance
& $.379{\pm}.008$
& $.218{\pm}.007$ \\

\textbf{Pooled GCFSim}
& $\mathbf{.432{\pm}.007}$
& $\mathbf{.222{\pm}.008}$ \\

\midrule
Application-specific GCFSim (reference)
& --
& $.428{\pm}.008$ \\

\bottomrule
\end{tabular}
\end{table}

\subsection{Training-Free Semantic Retrieval}
\label{app:text_semantic_control}

We additionally test whether the main retrieval gain can be reproduced by
simple semantic matching of the user goal and page descriptions. These
baselines use the frozen \texttt{all-mpnet-base-v2} encoder, require no
training, graph distances, transition abstraction, or continuation classes,
and use the same 2,403 test queries and leave-one-visual candidate memories as
the primary evaluation.

For \textsc{TextDense Goal + Page}, each candidate state $s$ is ranked by
\[
\mathrm{score}(s)
=
\cos\!\left(E_{\mathrm{text}}(g),
E_{\mathrm{text}}(d(s))\right),
\]
where $d(s)$ is the stored page description.

For the stronger \textsc{TextDense Goal + QueryPage} baseline, we combine the
goal and query-page representations,
\[
q =
\operatorname{norm}
\left(
E_{\mathrm{text}}(g)
+
E_{\mathrm{text}}(d(s_q))
\right),
\]
and rank candidates using
\[
\mathrm{score}(s)
=
\cos\!\left(q,E_{\mathrm{text}}(d(s))\right).
\]

Table~\ref{tab:training_free_semantic} reports the results.

\begin{table}[t]
\centering
\small
\caption{\textbf{Training-free semantic retrieval using frozen
page-description embeddings.} All methods use the same 49
applications, 2,403 queries, and leave-one-visual candidate
memories.}
\label{tab:training_free_semantic}
\begin{tabular}{lcccc}
\toprule
\textbf{Method}
& \textbf{NA@1} $\uparrow$
& \textbf{Conflict NA} $\uparrow$
& \shortstack{\textbf{OptimalAction}\\
\textbf{SemSim@1} $\uparrow$}
& \textbf{Equiv@1} $\uparrow$ \\
\midrule
TextDense Goal + Page
& .082 & .054 & .472 & .033 \\

TextDense Goal + QueryPage
& .231 & .126 & .559 & .148 \\

GCFSim
& \textbf{.517}
& \textbf{.401}
& \textbf{.637}
& \textbf{.670} \\
\bottomrule
\end{tabular}
\end{table}

For \textsc{Equiv@1}, evaluation follows the definition in
Appendix~\ref{app:evaluation_metrics} and includes only queries for which a
same-class candidate remains after leave-one-visual filtering; this yields
1,374 eligible queries.

These results show that straightforward training-free semantic matching of the goal and current-page text to stored page descriptions does not reproduce the functional-retrieval advantage. They do not rule out more elaborate text-retrieval architectures, but provide a direct control for whether simple goal-aware page semantics explain the main result.

Compared with \textsc{TextDense Goal + Page}, GCFSim improves
\textsc{NextAction@1} by $+.435$. Relative to the
stronger \textsc{TextDense Goal + QueryPage} baseline, the improvement is
$+.286$. 
These results show that straightforward training-free semantic matching of
the goal and current-page text to stored page descriptions does not reproduce
the functional-retrieval advantage. They do not rule out more elaborate
text-retrieval architectures, but provide a direct control for whether simple
goal-aware page semantics explain the main result.

\end{document}